\documentclass[]{fairmeta}

\usepackage{amsmath}
\usepackage{amssymb}
\usepackage{tabularx}
\usepackage{array}
\usepackage{float}
\DeclareUnicodeCharacter{2212}{\ensuremath{-}}
\DeclareUnicodeCharacter{2248}{\ensuremath{\approx}}
\DeclareUnicodeCharacter{2192}{\ensuremath{\rightarrow}}
\DeclareUnicodeCharacter{00D7}{\ensuremath{\times}}
\DeclareUnicodeCharacter{00A0}{~}

\newcommand{\tabyes}{$\checkmark$}
\newcommand{\tabno}{---}

\newcommand{\tabbold}[1]{{\bfseries #1}}
\newcolumntype{C}{>{\centering\arraybackslash}X}


\title{The Economics of LLM-Driven Program Search: What Model, Method, and Budget Achieve}

\author{Tuyen Tran}
\author{Raffay Hamid}

\affiliation{Meta}

\abstract{LLM-driven program search has produced strong scientific and engineering results. Its outcome depends on three inputs, the model that proposes changes, the search method that selects parents, and the compute budget. Earlier works mostly vary one input at a time and differ in how they count computational cost, choose tasks and score programs, so they cannot show how to divide a budget among them. We present, to our knowledge, the most thorough controlled evaluation of model, method and compute budget, spanning 20 tasks in six domains, seven search methods (three open evolutionary systems and four simple controls) and nine models from three families (Claude, Codex and Qwen), all scored in one shared environment. We show that half the tasks, including popular ones, are too saturated to rank methods. On tasks with headroom, three findings emerge. First, the computational cost unit decides which method leads. Per attempt, an evolutionary system ranks first for Codex and Qwen, but these systems spend up to 4.3 times the median net tokens. At equal computational cost, no evolutionary system is clearly better than Greedy Search and Parallel Greedy Search, two controls that build on the best program. Second, a stronger model achieves more than a better search method for Claude and Qwen, and about as much for Codex. Third, a larger compute budget gives diminishing returns. With Sonnet on three tasks, going from 1,000 to 3,000 attempts tripled the computational cost with no clear improvement. Building on these findings, we propose Strong-First Parallel Greedy Search (SFPG), which hands each chain from a strong model to a computationally cheaper one. On held-out tasks it matches the quality of Parallel Greedy Search and the open systems at 0.16–0.70 times their price-weighted computational cost in token rate units (TRU). Our evaluation protocol and its results give practitioners an order of priority (model first, a simple greedy loop second, compute budget last) and the research community a more principled basis for comparing new approaches.}

\date{\today}
\correspondence{Tuyen Tran at \email{tranx@meta.com}}

\begin{document}

\maketitle

\begin{figure}[H]
  \centering
  \includegraphics[width=0.90\linewidth]{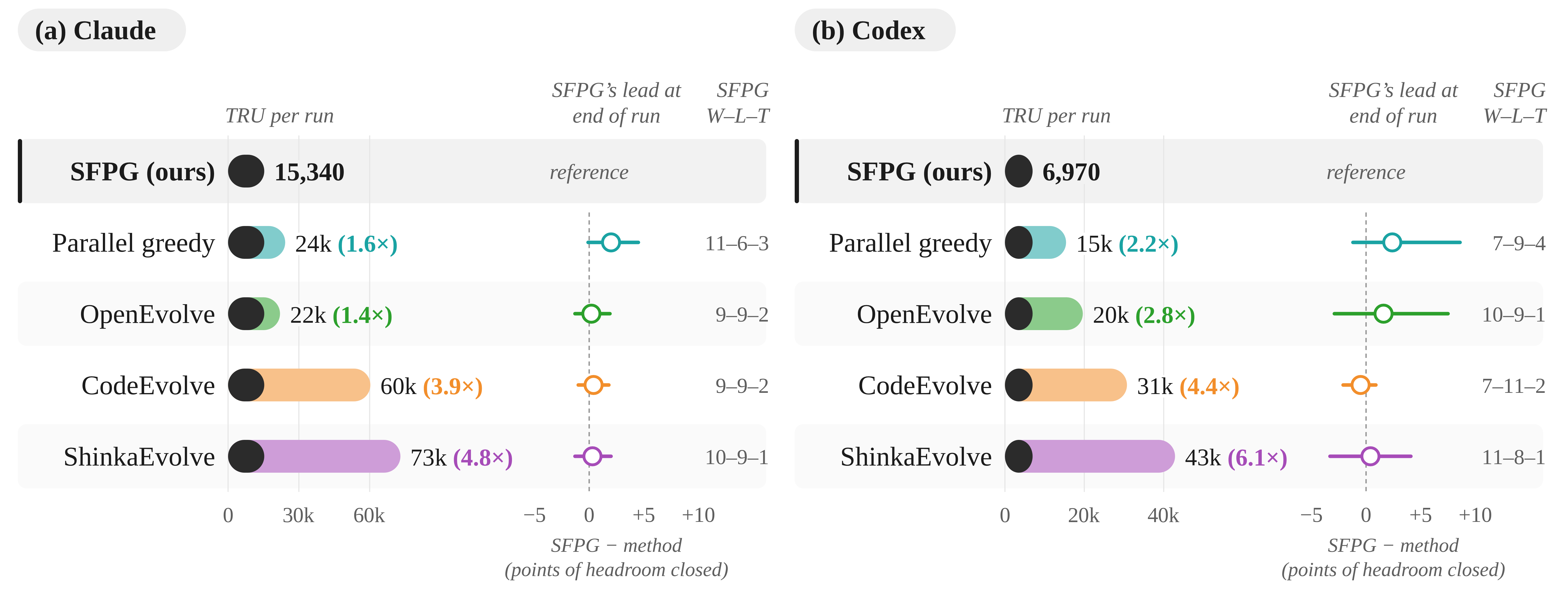}
  \vspace{-0.25cm} \caption{\textbf{Our proposed method, strong-first parallel greedy search
(SFPG; \S\ref{sec:7.3}), matches the quality of the published evolutionary
systems at a fraction of their computational cost.} All methods use Opus 5.5 in (a) and
GPT-5.6 Sol in (b), except SFPG, which hands off to Haiku 4.5 and GPT-5.6 Luna
after 30 attempts per chain. Computational cost per run: median TRU for 300 attempts on
four unseen tasks with five seeds (token rate units at list cost of 11 October 2026), as a
multiple of SFPG's. SFPG's lead at end of run: SFPG minus each method in points
of headroom closed, with 95\% intervals over tasks; every interval includes
zero. W--L--T: SFPG's wins, losses and ties over 20 task--seed groups.}
  \label{fig:17}
\end{figure}

\FloatBarrier
\section{Introduction}
\label{sec:1}
LLM-driven program search has produced strong results in science and engineering, and some of its programs now go beyond the best solutions that people had found. The method starts from a program and a function that scores it, such as a function that measures how many circles fit in a square or how well a small language model trains under a given set of settings. The system then proposes changes to the program, keeps the changes that raise the score, and repeats the cycle. There have been multiple previous works in this direction. For instance, FunSearch used this loop to find larger cap sets in dimension 8 than any previously known \citep{Romera_Paredes_2023}. AlphaEvolve found a way to multiply two 4×4 complex matrices with 48 scalar multiplications, one fewer than Strassen’s 1969 method, and a scheduling heuristic that recovers 0.7\% of Google’s data-centre compute \citep{novikov2025alphaevolvecodingagentscientific}. An agentic system of the same kind wrote attention kernels faster than FlashAttention-4 \citep{chen2026avoagenticvariationoperators}. 

Each round of such a system has three parts: one or more agents propose changes, an evaluator scores them, and a search method decides which programs to build on next. The outcome therefore depends on three inputs, the model that proposes the changes, the search method that selects the programs to build on, and the compute budget. For a team with a fixed compute budget, the central decision is compute budget allocation: how much to allocate to the model, in the search method, and in the number of attempts. This paper asks which allocation yields the largest improvement for each additional computational cost unit.

Recent works have improved each of the aforementioned inputs, but mostly one at a time. Search methods have moved from FunSearch \citep{Romera_Paredes_2023} and AlphaEvolve \citep{novikov2025alphaevolvecodingagentscientific} to open systems such as OpenEvolve, ShinkaEvolve and CodeEvolve \citep{sharma2025openevolve,lange2025shinkaevolveopenendedsampleefficientprogram,assumpcao2026codeevolveopensourceevolutionary}, and from there to adaptive variants \citep{cemri2026adaevolveadaptivellmdriven,liu2026evoxmetaevolutionautomateddiscovery,yang2026turboevolvefastrobustllmdriven} that add archives, program crossover and evolving prompts. Few of these papers, however, test that added machinery against a stronger model or a larger compute budget. Search is also increasingly carried out by coding agents and multi-agent harnesses that plan, write, run and debug code inside the loop \citep{peng2026agenticevolveevolutionaryprogramsearch,qiu2026algoevoselfevolvingagenticsearch,jeddi2026geargeneticautoresearchagentic,chen2026avoagenticvariationoperators,mroueh2026cliffsearchstructuredagenticcoevolution}. Every proposal in our study is made by a coding agent, and within each model family the harness is held fixed, so that differences in results can be traced to the model rather than to the scaffolding around it.

Published results are also hard to compare, and the difficulty lies largely in how each study measures computational cost. Some papers count attempts \citep{lange2025shinkaevolveopenendedsampleefficientprogram}, others count model calls \citep{li2026dictionariesdarwinsetlevelselection,gupta2026automateddiscoveryuniversallysuperior}, others count dollars \citep{gideoni2026simplebaselinescompetitivecode,chen2026frugalevocostawarellmguidedprogram} or compute \citep{snell2024scalingllmtesttimecompute}. Outside program search, careful computational cost accounting has already overturned earlier conclusions \citep{olausson2024selfrepairsilverbulletcode,kapoor2024aiagentsmatter}. Measurement is not the only obstacle, because many comparisons rank methods on benchmarks where several systems already reach the same published value \citep{novikov2025alphaevolvecodingagentscientific,lange2025shinkaevolveopenendedsampleefficientprogram,assumpcao2026codeevolveopensourceevolutionary,beck2026hillsamplingtesttimescaling}, and the software that scores a program can itself shift its score \citep{zhang2026kernelbenchverifiedllmgeneratedkernelsactually}. The choice of computational cost unit can even reverse a ranking. In our runs with the Codex models, CodeEvolve ranks first when every method receives the same number of attempts, but Parallel Greedy Search ranks first when every method receives the same token budget.

We therefore measure the computational cost of the three inputs under a single measurement protocol. Every program is scored in one shared environment, and computational cost is counted in attempts, net tokens and token rate units (TRU). Our work covers models from three families (Claude, Codex and Qwen) and seven search methods, namely a ladder of four simple reference methods and three published systems. Among the simple methods is Greedy Search, which always builds on the best program found so far. We also test two compute-aware versions of Greedy Search on tasks that were not used to design them. Rather than estimating a formula that links computational cost to scores, we compare the options by what each computational cost unit achieves.

A fair comparison also depends on the tasks. The task set must be broad, because program search now reaches well beyond mathematics, and it must leave room for improvement, because on a task where most runs reach the top score, no input can be shown to matter. We therefore draw 20 tasks from published benchmarks and open problems in six domains: mathematical constructions, performance engineering, machine-learning design, control, black-box and engineering optimisation, and programming. Where published instances and their best answers are available online and may have been memorised, we generate new instances of the same problem. We then measure the scoring noise of each task by re-scoring the same programs, and sort the tasks into those that leave room to improve and those that are already saturated. Ten tasks leave room to improve. We run all four Claude models with every method on each of them, and we test six of them more thoroughly with five seeds and all three model families. To our knowledge, no earlier study ranks the same runs under several computational cost units at once or screens its tasks for room to improve.

Our contributions are as follows.

\begin{enumerate}

  \item \textbf{We build a measurement protocol for comparing model, method and compute budget}, with one shared scoring environment, three computational cost units and 20 tasks that span six domains and a wide range of difficulty. Many tasks common in the field are saturated, because most runs reach the same top score, and so they cannot rank search methods. The remaining tasks leave room to improve, and on them the three inputs can be compared at equal computational cost.

  \item \textbf{We implement a ladder of four deliberately simple reference methods} \textbf{and use them as controls for three published systems} (OpenEvolve, ShinkaEvolve and CodeEvolve). The ladder consists of Independent Sampling, Random-Parent Search, Greedy Search and Parallel Greedy Search, and each rung adds one ingredient to the one below it. Comparing all of them at equal computational cost across three model families, and pooling relative advantage over all groups for ranking, we find that CodeEvolve and ShinkaEvolve are the most efficient per attempt, while Parallel Greedy Search is the most efficient per token.

  \item \textbf{We measure what a stronger model, a better search method and a larger compute budget each achieve at equal computational cost}, expressed as the chance that one setting beats another on the same task. A stronger model achieves the most in every family. The search method achieves less for Claude and Qwen, and about as much for Codex. A larger compute budget achieves the least, since tripling the attempts from 1,000 to 3,000 tripled the computational cost with no clear improvement.

  \item \textbf{We design two compute-aware refinements of Greedy Search}, namely Backtracking Greedy search (BG), which returns to another strong program when progress stalls, and Strong-First Greedy search (SFG), which lets a strong model begin a run that a computationally cheaper model then finishes. On held-out tasks, BG beats Greedy Search at equal computational cost, and SFG keeps the strong model’s quality at less than half the computational cost. Applied to Parallel Greedy Search, the strong-first rule ranks first per computational cost unit for Claude and Codex.

\end{enumerate}

The rest of the paper proceeds as follows. Section 2 reviews related work. Section 3 defines the methods, tasks, models and measures, and shows which tasks can separate the inputs. Section 4 compares the search methods at equal computational cost and identifies where their improvements come from. Section 5 compares the models and sets them beside the search methods, and Section 6 measures what compute budget achieves. Section 7 tests the refinements on held-out tasks, Section 8 gives the discussion and the limitations, and Section~\ref{sec:9} concludes.

\FloatBarrier
\section{Related work}
\label{sec:2}

\textbf{Growth of LLM-driven program search.} FunSearch \citep{Romera_Paredes_2023} paired a pretrained language model with an evaluator in an evolutionary loop and found cap sets larger than any previously known. AlphaEvolve \citep{novikov2025alphaevolvecodingagentscientific} evolves whole code files instead of a single function and applies the loop to open problems in mathematics and to computing infrastructure. OpenEvolve \citep{sharma2025openevolve} reimplements the AlphaEvolve design with a MAP-Elites archive and islands of programs. ShinkaEvolve \citep{lange2025shinkaevolveopenendedsampleefficientprogram} adds parent sampling that balances exploration and exploitation, rejection of proposals too similar to earlier ones, and a bandit that chooses among several models. CodeEvolve \citep{assumpcao2026codeevolveopensourceevolutionary} combines islands with inspiration-based crossover and meta-prompting, in which the model rewrites its own prompts. Later systems adapt the search during a run. AdaEvolve \citep{cemri2026adaevolveadaptivellmdriven} shifts exploration and compute budget between populations as improvement slows, EvoX \citep{liu2026evoxmetaevolutionautomateddiscovery} evolves the search strategy together with the solutions, and TurboEvolve \citep{yang2026turboevolvefastrobustllmdriven} has each model call return several candidates. The same loop also optimises prompts \citep{yang2024largelanguagemodelsoptimizers,guo2025evopromptconnectingllmsevolutionary}, heuristics for combinatorial problems \citep{liu2024evolutionheuristicsefficientautomatic,Ye_2024} and scientific equations \citep{shojaee2025llmsrscientificequationdiscovery}. Each system adds machinery to the loop, and few of the papers ask what that machinery is worth against a stronger model or a larger compute budget.

\textbf{Agents and multi-agent harnesses.} Recent systems replace the single model call in each round with a coding agent that reads files, runs code and debugs its own changes, or with several agents that divide the work. Agents serve as the variation operator \citep{chen2026avoagenticvariationoperators}, design and run experiments between evaluations \citep{peng2026agenticevolveevolutionaryprogramsearch}, or replace the fixed search pipeline and edit the search procedure itself \citep{qiu2026algoevoselfevolvingagenticsearch,zhang2026harnessingagenticevolution}. In CliffSearch \citep{mroueh2026cliffsearchstructuredagenticcoevolution}, separate agents handle selection, crossover, mutation and review. GEAR \citep{jeddi2026geargeneticautoresearchagentic} brings population search into research agents, and the Darwin Gödel Machine \citep{zhang2026darwingodelmachineopenended} keeps an archive of coding agents that rewrite their own code. Most of these systems keep an outer loop that decides which program or agent to build on next, while the harness decides how each new candidate is made. \emph{Our study measures that outer loop}. Every proposal in our runs comes from a coding agent, so each attempt is already an agent session, and the search methods we compare can serve as the outer loop around a single agent or a team of agents. In a controlled comparison of research-agent strategies, a simple greedy hill climber nearly matches the best tree-search agent \citep{zou2026fmlbenchcontrolledstudyai}, and at a fixed token budget, fewer and deeper candidates beat more generations \citep{ishibashi2026effectiveharnessengineeringalgorithm}. Harnesses also make computational cost harder to compare, because each spends tokens on its own prompts, tools and coordination. Our net-token measure removes each harness's fixed prompt from every call, and the same protocol can measure the computational cost of a multi-agent harness as one more input next to the model, the method and the compute budget.

\textbf{Measuring a comparison.} Published comparisons of these systems are hard to line up. Each paper counts computational cost in its own unit, whether attempts \citep{lange2025shinkaevolveopenendedsampleefficientprogram}, model calls \citep{li2026dictionariesdarwinsetlevelselection,gupta2026automateddiscoveryuniversallysuperior}, dollars \citep{gideoni2026simplebaselinescompetitivecode,chen2026frugalevocostawarellmguidedprogram} or compute \citep{snell2024scalingllmtesttimecompute}, and outside program search, counting computational cost carefully has already changed conclusions \citep{olausson2024selfrepairsilverbulletcode,kapoor2024aiagentsmatter}. Benchmarks can also leave no room to improve. On Circle Packing, ShinkaEvolve \citep{lange2025shinkaevolveopenendedsampleefficientprogram}, CodeEvolve \citep{assumpcao2026codeevolveopensourceevolutionary} and Hill Sampling \citep{beck2026hillsamplingtesttimescaling} all report results that match or exceed those of AlphaEvolve \citep{novikov2025alphaevolvecodingagentscientific}, so the benchmark no longer separates them. The scoring software moves results as well. A timing change took the same GPU kernels from a 1.43x to a 0.88x speedup in KernelBench-Verified \citep{zhang2026kernelbenchverifiedllmgeneratedkernelsactually}, and small differences in the environment bias timings \citep{Mytkowicz_2009,Kalibera_2013}. Rankings from a single seed and a single compute budget are unreliable \citep{oved2026evolutionillusionrethinkingevaluation}, and with few runs per setting, results need interval estimates \citep{agarwal2022deepreinforcementlearningedge}. To our knowledge, no study screens its tasks for room to improve, scores every method in one environment, and ranks the same runs under several computational cost units.

\textbf{Simple methods against published systems.} Simple baselines have repeatedly matched published evolutionary systems. Gideoni, Risi and Gal \citep{gideoni2026simplebaselinescompetitivecode} find that Independent Sampling and Random-Parent Search match or beat ShinkaEvolve on nine mathematical-bound problems, with one model and a small fixed compute budget per run, and a later version adds 8 of 10 ALE-Bench Lite \citep{Imajuku_2025} problems with one model family. Li \citep{li2026dictionariesdarwinsetlevelselection} finds evolution no better than Independent Sampling for equation discovery with small open models at matched model calls, and Gupta et al. \citep{gupta2026automateddiscoveryuniversallysuperior} find no universal winner among 30 setups, with OpenEvolve variants usually behind. Building on the best program so far is hill climbing with elitism, as in the (1+1) evolutionary algorithm \citep{Droste_2002}, and keeping the best solution is what makes a canonical genetic algorithm converge \citep{Rudolph_1994}. For language models the idea appears as a one-parent hill climber \citep{Zhang_2024} and as Hill Sampling \citep{beck2026hillsamplingtesttimescaling}. At the other end, repeated sampling keeps raising pass rates \citep{brown2024largelanguagemonkeysscaling}, sampling with filtering \citep{Li_2022} is the counterpart of Independent Sampling, and iterative refinement with feedback \citep{olausson2024selfrepairsilverbulletcode,Madaan_2023,Shinn_2023} is the counterpart of a single greedy chain. Most of these comparisons use one model family and one computational cost unit. Our ladder of four simple methods sets these baselines against the published systems at equal computational cost in three families.

\textbf{Model, method and compute budget.} A further line asks whether allocating compute to search can replace allocation of compute to the model. Scaling test-time compute can be more effective than scaling model parameters when answering prompts \citep{snell2024scalingllmtesttimecompute}, and inference scaling laws trace the same trade-off for problem solving \citep{wu2025inferencescalinglawsempirical}. In program search, LEVI \citep{tanveer2026levistrongersearcharchitectures} reports that a stronger search design can stand in for a larger model, with compute budgets 3.3 to 6.7 times smaller than published frontier-model runs. Other studies find that better models drive computational cost efficiency \citep{erol2026costofpasseconomicframeworkevaluating} and that most progress comes early in a run \citep{gupta2026automateddiscoveryuniversallysuperior,luo2026relaydontrouteadaptive}. These studies change one input at a time or compare with published runs. None sets the model, the method and the compute budget side by side in one controlled grid at equal computational cost across model families.

\textbf{Compute-aware refinement.} Most earlier methods cut computational cost through the model. Routing and cascades send each query to a computationally cheaper or a stronger model \citep{chen2023frugalgptuselargelanguage,ong2025routellmlearningroutellms,Aggarwal_2024}, RelayEvolve \citep{luo2026relaydontrouteadaptive} hands a population from a computationally cheap model to a strong one, and FrugalEvo \citep{chen2026frugalevocostawarellmguidedprogram} pairs a strong planner with a computationally cheap implementer. Our strong-first rule runs the other way, with a strong agent that starts a run and a computationally cheaper agent that finishes it. Restarts have a long theory \citep{Luby_1993} and practice in iterated local search \citep{Louren_o_2010} and restart CMA-ES \citep{Auger}, and search theory weighs the expected improvement of one more draw against its downside \citep{Stigler_1961,Weitzman_1979}. Other work refines how the parent program is chosen \citep{liu2026evoxmetaevolutionautomateddiscovery,Tang_2024,leleu2026contrastiveconcepttreesearchllmassisted}. Our refinements of Greedy Search draw on these ideas, and we test them on held-out tasks.

\textbf{Comparison with the closest studies.} Table~\ref{tab:1} compares our design with five of the closest studies. Computational cost units are the units in which a study reports computational cost, Families counts the model families it uses, and Seeds gives the runs per setting. Compared with published systems records which published systems each study compares against and how it obtains them: retuned, recombined from parts, re-implemented, or taken from reported numbers. Shared scorer records whether every method is scored in one environment. Task screen records whether the tasks are screened for room to improve before methods are compared.

\begin{table}[tbp]
  \centering\small
  \caption{\textbf{Our design compared with five of the closest studies.}}
  \label{tab:1}
  {\setlength{\tabcolsep}{1.5pt} \renewcommand{\arraystretch}{1.15}
  \small
\begin{tabular*}{\linewidth}{@{}l@{\extracolsep{\fill}}lcclcc@{}}
\toprule
\textbf{Study} & \textbf{\begin{tabular}[t]{@{}l@{}}Computational cost units\end{tabular}} & \textbf{Families} & \textbf{Seeds} & \textbf{\begin{tabular}[t]{@{}l@{}}Compared with\\published systems\end{tabular}} & \textbf{\begin{tabular}[t]{@{}c@{}}Shared\\scorer\end{tabular}} & \textbf{\begin{tabular}[t]{@{}c@{}}Task\\screen\end{tabular}} \\
\midrule
\cite{gideoni2026simplebaselinescompetitivecode} & Dollars, programs & 1 & --- & ShinkaEvolve, retuned & Yes & --- \\
\addlinespace
\cite{gupta2026automateddiscoveryuniversallysuperior} & Rollouts & 2 & 5 & Recombined parts only & --- & --- \\
\addlinespace
\cite{oved2026evolutionillusionrethinkingevaluation} & Seeds × iterations & 1 & 40 & Re-implemented in one engine & Yes & --- \\
\addlinespace
\cite{chen2026frugalevocostawarellmguidedprogram} & Dollars & 2 & 3 & --- & --- & --- \\
\addlinespace
\cite{tanveer2026levistrongersearcharchitectures} & Dollars, rollouts & 3+ & 3 & Reported numbers only & No & --- \\
\midrule
\textbf{This study} & \textbf{Attempts, net tokens, TRU} & \textbf{3} & \textbf{5} & \textbf{Three (Table~\ref{tab:2})} & \textbf{Yes} & \textbf{Yes} \\
\bottomrule
\end{tabular*}
\par\vspace{3pt}{\footnotesize\raggedright --- not reported by the study.\par}
}
\end{table}

Gideoni et al. \citep{gideoni2026simplebaselinescompetitivecode} and Oved et al. \citep{oved2026evolutionillusionrethinkingevaluation} use one model family, and Gupta et al. \citep{gupta2026automateddiscoveryuniversallysuperior}, FrugalEvo \citep{chen2026frugalevocostawarellmguidedprogram} and LEVI \citep{tanveer2026levistrongersearcharchitectures} use two or more. Each reports computational cost in one or two units, none screens its tasks for headroom, and none compares with the published systems as their authors built them (Table~\ref{tab:1}). Because each study varies one input at a time, none can say whether a stronger model, a better search method or a larger compute budget achieves more at equal computational cost. Our grid makes that comparison in three model families and three computational cost units, on screened tasks.

\section{Methodology}
\label{sec:3}

In this section, we define the search methods, the tasks and their classes, the models and two-stage design, and the computational cost measures and statistics.

\subsection{Search methods}
\label{sec:3.1}

We compare seven search methods, three published systems and four simple control methods. The published systems are OpenEvolve \citep{sharma2025openevolve}, ShinkaEvolve \citep{lange2025shinkaevolveopenendedsampleefficientprogram} and CodeEvolve \citep{assumpcao2026codeevolveopensourceevolutionary}, which keep archives of earlier programs and show several of them in each prompt. ShinkaEvolve and CodeEvolve also combine programs and change their own prompts during a run, and OpenEvolve does neither. The four controls are \emph{Independent Sampling}, \emph{Random-Parent Search} (Random-Parent), \emph{Greedy Search} (Greedy) and \emph{Parallel Greedy Search} (Parallel Greedy), and each adds one ingredient to the one before. All seven methods run attempts in the same way. In each attempt, a coding agent proposes a change to a program, the evaluator scores the result, and the method decides which program the next attempt builds on. Every run of a task starts from the same seed program, the starting code the task provides. A run's random seed is a separate setting that fixes the random choices inside the run, so runs with different random seeds still start from the same seed program. The best program is the one with the highest evaluator score, which we also call its fitness. Table~\ref{tab:2} lists the seven methods, and Appendix F gives the exact rules and settings of every method.

\begin{table}[tbp]
  \centering\small
  \caption{\textbf{How the seven search methods choose parents, prompt the model and use model calls.}}
  \label{tab:2}
  {\setlength{\tabcolsep}{1.5pt} \renewcommand{\arraystretch}{1.12}
  \small
\begin{tabular*}{\linewidth}{@{}l@{\extracolsep{\fill}}*{7}{c}@{}}
\toprule
\textbf{Method} & \textbf{\begin{tabular}[t]{@{}c@{}}Builds on\\a parent\end{tabular}} & \textbf{\begin{tabular}[t]{@{}c@{}}Favours\\strong\\programs\end{tabular}} & \textbf{\begin{tabular}[t]{@{}c@{}}Several\\populations\end{tabular}} & \textbf{\begin{tabular}[t]{@{}c@{}}Extra\\programs in\\the prompt\end{tabular}} & \textbf{\begin{tabular}[t]{@{}c@{}}Rewrites\\its prompt\end{tabular}} & \textbf{\begin{tabular}[t]{@{}c@{}}Crossover\end{tabular}} & \textbf{\begin{tabular}[t]{@{}c@{}}Model\\calls per\\attempt\end{tabular}} \\
\midrule
\multicolumn{8}{l}{\textsc{Published systems}} \\
\quad OpenEvolve & \tabyes & 70\% elite & 5 islands & up to 7 & \tabno & \tabno & 1 \\
\quad ShinkaEvolve & \tabyes & weighted & 5 islands & up to 6 & \tabyes & 20\% & 1 + extra$^{a}$ \\
\quad CodeEvolve$^{b}$ & \tabyes & tournament & 5 islands & 2 + ancestors & \tabyes & inspirations & 1 + extra$^{a}$ \\
\midrule
\addlinespace
\multicolumn{8}{l}{\textsc{Controls (ours)}} \\
\quad Independent Sampling & \tabno & \tabno & \tabno & \tabno & \tabno & \tabno & 1 \\
\quad Random-Parent & \tabyes & \tabno & \tabno & \tabno & \tabno & \tabno & 1 \\
\quad Greedy & \tabyes & \tabyes & \tabno & \tabno & \tabno & \tabno & 1 \\
\quad Parallel Greedy & \tabyes & \tabyes & 4 chains & \tabno & \tabno & \tabno & 1 \\
\bottomrule
\end{tabular*}
\par\vspace{3pt}{\footnotesize\raggedright $^{a}$Extra calls edit the prompt (CodeEvolve) or write recommendations into it (ShinkaEvolve). $^{b}$Settings from CodeEvolve's paper on four tasks (Section~\ref{sec:3.1}). --- means that the method does not use the feature.\par}
}
\end{table}

All methods use one coding agent to propose each change and the same task scorer. The controls share one prompt and reply with a full program, and the published systems use their own prompts and mostly reply with diffs. ShinkaEvolve's meta-recommendations and CodeEvolve's meta-prompting add model calls, and these calls count toward each run's net tokens and TRU. These systems also spend more per attempt, because each prompt carries earlier programs and extra calls summarise or edit prompts. On the four tasks that CodeEvolve's paper also uses, CodeEvolve takes its island and inspiration settings from that paper (Table 12 of \citet{assumpcao2026codeevolveopensourceevolutionary}), with 10 islands on three of these tasks and 3 inspiration programs on three. All other tasks use 5 islands and 2 inspiration programs.

Table~\ref{tab:2} covers the seven methods of the main comparison. We also test whether a fixed compute budget does better when split into fresh runs. \emph{Restarts} splits the 300-attempt compute budget into 3 runs of 100 or 6 runs of 50, each starting from the seed program, and keeps the best program of all runs. Section 6.2 tests it on three development tasks. We then design two compute-aware refinements of the greedy searches, \emph{Backtracking Greedy Search} (BG) and \emph{Strong-First Greedy Search} (SFG), and apply the strong-first rule to Parallel Greedy as \emph{Strong-First Parallel Greedy Search} (SFPG). Section 7 describes how they work and tests each one on the unseen tasks, which played no part in their design (Section 3.5).

\subsection{Tasks}
\label{sec:3.2}

We use 20 tasks from published benchmarks and problems, sorted into six groups by what the program builds or chooses.

\begin{itemize}
  \item \textbf{Mathematical constructions.} The program builds a mathematical or combinatorial object, and a verifier scores it against a published or computed reference. Circle Packing, Min-Max Distance and the first and second autocorrelation inequalities use AlphaEvolve's values \citep{novikov2025alphaevolvecodingagentscientific}, as implemented in CodeEvolve \citep{assumpcao2026codeevolveopensourceevolutionary}, as the reference. The group also includes low-autocorrelation binary sequences (LABS) \citep{Packebusch_2016}, a 10-input sorting network compared with Batcher's construction \citep{Batcher_1968}, and the travelling salesperson problem (TSP) on generated instances of TSPLIB sizes \citep{Reinelt_1991}.
  \item \textbf{Performance engineering.} The program must return a correct result faster than a reference implementation, so the score is a speed-up that counts only when the result is correct. The tasks are Eigenvalues, timed against NumPy, and GPU Kernels, a KernelBench problem \citep{ouyang2025kernelbenchllmswriteefficient} timed against PyTorch under a strict timing protocol.
  \item \textbf{Machine-learning design.} The program chooses part of a learning system, and the score is how well that system trains or performs. The tasks are NanoGPT Recipe \citep{karpathy2022nanogpt} (the training settings of a small transformer on a generated corpus), an architecture from the NAS-Bench-201 table \citep{dong2020nasbench201extendingscopereproducible}, and Optimizer Search (a gradient update rule, in the spirit of the program search that found the Lion optimizer \citep{Chen_2023}).
  \item \textbf{Control.} The program controls a simulated cart-pole, the classic task of balancing a pole on a moving cart \citep{Barto_1983}, and the score is how long the pole stays up. Cartpole asks for a balancing policy directly, and Reward Function Search asks for a reward function that steers a fixed learner toward balancing, as in reward design with language models \citep{ma2024eurekahumanlevelrewarddesign}. Both use our own cart-pole simulator.
  \item \textbf{Black-box and engineering optimization.} The program is a search or update strategy that a fixed optimization loop runs, and the score is the quality of the solution it reaches. The tasks are Topology Optimisation, re-implemented from Sigmund's 99-line code \citep{Sigmund_2001}, five functions from the BBOB suite of the COCO platform \citep{Hansen_2020}, and generated hyperparameter-optimisation surfaces in the style of YAHPO Gym \citep{pfisterer2022yahpogymefficient} (HPO Surrogate).
  \item \textbf{Programming.} The program is ordinary code judged by tests or by a contest scorer. The tasks are Coding Exercises (generated textbook problems in the style of CodeContests \citep{Li_2022}), Software Repair (ten functions with hand-written bugs, in the style of QuixBugs \citep{Lin_2017}) and ALE-Bench Lite (heuristics for ten AtCoder Heuristic Contest problems from ALE-Bench \citep{Imajuku_2025}).
\end{itemize}

Appendix C lists each task's source and what we changed. Thirteen of the 20 tasks are re-created (Table~\ref{tab:14}). They take only a problem or its name from public work and use our own instances, data or simulator, so no third-party data has to be fetched or redistributed. For six of them, the published problem comes with public instances and best answers that a model may have memorised, so we generate new instances instead. TSP, Coding Exercises, BBOB, HPO Surrogate and NanoGPT Recipe draw their instances from a fixed-seed generator inside the evaluator, and Software Repair uses ten functions with hand-written bugs and hidden tests. Every method sees the same instances, so the comparison between methods is unaffected.

Each task's evaluator gives every program one number, its score or fitness, such as a packing value relative to a published reference or a speed-up over NumPy, and a higher score is better.

\subsection{Proposer models}
\label{sec:3.3}

A model family is a set of models from one provider, run through a coding tool, the command-line coding agent through which every model call is made. We use three families, both API-based and open-weight:

\begin{itemize}
  \item Claude (Haiku 4.5, Sonnet 4.6, Opus 4.7 and Opus 5.5)
  \item Codex (GPT-5.6 Luna and Sol)
  \item Qwen (Qwen3.5-9B, Qwen3.6-27B and Qwen3.8-27B).
\end{itemize}

Each family spans a range of capability and computational cost, so we can assess the impact of model capability within each family. All four Claude models first run every method once on each of the 20 tasks, which gives 28 runs per task. We call these the first-stage runs, and Section 3.5 describes what they show and how they shaped the rest of the study.

\subsection{Computational cost units and statistics}
\label{sec:3.4}

This section defines how we measure computational cost and the differences between methods.

\textbf{Computational cost units.} We count computational cost per attempt, per net token and per token rate unit (TRU). Each run has 300 attempts, except in the compute budget test of Section 6.1 and the restart splits of Section 6.2. For model call $c$ of a run, $I_c$ and $O_c$ are its input and output tokens, $F$ is the fixed input prompt its coding tool adds to every call (measured once per model), and $p_{\mathrm{in}}$ and $p_{\mathrm{out}}$ are list prices per token. A run's net tokens $T_{\mathrm{net}}$ remove F from every call but count output tokens in full, so that coding tools with long and short system prompts are compared on the work the model does. Input makes up 86\% to 95\% of a run's net tokens across the seven methods and three model families, so net tokens mainly measure how much context a method sends to the model. A token rate unit is the list price of 1,000 Claude Haiku 4.5 input tokens on 11 October 2026. A run's TRU count $U$ weights each token by its model's list price on that date, so output counts more, because its list price per token is several times that of input.

\begin{equation*} T_{\mathrm{net}} = \sum_c \left(I_c - F + O_c\right), \qquad U = \frac{1}{1000\,p_{\mathrm{ref}}} \sum_c \left(p_{\mathrm{in}} I_c + p_{\mathrm{out}} O_c\right) \end{equation*}

$U$ counts every token sent to or returned by the model, the fixed prompt included, and $p_{\mathrm{ref}}$ is the list price of one Claude Haiku 4.5 input token. They use list prices of 11 October 2026 for Claude and Codex. Qwen is self-hosted and has net tokens only, with no TRU. Every model and method is measured at the full input rate without cache discounts, so methods are compared by token demand. Appendix~\ref{sec:D} gives the details and remeasures the Codex runs at cache rates, which changes no clear result.

\textbf{Relative advantage.} Raw scores cannot be compared or averaged across tasks. Each task has its own unit, such as a packing value relative to a published reference or a speed-up over NumPy. Each task also has its own spread between methods. On some tasks all methods end within a small fraction of a unit, and on others they end far apart. An average of raw scores would therefore mostly follow the tasks with the widest spread. Within one task, the model and the seed also move the scores of all methods up or down together, which hides the effect of the method. The seed-to-best range of Section~\ref{sec:3.5} removes the units, but it depends on a single run, the best one. We therefore compare methods within a group. A group is one task, model and seed, so every method in it faces the same problem, starting program and compute budget. Relative advantage z is a method's distance from the group's average method in group standard deviations, averaged over groups. A method with z = +0.5 scores, on average, half a standard deviation above a typical method. \emph{Relative advantage solves each of the problems above. It has no unit, so groups from different tasks can be averaged. Each group's weight in the average is insensitive to the spread of its task. All methods in a group share the model and the seed, so their shift cancels.} The group mean and standard deviation use every method in the group, so the scale does not depend on a single run.
\begin{equation*} z_{m,g} = \frac{s_{m,g} - \bar{s}_g}{\sigma_g}, \qquad z_m = \frac{1}{|\mathcal{G}|} \sum_{g \in \mathcal{G}} z_{m,g} \end{equation*}

Here $z_{m,g}$ is the relative advantage of method $m$ in group $g$, and $z_m$ is its mean over the set of groups $\mathcal{G}$, which is the value we report. $s_{m,g}$ is the best score that method $m$ reaches in group $g$ by the cut-off, the point at which all runs in a group are compared. Per attempt, the cut-off is the last attempt of the run, so all runs in a group have the same number of attempts. Per net token and per TRU, runs computational cost at different rates, so each run is scored at the moment its cumulative computational cost reaches the total computational cost of the computationally cheapest run in the group. We call this the matched computational cost, and figures call it the common compute budget; $\bar{s}_g$ and $\sigma_g$ are the mean and population standard deviation of $s_{m,g}$ over all methods in the group.

\textbf{Net win and intervals.} Outlier runs can pull z, so no verdict rests on z alone. The net win counts how often a method wins. It is the share of head-to-head comparisons won minus the share lost, from −1 to +1. A paired difference is clear only when the 95\% intervals of both the mean difference and the net win exclude zero. Otherwise we write ``level'' or ``no clear difference'', and we use ``clear'' only in this sense. All intervals are 95\% intervals from resampling whole tasks with replacement 2,000 times, keeping a task's seeds and models together. They are written as ± half-width when near symmetric and as [low, high] otherwise.
\begin{equation*} \mathrm{NW}(a, b) = \frac{1}{|\mathcal{G}|} \sum_{g \in \mathcal{G}} \operatorname{sign}\left(s_{a,g} - s_{b,g}\right) \end{equation*}

A win counts +1, a loss −1 and a tie 0, so $\mathrm{NW}$ ranges from $-1$ ($a$ always loses) to $+1$ ($a$ always wins).

\textbf{Chance of winning.} We report what a stronger model, a better search method and a larger compute budget each achieve as the chance that one setting beats another on the same task. To estimate it, we fit a Bradley-Terry model \citep{BRADLEY_1952} (the basis of Elo ratings) to run-level contests on the same task. The fit is additive, so a setting's strength is its model's strength plus its method's improvement. A strength gap of 1 means about 73\% wins.
\begin{equation*} P(A \text{ beats } B) = \frac{1}{1 + e^{-d}} \end{equation*}

Here $d$ is the strength gap, the strength of setting $A$ minus that of setting $B$, so a strength gap of 0 means 50\% wins.

\subsection{Classifying tasks by headroom}
\label{sec:3.5}

Comparing evolution runs asks which search method reaches a better program at equal computational cost on the same task, model and seed. Such a comparison is informative only when the final scores of different methods can actually differ, which depends on how much room for improvement the task leaves. On tasks where most runs already reach the best known score, methods end tied. Before comparing methods, we therefore ran every method once with all four Claude models on each of the 20 tasks, and used these first-stage runs to sort the tasks by headroom into two classes, following the rule below.

We measure every score gap on one scale, the task's seed-to-best range, which is the distance from the seed program's score to the best run's score. Repeat noise is how much the score of one and the same program moves when it is scored again, as a share of this range. Most tasks score deterministically. For the others, repeat noise is 0.12\% and 2.0\% for the two autocorrelation tasks, 3.2\% for Eigenvalues, 0.13\% for GPU Kernels and 0.23\% for ALE-Bench Lite.

\begin{itemize}
  \item A task is classified as \textbf{\emph{saturated}} when at least half of its runs finish within the tie zone of the best run, the margin of max(2 × repeat noise, 1\%) of the seed-to-best range within which two scores count as level. The median run then ties with the best, so a comparison of methods by their median or by their ranks is mostly a comparison of tied scores. An exact sign test on the 28 first-stage runs of each task, with Holm correction across the 20 tasks, never contradicts this rule, although with one run per model and method it cannot decide Circle Packing, TSP, Sorting Network or LABS either way.
  \item Every other task has \textbf{headroom}, and only these ten tasks can separate the inputs.
\end{itemize}

The classification of all tasks are shown in Table~\ref{tab:3}.

\begin{table}[H]
  \centering\small
  \caption{\textbf{The 20 tasks by class, under the rule fixed in advance.}}
  \label{tab:3}
  {\setlength{\tabcolsep}{3.5pt} \renewcommand{\arraystretch}{1.04}
  \small
\begin{tabularx}{\linewidth}{l >{\raggedright\arraybackslash}X r}
\toprule
\textbf{Class} & \textbf{Tasks} & \textbf{Count} \\
\midrule
Saturated & Cartpole, Circle Packing, Coding Exercises, LABS, Min-Max Distance, NAS-Bench-201, Reward Function Search, Software Repair, Sorting Network, TSP & 10 \\
Headroom & ALE-Bench Lite, Autocorrelation 1, Autocorrelation 2, BBOB, Eigenvalues, GPU Kernels, HPO Surrogate, NanoGPT Recipe, Optimizer Search, Topology Optimisation & 10 \\
\bottomrule
\end{tabularx}
}
\end{table}

\begin{figure}[H]
  \centering
  \includegraphics[width=\linewidth]{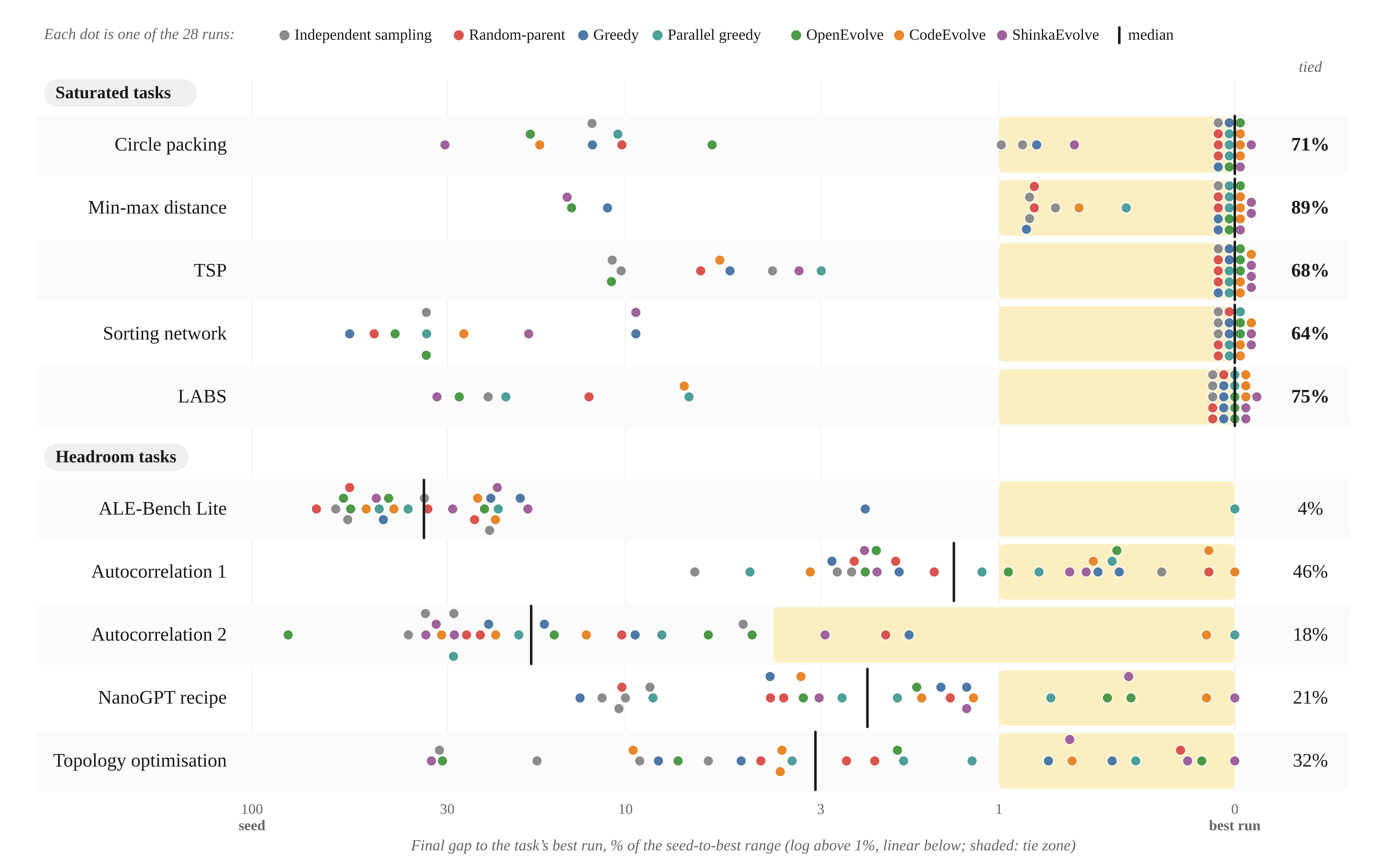}
  \caption{\textbf{Where first-stage screening runs end on five saturated and five headroom tasks.} Each dot is one of the 28 first-stage runs of a task, placed by its final gap to the task's best run in \% of the seed-to-best range (100 = seed at the left, 0 = best run at the right; log above 1\% and linear below). The shaded band is the tie zone, the black bar marks the median run, and the right-hand column gives the share of runs tied with the best run.}
  \label{fig:1}
\end{figure}

Figure~\ref{fig:1} shows where every run ends on ten of the first-stage tasks. On the five \textbf{\emph{saturated tasks}} the runs pile up at the best run, the median run (black bar) sits at the best score, and every method reaches that score at least once. A Friedman test on these five tasks (Appendix B) separates the models on all five but the methods on none, and the model separation disappears without Haiku, which on most of them never reaches the best score. Saturated tasks therefore cannot rank search methods, and neither can the published comparisons on Circle Packing \citep{lange2025shinkaevolveopenendedsampleefficientprogram,assumpcao2026codeevolveopensourceevolutionary,beck2026hillsamplingtesttimescaling}. The other five saturated tasks (Cartpole, Coding Exercises, NAS-Bench-201, Reward Function Search and Software Repair) end exactly at the task maximum in at least 85\% of their runs, so analyses across the first-stage runs use the remaining 15 tasks (Section 5.2). On the five \textbf{\emph{headroom tasks}} the runs spread out, few finish tied, and the median ends outside the shaded tie zone, the band within which a run counts as tied with the best. That zone is wider for noisier scorers.

\textbf{Headroom is necessary but not sufficient. }Even on headroom tasks, a single run per model and method separates the methods only on ALE-Bench Lite (Appendix B), so ranking methods also needs several seeds. These two findings set the design of the rest of the study, summarised in Table~\ref{tab:4}.

\begin{table}[tbp]
  \centering\small
  \caption{\textbf{Design overview: the parts of the study, with the tasks, models, methods and seeds each uses.}}
  \label{tab:4}
  {\setlength{\tabcolsep}{3.5pt} \renewcommand{\arraystretch}{1.12}
  \small
\begin{tabularx}{\linewidth}{>{\raggedright\arraybackslash}p{0.95in} >{\raggedright\arraybackslash}X >{\raggedright\arraybackslash}p{1.22in} >{\raggedright\arraybackslash}p{1.12in} >{\centering\arraybackslash}p{0.33in} >{\raggedright\arraybackslash}p{1.15in}}
\toprule
\textbf{Part of the study} & \textbf{Tasks} & \textbf{Models} & \textbf{Methods} & \textbf{Seeds} & \textbf{Used in} \\
\midrule
First stage & All 20 tasks & 4 Claude models & 7 methods (Table 2) & 1 & Sections 3.5, 4.3, 5.2 and 7, App.\ B \\
Second stage & 6 tasks chosen after the first stage & 9 models in 3 families & 7 methods (Table 2) & 5 & Sections 4, 5 and 7.3 \\
Strong-start test & 5 headroom tasks & Sonnet, Opus 5.5 & Greedy, BG & 5 & Section 4.3 \\
Cross-family test & 6 second-stage tasks & Codex (2), Qwen (3) & Greedy, Parallel Greedy, BG & 5 & Sections 4.3, 7.1 \\
Compute budget test & 3 headroom tasks & Sonnet & Greedy, BG & 5 & Section 6.1 \\
Restart test & 3 development tasks & Sonnet & Greedy with restarts & 5 & Section 6.2 \\
Unseen-task tests & 6 unseen tasks & Sonnet; Opus 5.5, Haiku & Greedy, BG, SFG & 8 & Sections 7.1, 7.2 \\
SFPG test & 4 unseen tasks & Opus 5.5, Haiku; Sol, Luna & SFPG & 5 & Section 7.3 \\
\bottomrule
\end{tabularx}
}
\end{table}

The second stage runs every method with five seeds on six headroom tasks (ALE-Bench Lite, Autocorrelation 1, Autocorrelation 2, Eigenvalues, NanoGPT Recipe and Topology Optimisation), now with all nine models of the three families, and unless a result says otherwise, method and model comparisons use these six tasks with five seeds. The refinements were designed on a separate set of development tasks and tested on six unseen tasks (Section 7), so ``unseen'' means unseen by the design of the refinements. Four of the six unseen tasks also belong to the second-stage grid.

\section{Comparing search methods}
\label{sec:4}

This section compares the search methods. Section 4.1 ranks them at equal computational cost in each computational cost unit. At equal computational cost, the two greedy methods match or beat the published systems, and Greedy beats Independent Sampling for Claude and Codex (Section 4.2). Building on the best program raises the best score about three times as much per net token as building on another parent, for Codex and Qwen, and running several greedy chains in parallel reaches a higher score at equal computational cost for Claude and Codex (Section 4.3). Additional results of this section, with estimates and 95\% intervals, are in Appendix E.

\subsection{Matched computational cost comparison}
\label{sec:4.1}

\begin{figure}[tbp]
  \centering
  \includegraphics[width=\linewidth]{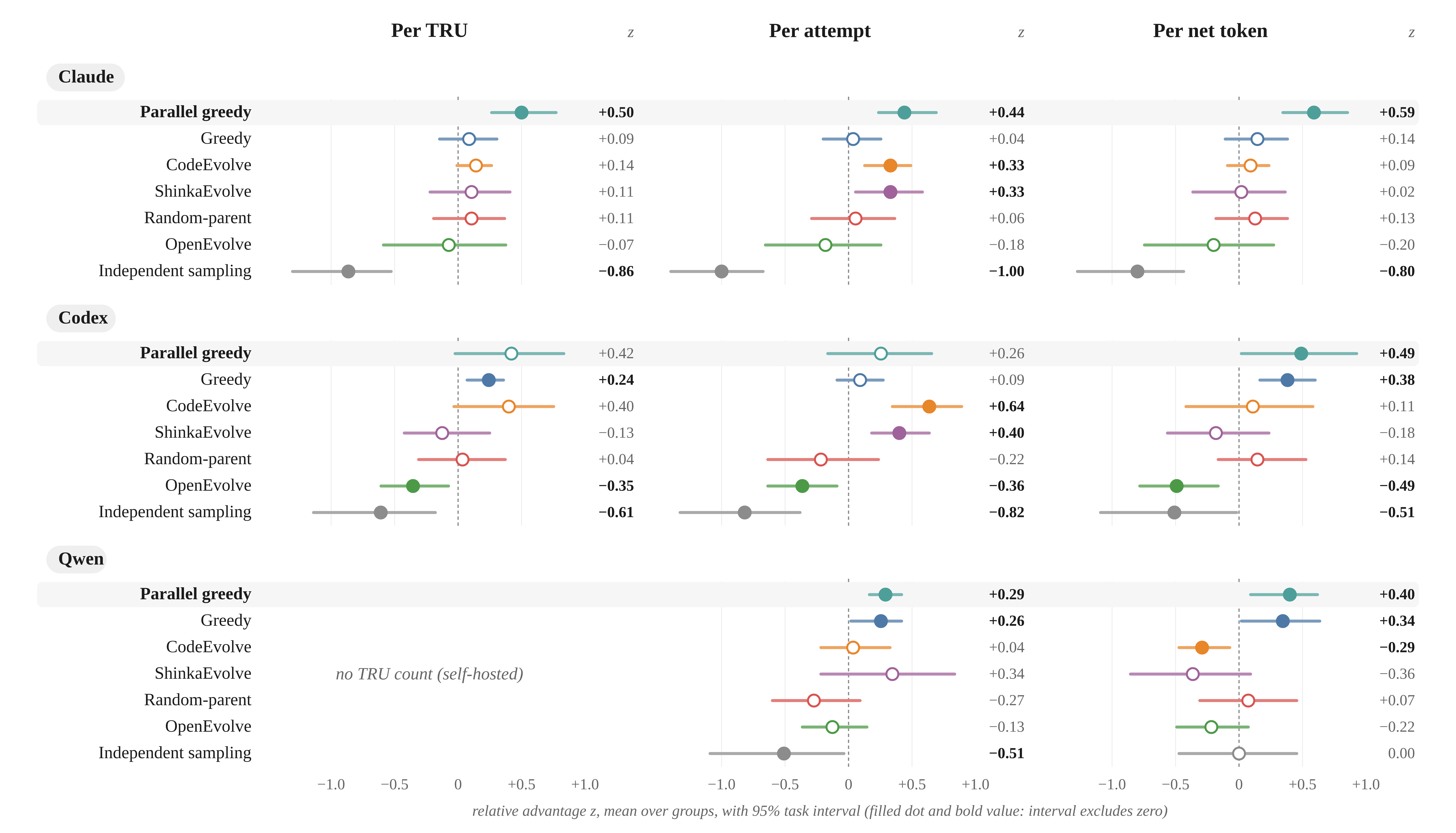}
  \caption{\textbf{Relative advantage of the seven search methods by computational cost unit and model family.} Dots show the mean relative advantage z over the task, model and seed groups of each family, compared at equal TRU, equal attempts and equal net tokens, with lines for the 95\% task interval and the value beside each panel. Filled dots and bold values mark intervals that exclude zero. Methods keep the same order in every panel. Qwen is self-hosted and has no TRU count.}
  \label{fig:2}
\end{figure}

\textbf{Ranking by computational cost unit.} Figure~\ref{fig:2} ranks all seven methods by relative advantage under each computational cost unit. These ranks follow point estimates, and most neighbouring ranks lie inside each other's 95\% intervals.

\begin{itemize}
  \item When computational cost is counted in attempts, Parallel Greedy leads (+0.44), just ahead of ShinkaEvolve and CodeEvolve (+0.33 each) for Claude. CodeEvolve leads for Codex and ShinkaEvolve leads for Qwen.
  \item When computational cost is counted in net tokens, Parallel Greedy ranks first in all three families (+0.59 for Claude, +0.49 for Codex and +0.40 for Qwen), with intervals above zero.
  \item When computational cost is counted in TRU, Parallel Greedy ranks first for Claude (+0.50) and is level with CodeEvolve for Codex (+0.42 against +0.40).
\end{itemize}

\begin{figure}[tbp]
  \centering
  \includegraphics[width=\linewidth]{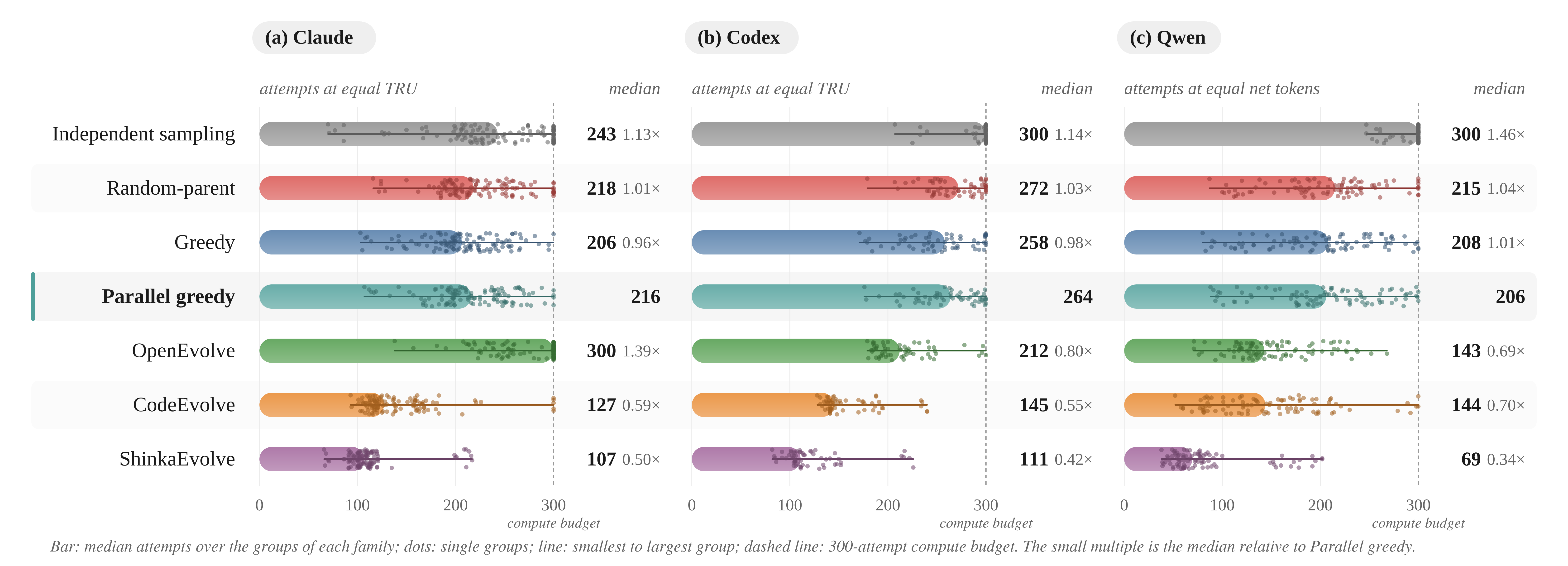}
  \caption{\textbf{Attempts made when the computationally cheapest run of each group ends, by method and model family.} Bars show the median over the task, model and seed groups of each family, lines the smallest to largest value and dots single groups. The dashed line marks the 300-attempt compute budget, and the column on the right gives each median and its multiple of Parallel Greedy's median.}
  \label{fig:3}
\end{figure}

\begin{figure}[tbp]
  \centering
  \includegraphics[width=\linewidth]{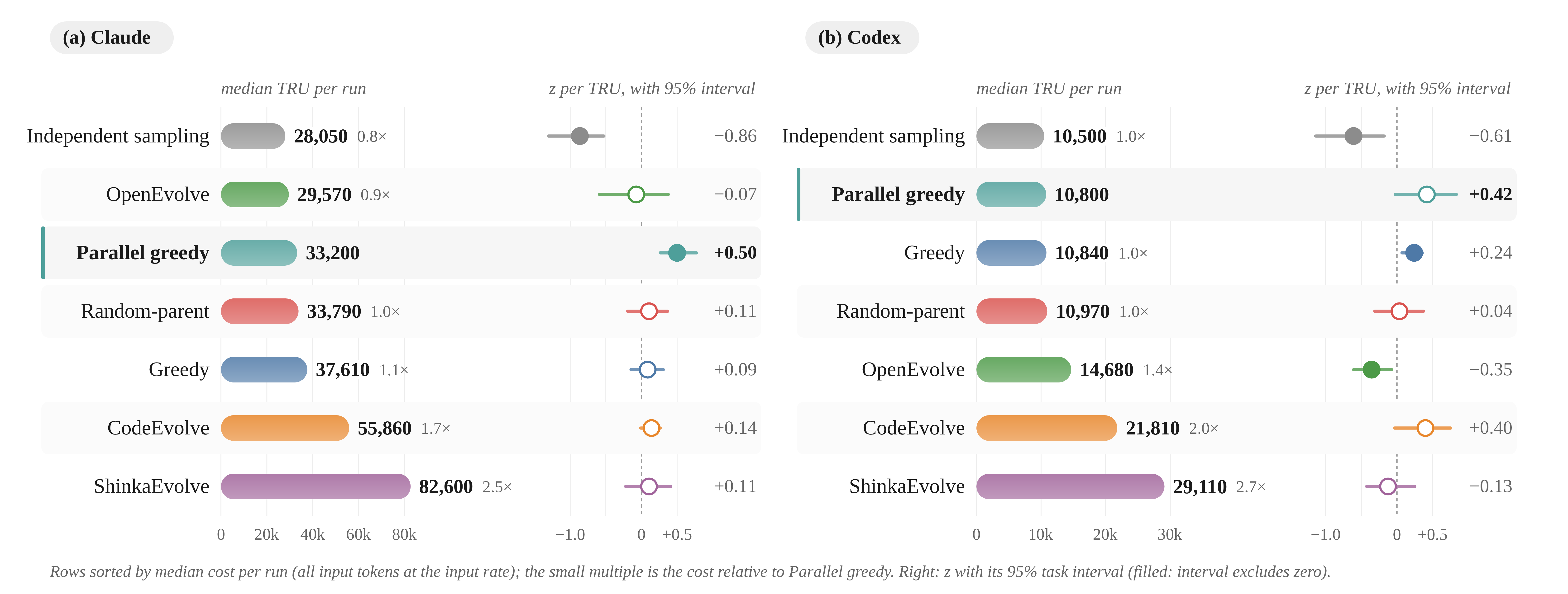}
  \caption{\textbf{Computational cost against quality.} In each family the methods are sorted by median TRU per run (all input tokens at the input rate), drawn as bars with the cost as a multiple of Parallel Greedy's. The right-hand column gives each method's mean relative advantage z at equal TRU with its 95\% task interval, filled when the interval excludes zero.}
  \label{fig:4}
\end{figure}

\textbf{Computational cost of one attempt.} The search methods require very different amounts for one attempt. Each ShinkaEvolve and CodeEvolve prompt carries earlier programs, and extra calls summarise or edit prompts. With Claude, their median run uses 16.3 and 11.2 million net tokens, against 4.6 million for Parallel Greedy, and uses 82,600 and 55,860 TRU, against 33,200 (Figure~\ref{fig:4}). At equal computational cost they therefore make fewer attempts. When the computationally cheapest run of a task, model and seed group ends, a ShinkaEvolve run has made a median of 107 attempts with Claude and 111 with Codex, and a CodeEvolve run 127 and 145, against 216 and 264 for Parallel Greedy (Figure~\ref{fig:3}). At equal net tokens with Qwen, the median ShinkaEvolve run has made 69 attempts and the median Parallel Greedy run 206.

\begin{table}[tbp]
  \centering\small
  \caption{\textbf{Net tokens per run and score levels, by method and model family.} Bold marks the best score in each family.}
  \label{tab:5}
  {\setlength{\tabcolsep}{3.5pt} \renewcommand{\arraystretch}{1.04}
  \small
\setlength{\tabcolsep}{5pt}\newsavebox{\tbox}\begin{lrbox}{\tbox}\begin{tabular}{l l r r r}
\toprule
\textbf{Family} & \textbf{Method} & \textbf{\shortstack[r]{Net tokens\\per run\\($\times$ median)}} & \textbf{\shortstack[r]{Score at\\300 attempts}} & \textbf{\shortstack[r]{Score at 1$\times$\\median net tokens}} \\
\midrule
Claude & ShinkaEvolve & 3.24× & 0.883 & 0.865 \\
 & CodeEvolve & 2.41× & 0.878 & 0.866 \\
 & OpenEvolve & 1.00× & 0.823 & 0.821 \\
\cmidrule(l){2-5}
 & Greedy & 1.00× & 0.869 & 0.869 \\
 & Parallel Greedy & 0.98× & \tabbold{0.892} & \tabbold{0.892} \\
\midrule
Codex & ShinkaEvolve & 4.27× & 0.868 & 0.796 \\
 & CodeEvolve & 2.90× & \tabbold{0.885} & \tabbold{0.855} \\
 & OpenEvolve & 2.30× & 0.793 & 0.762 \\
\cmidrule(l){2-5}
 & Greedy & 0.99× & 0.838 & 0.838 \\
 & Parallel Greedy & 0.98× & 0.829 & 0.829 \\
\midrule
Qwen & ShinkaEvolve & 3.95× & \tabbold{0.809} & 0.740 \\
 & CodeEvolve & 1.61× & 0.764 & 0.746 \\
 & OpenEvolve & 1.29× & 0.767 & 0.744 \\
\cmidrule(l){2-5}
 & Greedy & 0.98× & 0.787 & 0.783 \\
 & Parallel Greedy & 0.94× & 0.792 & \tabbold{0.792} \\
\bottomrule
\end{tabular}\end{lrbox}
\begin{minipage}{\wd\tbox}\usebox{\tbox}
\end{minipage}
}
\end{table}

Table~\ref{tab:5} gives each method's score at 300 attempts and at the median net tokens of its group. A ranking per attempt and a ranking per net token therefore measure different things, and they give different winners. Here, score is the mean best score of a run, as a share of the task range (0 is the median seed-program score and 1 is the best score any run of that model family reached on the task). Net tokens per run is the median, over a method's runs, of a run's net tokens divided by the median of its task, model and seed group. Pooled over families at 300 attempts, ShinkaEvolve is +0.022 ± 0.019 of the task range above Greedy, CodeEvolve +0.011 ± 0.013 (not a clear lead) and OpenEvolve −0.037 ± 0.030. ShinkaEvolve needs 2.37 times the net tokens to reach the final score of Parallel Greedy (95\% interval from 1.07 times, with no upper bound because in 10.7\% of resamples it never reaches that score), and OpenEvolve never reaches the final score of either greedy method. The added parts of the published systems therefore give no clear advantage at equal computational cost.

\textbf{Computational cost against quality.} Figure~\ref{fig:4} shows each method's median computational cost per run beside its relative advantage per computational cost unit. In both families no method is both computationally cheaper and better than Parallel Greedy. With Claude it is among the computationally cheaper methods and has the highest relative advantage. With Codex the four control methods all use about 11,000 TRU per run, against 21,810 TRU for CodeEvolve and 29,110 TRU for ShinkaEvolve, and CodeEvolve reaches about the same relative advantage as Parallel Greedy at twice its computational cost.

\begin{figure}[tbp]
  \centering
  \includegraphics[width=0.85\linewidth]{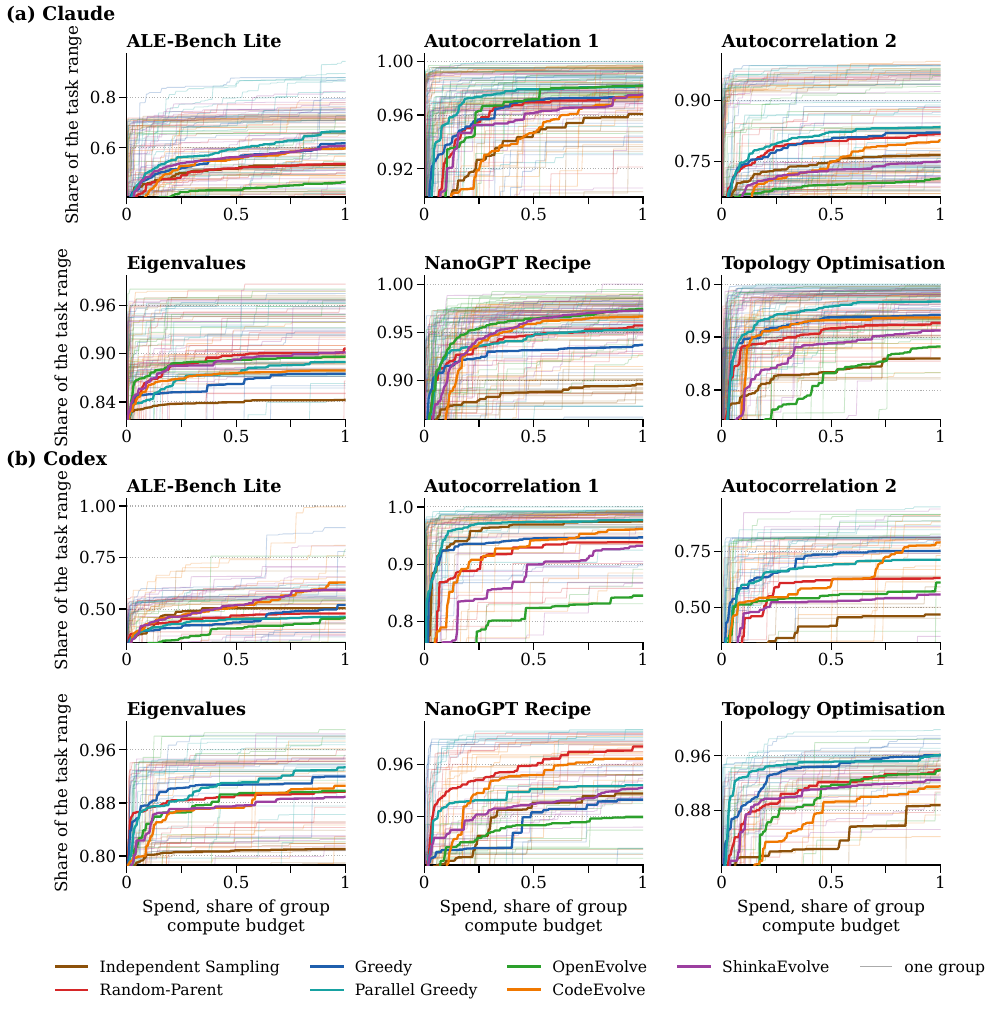}
  \caption{\textbf{Share of the task range against computational cost, per task and model family.} Computational cost is scaled so that each task, model and seed group's computationally cheapest run ends at the right edge. Thin lines show single groups and thick lines the mean of the task's groups. Share of the task range is defined as in Table~\ref{tab:5}.}
  \label{fig:5}
\end{figure}

\textbf{Per task at equal computational cost.} Figure~\ref{fig:5} shows the same comparison per task, as the share of the task range a method has reached at each level of computational cost. Each group's computational cost is scaled so that its computationally cheapest run ends at the right edge. All runs are still going there, so every line compares the methods at equal computational cost, the point where the per-TRU ranking is read. At that point Parallel Greedy has the highest mean share on four of the six tasks with Claude (on Autocorrelation 1 level with OpenEvolve) and on three with Codex (on Topology Optimisation level with Greedy). Random-Parent leads on Eigenvalues with Claude and on NanoGPT Recipe with Codex, OpenEvolve leads on NanoGPT Recipe with Claude, and CodeEvolve leads on ALE-Bench Lite and Autocorrelation 2 with Codex. On several tasks the leading methods lie within 0.01 of the task range of each other.

\subsection{To search or not to search?}
\label{sec:4.2}

Earlier work disagrees on what the search method should do. OpenEvolve, ShinkaEvolve and CodeEvolve add archives, program crossover and prompt rewriting to a simple search, on the premise that these parts improve results \citep{sharma2025openevolve,lange2025shinkaevolveopenendedsampleefficientprogram,assumpcao2026codeevolveopensourceevolutionary}. Other studies report that Independent Sampling, with no search at all, is competitive \citep{gideoni2026simplebaselinescompetitivecode,li2026dictionariesdarwinsetlevelselection}. We test both claims against Greedy at equal net tokens and, for Claude and Codex, at equal TRU, because the computational cost unit decides the winner. At equal computational cost, the first claim does not hold in any family, and the second does not hold for Claude and Codex.

\textbf{What extra machinery adds over Greedy.} Greedy and Parallel Greedy match or beat the published systems in every family at equal computational cost.

\begin{itemize}
  \item Measured in net tokens, no published system is clearly better than either greedy method in any family. There are 18 pairings, two greedy methods against three published systems in three families, and each pairing pools the six tasks, the models and the seeds of its family. A greedy method is clearly better in 10 of the 18 pairings. These are all six for Qwen, both greedy methods against OpenEvolve for Codex, and Parallel Greedy against OpenEvolve and CodeEvolve for Claude. The other 8 are level.
  \item TRU counts (Claude and Codex only) give the same picture, with no published system clearly better and both greedy methods clearly ahead of OpenEvolve for Codex.
  \item Counting computational cost per attempt ignores the extra tokens that the published systems use. Even then, no published system has a clear net win over Greedy in any family, and OpenEvolve trails it. ShinkaEvolve's small lead in mean score requires many tokens. It needs about 2.4 times the net tokens to reach the final score of Parallel Greedy, and OpenEvolve never reaches the final score of either greedy method.
\end{itemize}

\begin{table}[tbp]
  \centering\small
  \caption{\textbf{Paired net win of Greedy and Parallel Greedy over each published method and over Independent Sampling, by model family and computational cost unit.} Per attempt is read at the end of the run. Qwen is self-hosted and has no TRU count.}
  \label{tab:6}
  {\setlength{\tabcolsep}{1.5pt} \renewcommand{\arraystretch}{1.04}
  \small
\begin{tabularx}{\linewidth}{@{}l@{\hspace{6pt}}>{\raggedright\arraybackslash}p{0.78in} *{6}{C}@{}}
\toprule
 & & \multicolumn{3}{c}{\textbf{Greedy}} & \multicolumn{3}{c}{\textbf{Parallel Greedy}} \\
\cmidrule(lr){3-5}\cmidrule(lr){6-8}
\textbf{Family} & \textbf{Opponent} & \textbf{Per attempt} & \textbf{Per net token} & \textbf{Per TRU} & \textbf{Per attempt} & \textbf{Per net token} & \textbf{Per TRU} \\
\midrule
Claude & ShinkaEvolve & −0.15\,±\,0.33 & +0.05\,±\,0.30 & −0.03\,±\,0.33 & +0.06\,±\,0.30 & +0.28\,±\,0.30 & +0.23\,±\,0.32 \\
 & CodeEvolve & −0.14\,±\,0.28 & +0.13\,±\,0.26 & +0.01\,±\,0.29 & +0.12\,±\,0.35 & \tabbold{+0.36\,±\,0.25} & +0.27\,±\,0.28 \\
 & OpenEvolve & +0.13\,±\,0.38 & +0.15\,±\,0.35 & +0.08\,±\,0.40 & +0.28\,±\,0.36 & \tabbold{+0.39\,±\,0.31} & +0.29\,±\,0.36 \\
\cmidrule(l){2-8}
 & Independent Sampling & \tabbold{+0.45\,±\,0.17} & \tabbold{+0.43\,±\,0.17} & \tabbold{+0.42\,±\,0.18} & \tabbold{+0.66\,±\,0.07} & \tabbold{+0.63\,±\,0.08} & \tabbold{+0.65\,±\,0.07} \\
\midrule
Codex & ShinkaEvolve & −0.13\,±\,0.17 & +0.20\,±\,0.27 & +0.10\,±\,0.23 & −0.10\,±\,0.37 & +0.27\,±\,0.43 & +0.10\,±\,0.47 \\
 & CodeEvolve & −0.27\,±\,0.37 & +0.03\,±\,0.43 & −0.03\,±\,0.40 & −0.10\,±\,0.40 & +0.30\,±\,0.50 & +0.13\,±\,0.47 \\
 & OpenEvolve & \tabbold{+0.30\,±\,0.13} & \tabbold{+0.47\,±\,0.23} & \tabbold{+0.33\,±\,0.17} & \tabbold{+0.33\,±\,0.20} & \tabbold{+0.43\,±\,0.20} & \tabbold{+0.30\,±\,0.20} \\
\cmidrule(l){2-8}
 & Independent Sampling & \tabbold{+0.47\,±\,0.20} & \tabbold{+0.47\,±\,0.20} & \tabbold{+0.43\,±\,0.23} & \tabbold{+0.50\,±\,0.33} & +0.47\,±\,0.33 & +0.47\,±\,0.33 \\
\midrule
Qwen & ShinkaEvolve & −0.02\,±\,0.38 & \tabbold{+0.41\,±\,0.30} & \tabno & −0.04\,±\,0.29 & \tabbold{+0.40\,±\,0.27} & \tabno \\
 & CodeEvolve & +0.24\,±\,0.20 & \tabbold{+0.44\,±\,0.29} & \tabno & +0.22\,±\,0.22 & \tabbold{+0.46\,±\,0.24} & \tabno \\
 & OpenEvolve & +0.22\,±\,0.20 & \tabbold{+0.39\,±\,0.17} & \tabno & +0.31\,±\,0.09 & \tabbold{+0.52\,±\,0.14} & \tabno \\
\cmidrule(l){2-8}
 & Independent Sampling & +0.36\,±\,0.31 & +0.18\,±\,0.47 & \tabno & +0.44\,±\,0.23 & +0.23\,±\,0.42 & \tabno \\
\bottomrule
\end{tabularx}
\par\vspace{2pt}{\footnotesize\raggedright $\pm$ is the larger side of the 95\% interval by task. Bold marks a clear difference.\par}
}
\end{table}

\textbf{What building on earlier programs adds over sampling.} With Claude and Codex, Greedy beats Independent Sampling at equal computational cost in all three computational cost units, attempts, net tokens and TRU, and Qwen shows no clear difference between the two (Table~\ref{tab:6}). In Table~\ref{tab:6}, a positive net win favours Greedy or Parallel Greedy. The earlier reports \citep{gideoni2026simplebaselinescompetitivecode,li2026dictionariesdarwinsetlevelselection} used settings where methods are hard to separate, such as one model and a small fixed compute budget per run\citep{gideoni2026simplebaselinescompetitivecode}, or small open models at matched model calls \citep{li2026dictionariesdarwinsetlevelselection}. On headroom tasks and with stronger models, search earns its computational cost. Section 4.3 measures how much of this improvement comes from the choice of parent.

\subsection{Sources of the improvements}
\label{sec:4.3}

This subsection measures where the improvement of Greedy comes from, first from the choice of parent and then from running several greedy chains in parallel. Building on the best program is not a particularly new idea, however, the new evidence here is the size of its effect per net token and whether the effect holds in every model family.

\textbf{Improvement per token of the best parent.} We compare attempts that build on the current best program with attempts that build on any other program, both taken from the same 10-attempt window so that they come from the same stage of a run. The improvement-per-token ratio is
\begin{equation*} R = \frac{\Delta_{\mathrm{best}} / T_{\mathrm{best}}}{\Delta_{\mathrm{other}} / T_{\mathrm{other}}} \end{equation*}

where $\Delta$ is the rise in the run's best score beyond the task's repeat noise, as a share of the task range, and $T$ is the net tokens spent, each summed over the attempts of one kind. A ratio of R = 1 would mean that the parent does not matter. R counts progress only when the best score rises, so an attempt from another parent must first close the gap to the best. This favors the best parent by construction, and we therefore read R as the practical benefit of the choice and do not claim a clean causal effect. We compute R over the Parallel Greedy attempts on the six second-stage tasks.

\begin{figure}[tbp]
  \centering
  \includegraphics[width=0.85\linewidth]{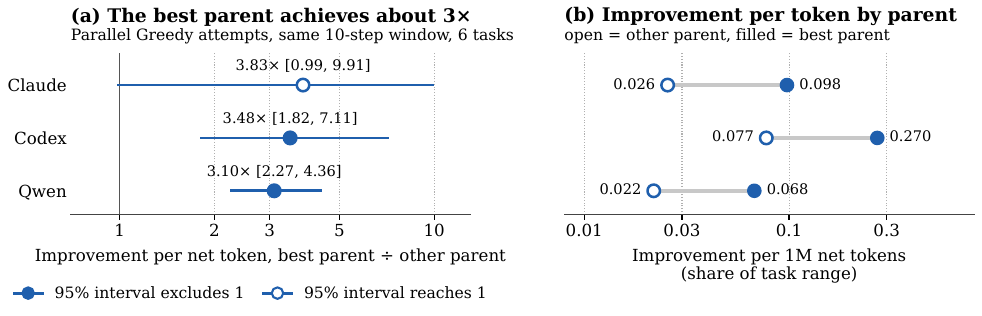}
  \caption{\textbf{Improvement-per-token ratio R of the best parent over other parents, and improvement per million net tokens for each kind of parent, by model family.} (a) R with 95\% intervals. (b) Best parent (filled) and other parents (open).}
  \label{fig:6}
\end{figure}

For Codex and Qwen, an attempt that builds on the best program raises the best score about three times as much per net token as an attempt built on another parent (Figure~\ref{fig:6}a). Claude's first-stage runs, with one seed, give a similar ratio, but its interval reaches 1.

\textbf{Strong-start test.} This test checks whether the effect only reflects repair of the weak seed program that every other run starts from, which we call the weak start. The strong start replaces that seed with one program per task, taken from an earlier first-stage run of Haiku 4.5 or Opus 4.7 that had already closed about 90\% of the headroom (between 0.88 and 0.92). Greedy and BG with Sonnet and Opus 5.5 then run from the strong start on five headroom tasks, and each run is paired with the matching weak-start run. From a strong start, less of the improvement comes in the first 30 attempts, yet most strong-start runs still improve beyond the task's repeat noise.

\begin{figure}[tbp]
  \centering
  \includegraphics[width=.85\linewidth]{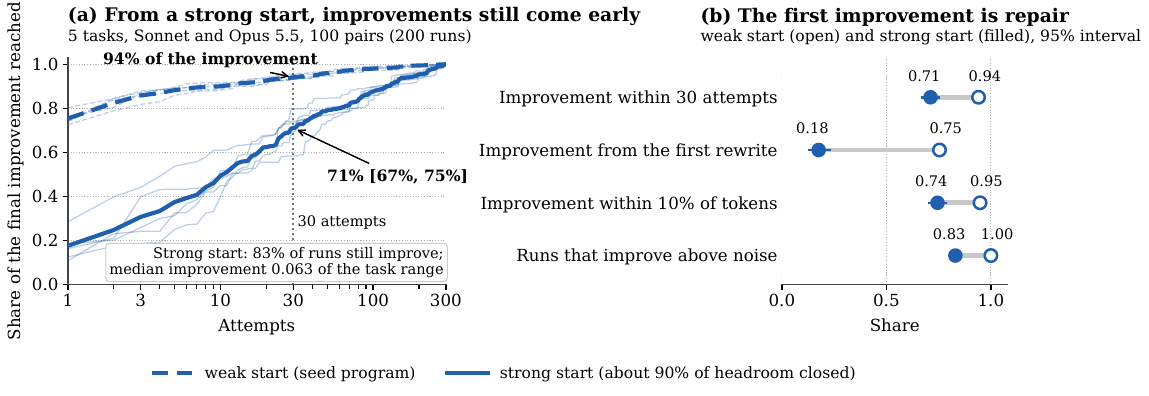}
  \caption{\textbf{Improvement over attempts for Greedy and BG from a weak and a strong start.} (a) Share of the final improvement reached by each attempt, with thick lines for all pairs and thin lines for single seeds. (b) Four measures of early improvement for the weak start (open) and the strong start (filled), with 95\% intervals.}
  \label{fig:7}
\end{figure}

Figure~\ref{fig:7} shows when the improvement comes. From the weak start, the first rewrite alone brings 75\% of a run's final improvement. From the strong start, it brings only 18\%. The large first step from a weak start is therefore repair of the weak seed.

Building on the best program therefore gives a large improvement per net token for Codex and Qwen, and the improvement persists from a strong start.

\textbf{Parallel chains.} Running several greedy searches at once is the last change we test. Parallel Greedy runs four of them, called chains, side by side, and the chains share their best program every 10 attempts.

\begin{itemize}
  \item \emph{Claude and Codex improve from parallel chains}. In the second-stage grid, Parallel Greedy clearly beats a single chain for Claude in every computational cost unit (Figure~\ref{fig:6}a). For Codex, the same grid shows no clear difference, and the evidence comes from a separate cross-family test. This test measures the improvement at matched net tokens for Codex and Qwen on the six headroom tasks (30 task-seed clusters). Codex clearly improves in it (Figure~\ref{fig:6}b). The two Codex results differ because the second-stage result is the paired difference at the end of the run.
  \item \emph{Qwen shows no clear improvement from parallel chains}, on shared-environment scores or on the scores each method logged itself, which matches its results in Sections 4.2, 5.2 and 7.1. One explanation, which we did not test, is that Qwen finds fewer real improvements per attempt. The chains then have less to share, and splitting the compute budget roughly cancels the benefit.
\end{itemize}

\begin{figure}[tbp]
  \centering
  \includegraphics[width=.85\linewidth]{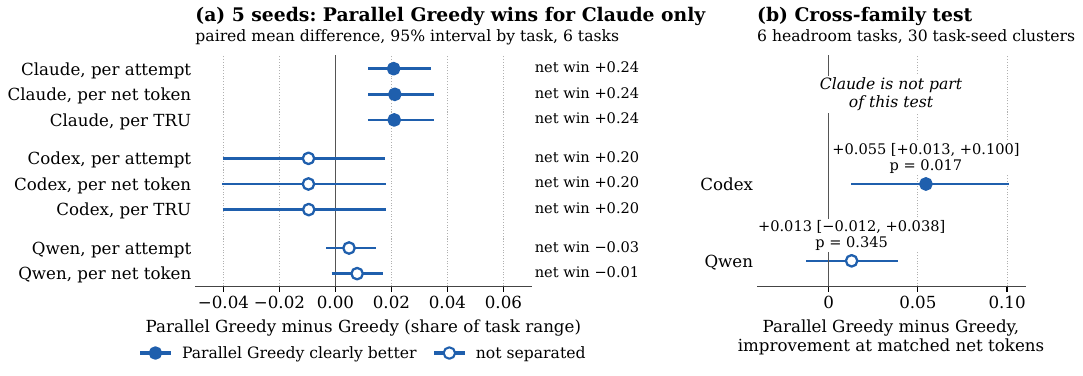}
  \caption{\textbf{Difference between Parallel Greedy and Greedy, by model family.} (a) Paired mean difference, Parallel Greedy minus Greedy, as a share of the task range, with 95\% intervals by task and the net win beside each row. (b) The cross-family test, improvement at matched net tokens for Codex and Qwen with 95\% intervals.}
  \label{fig:8}
\end{figure}

\FloatBarrier
\section{Comparing proposer models}
\label{sec:5}

This section compares the models at equal computational cost and sets the model effect beside the method effect. Section 5.1 compares the models of each family per net token and per TRU, and Section 5.2 reports the model effect and the method effect side by side, as the chance that one setting beats another on the same task. Additional results of this section, with estimates and 95\% intervals, are in Appendix E.

\subsection{Comparing models at equal computational cost}
\label{sec:5.1}

A stronger model requires more compute per attempt, and per net token it still wins in every family. Over 1,887 runs, the strongest model of each family clearly beats the weakest (Figure~\ref{fig:7}a). Opus 5.5 beats Haiku, Sol beats Luna, and both 27B Qwen models beat the 9B model. Per TRU, the result narrows, and the computationally cheaper Codex model is level with the stronger one (Figure~\ref{fig:7}b). Qwen is self-hosted and so has no TRU count.

\begin{figure}[tbp]
  \centering
  \includegraphics[width=.85\linewidth]{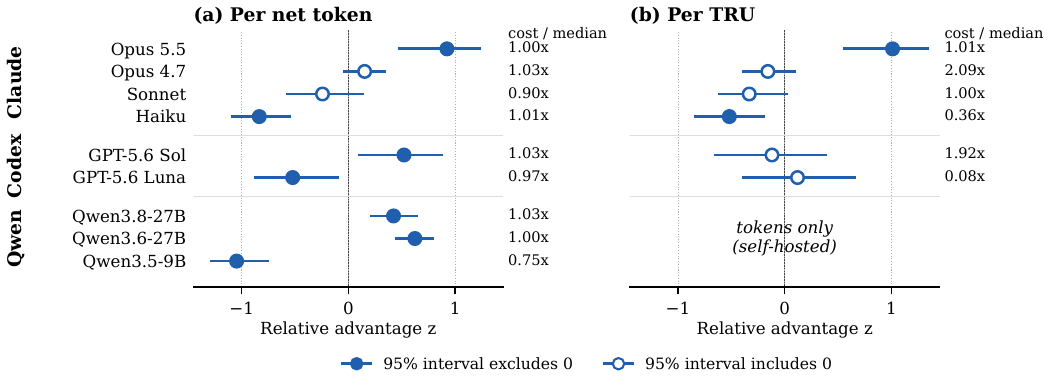}
  \caption{\textbf{Relative advantage z of each model per net token and per TRU, by family.} Panel (a) counts computational cost in net tokens, and panel (b) counts it in TRU. The numbers to the right of each panel give each model's computational cost per run as a multiple of the group median.}
  \label{fig:9}
\end{figure}

\subsection{Model and search method side by side}
\label{sec:5.2}

This subsection reports the model effect and the method effect side by side, as \emph{the chance that the better setting beats the other on the same task, per net token}, from the Bradley-Terry fit of Section 3.4. To measure the model effect, we compare the strongest with the weakest model of each family, both with Independent Sampling (Opus 5.5 and Haiku, Sol and Luna, Qwen3.6-27B and Qwen3.5-9B). The method effect sets Parallel Greedy, the best method, and the average of the six other methods each against Independent Sampling. In the additive fit, a method's improvement is the same for every model of a family.

\begin{figure}[tbp]
  \centering
  \includegraphics[width=\linewidth]{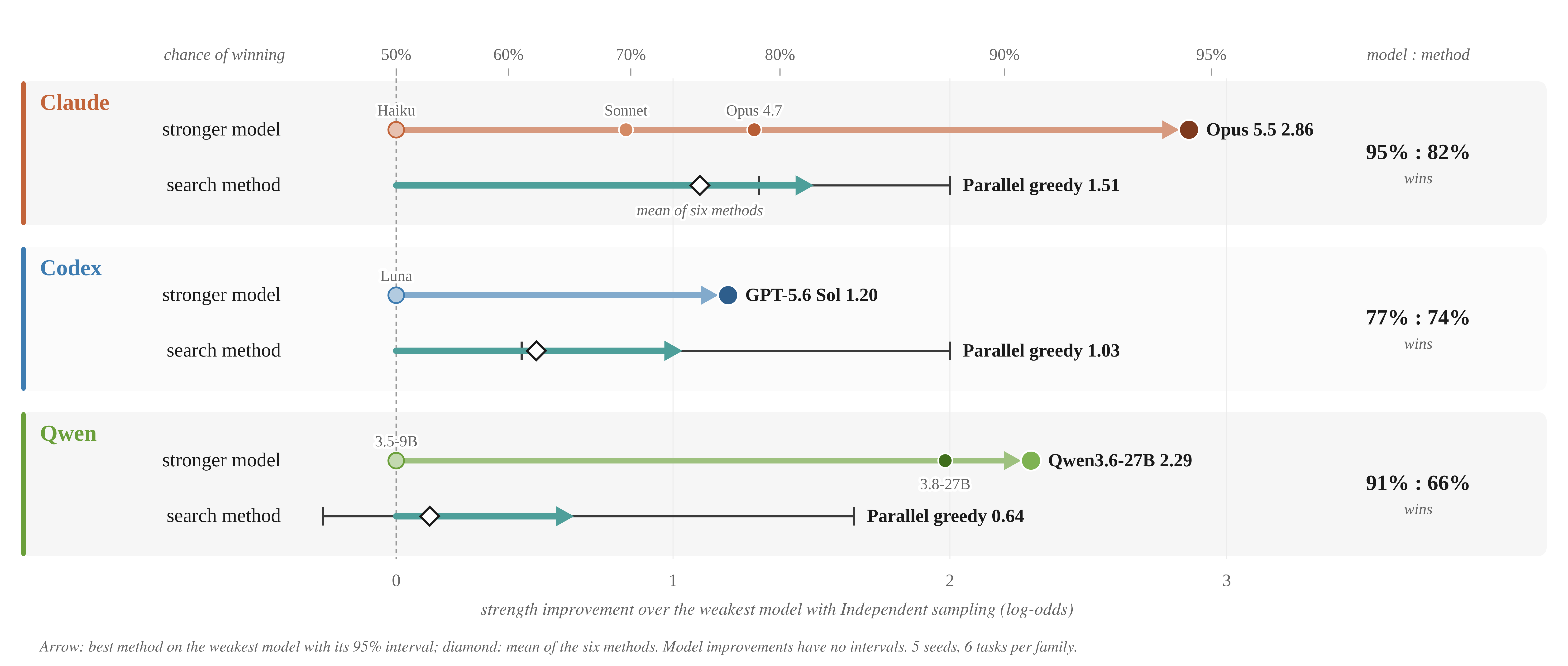}
  \caption{\textbf{Bradley-Terry strength per net token of the stronger models and of the search methods on the weakest model, by family.} The model lane runs from the weakest to the strongest model, both with Independent Sampling, with the intermediate models as small dots and without intervals. The search lane shows the best method on the weakest model as an arrow with its 95\% interval and the mean of the six methods as a diamond, over 5 seeds and 6 tasks per family. The top scale converts each strength improvement into the chance of winning, and the right-hand column gives this chance for the strongest model and for the best method.}
  \label{fig:10}
\end{figure}

A stronger model achieves the most in every family, and its lead over the weakest model is clear in all three (Table~\ref{tab:7}, Figure~\ref{fig:10}). Parallel Greedy has a clear lead over Independent Sampling for Claude and Codex, and its lead for Qwen is not clear. Its lead is smaller than the model's for Claude and Qwen and about the same for Codex. The average method leads by less than Parallel Greedy in every family.

We named Parallel Greedy the best method after we saw the results. Its column is therefore an upper estimate of the method effect, and the six-method average is a lower estimate.

\begin{table}[tbp]
  \centering\small
  \caption{\textbf{Chance that the better setting beats the other on the same task, for a stronger model and for a better search method.} Values are per net token over 6 tasks and 5 seeds, with 95\% intervals.}
  \label{tab:7}
  {\setlength{\tabcolsep}{3.5pt} \renewcommand{\arraystretch}{1.04}
  \small
\begin{tabularx}{\linewidth}{@{}l l *{3}{C}@{}}
\toprule
\textbf{Family} & \textbf{Models compared} & \textbf{Strongest vs weakest model} & \textbf{Best method vs Independent Sampling}$^{a}$ & \textbf{Average method vs Independent Sampling} \\
\midrule
Claude & Opus 5.5 vs Haiku & 95\% [84, 99] & 82\% [79, 88] & 75\% [69, 82] \\
\addlinespace
Codex & Sol vs Luna & 77\% [57, 94] & 75\% [61, 88] & 62\% [49, 78] \\
\addlinespace
Qwen & Qwen3.6-27B vs Qwen3.5-9B & 91\% [86, 97] & 66\% [43, 84] & 53\% [34, 72] \\
\bottomrule
\end{tabularx}
\par\vspace{3pt}{\footnotesize\raggedright $^{a}$Parallel Greedy in every family.\par}
}
\end{table}

The first-stage runs give a second check of this order, with Claude, one seed and 15 tasks (420 runs). Table~\ref{tab:8} gives the chance of winning from the same fit for each computational cost unit. In every computational cost unit, the stronger model leads by more than the best search method, and every lead is clear. As in Table~\ref{tab:7}, the best method in each row was chosen after the results were seen.

\begin{table}[tbp]
  \centering\small
  \caption{\textbf{Chance that the better setting beats the other on the same task, for a stronger model and for a better search method, on the Claude first-stage runs over 15 tasks.} Values are given for each computational cost unit, with 95\% intervals.}
  \label{tab:8}
  {\setlength{\tabcolsep}{3.5pt} \renewcommand{\arraystretch}{1.04}
  \small
\begin{tabularx}{\linewidth}{l >{\centering\arraybackslash}X >{\centering\arraybackslash}X >{\centering\arraybackslash}X}
\toprule
\textbf{Computational cost unit} & \textbf{Opus 5.5 vs Haiku} & \textbf{Best method vs Independent Sampling} & \textbf{Average method vs Independent Sampling} \\
\midrule
Attempts & 94\% [91, 97] & CodeEvolve: 83\% [74, 90] & 79\% [71, 86] \\
Net tokens & 94\% [89, 97] & Parallel Greedy: 79\% [72, 86] & 71\% [63, 79] \\
TRU & 91\% [84, 96] & Parallel Greedy: 74\% [68, 81] & 67\% [59, 76] \\
\bottomrule
\end{tabularx}
}
\end{table}

With the model and the search method fixed, the one input left is the compute budget, which Section 6 measures next.

\section{Scaling the compute budget}
\label{sec:6}

This section measures what a larger compute budget achieves when the model and the search method are fixed. Section 6.1 adds attempts to one run, and Section 6.2 splits a fixed compute budget into several runs that each start from the seed program.

\subsection{Scaling attempts per run}
\label{sec:6.1}

\begin{figure}[tbp]
  \centering
  \includegraphics[width=\linewidth]{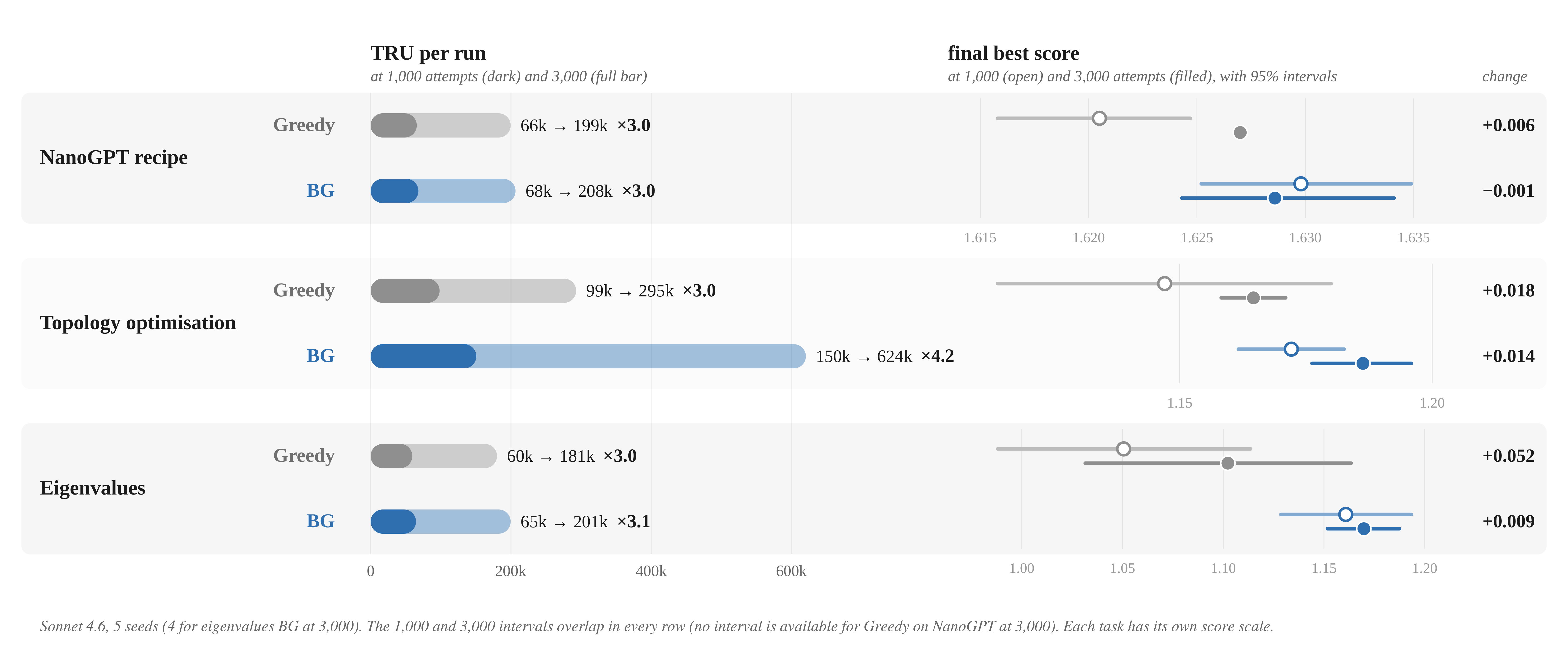}
  \caption{\textbf{Computational cost and best score at 1,000 and 3,000 attempts per run, with Sonnet on three tasks.} Left: TRU per run at 1,000 attempts (dark) and at 3,000 attempts (full bar), at list prices of 11 October 2026, with the multiple between them. Right: final best score at 1,000 (open) and 3,000 attempts (filled), as the mean over seeds with 95\% intervals on a separate scale for each task, and the change between the two.}
  \label{fig:11}
\end{figure}

We measure what a larger compute budget achieves when the model and the search method are fixed, and find diminishing returns. The test runs Greedy and BG on three headroom tasks, NanoGPT Recipe, Topology Optimisation and Eigenvalues, with up to 3,000 attempts per run. A 3,000-attempt run took 1.07 to 2.42 days of wall time on these tasks, inside the one-week limit per run. Extra compute budget beyond 1,000 attempts gives no clear improvement. Between 1,000 and 3,000 attempts the best score stays nearly flat (Figure~\ref{fig:11}), while the TRU per run keep rising (Figure~\ref{fig:11}).

Table~\ref{tab:9} lists the improvement and the downside of each compute budget step from 300 attempts on, for each task and method, and bold marks an improvement whose 95\% interval excludes zero. Improvement is in each task's own score, for Sonnet with 5 seeds per point and 4 for Eigenvalues BG at 3,000.

\begin{table}[tbp]
  \centering\small
  \caption{Improvement and computational cost per run from 300 to 3,000 attempts}
  \label{tab:9}
  {\setlength{\tabcolsep}{4pt} \renewcommand{\arraystretch}{1.04}
  \small
\begin{tabular}{l l r r r r r}
\toprule
 & & \multicolumn{2}{c}{\textbf{Improvement in final best score}} & \multicolumn{3}{c}{\textbf{Computational cost per run (TRU)}} \\
\cmidrule(lr){3-4}\cmidrule(lr){5-7}
\textbf{Task} & \textbf{Method} & \textbf{300 → 1,000} & \textbf{1,000 → 3,000} & \textbf{300} & \textbf{1,000} & \textbf{3,000} \\
\midrule
NanoGPT Recipe & Greedy & +0.011 ± 0.025 & +0.007 ± 0.007 & 20,000 & 66,000 & 199,000 \\
 & BG & \tabbold{+0.007 ± 0.006} & −0.001 ± 0.006 & 21,000 & 68,000 & 208,000 \\
\addlinespace[3pt]
Topology Optimisation & Greedy & +0.040 ± 0.071 & +0.018 ± 0.037 & 28,000 & 99,000 & 295,000 \\
 & BG & −0.005 ± 0.013 & +0.014 ± 0.016 & 38,000 & 150,000 & 624,000 \\
\addlinespace[3pt]
Eigenvalues & Greedy & −0.026 ± 0.116 & +0.052 ± 0.120 & 19,000 & 60,000 & 181,000 \\
 & BG & +0.093 ± 0.119 & +0.001 ± 0.042 & 19,000 & 65,000 & 201,000 \\
\bottomrule
\end{tabular}
}
\end{table}

Because more attempts add so little, Section 6.2 tests whether splitting a fixed compute budget into fresh runs does better.

\subsection{Splitting the compute budget with restarts}
\label{sec:6.2}

Restarts test whether a fixed compute budget reaches a better program when the search starts over. At equal net tokens, we compared one 300-attempt run with 3 runs of 100 or 6 runs of 50, each starting again from the seed program (Section 3.1). The test used Sonnet with Greedy on three development tasks (BBOB, HPO Surrogate and Optimizer Search) with 5 seeds.

\begin{figure}[tbp]
  \centering
  \includegraphics[width=\linewidth]{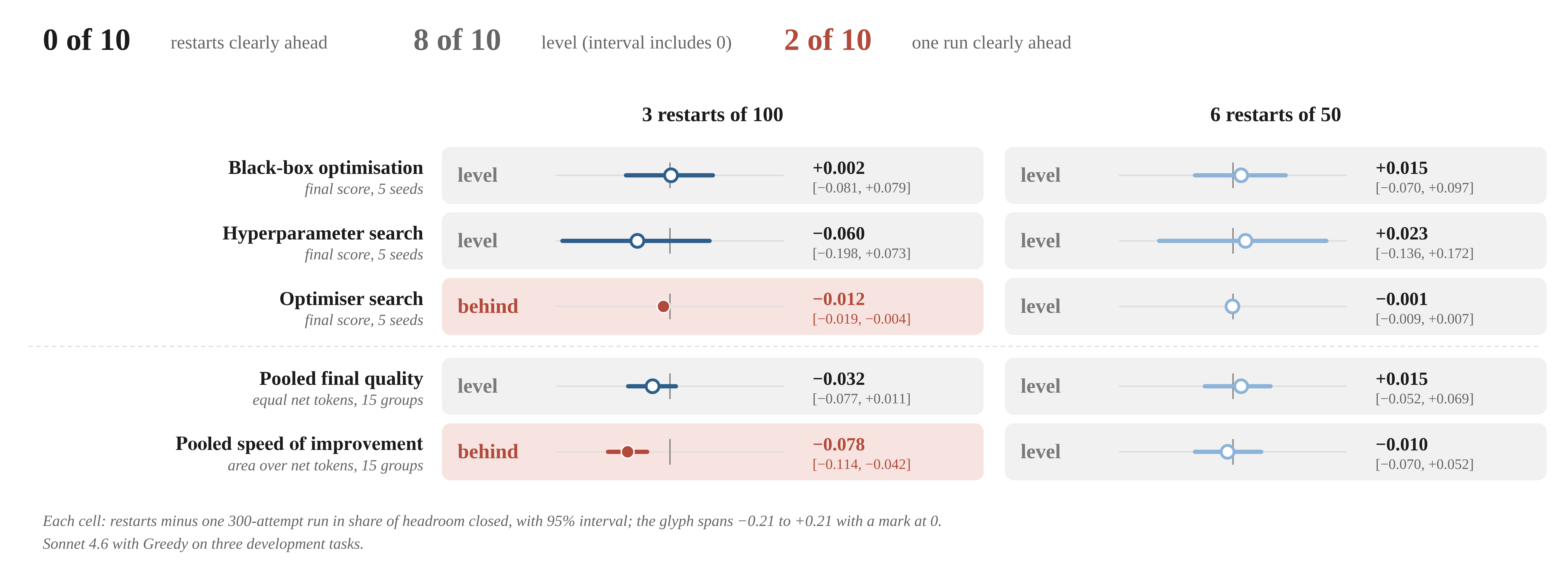}
  \caption{\textbf{Restarts against one 300-attempt run, with Sonnet and Greedy on three development tasks.} Each cell gives restarts minus one 300-attempt run in share of headroom closed, with its 95\% interval, for 3 restarts of 100 and 6 restarts of 50 attempts. The upper rows compare the final score on each task (5 seeds), and the lower rows give the pooled, paired comparisons at equal net tokens (15 groups) for final quality and for the area over net tokens. A cell reads behind when its interval lies below 0 and level when it includes 0, and the tally at the top counts the ten comparisons.}
  \label{fig:12}
\end{figure}

Restarting never beat one 300-attempt run. On one task, Optimizer Search, 3 runs of 100 end clearly below one run (Figure~\ref{fig:12}). Pooled at equal net tokens, neither option is clearly ahead (Figure~\ref{fig:12}). The area under the compute-return curve measures how quickly each option achieves quality. It is the mean share of headroom closed over the whole token budget, so a method that improves earlier scores higher. On this measure, 3 runs of 100 clearly achieve quality more slowly per net token than one run (−0.078 ± 0.036 of headroom closed, 15 groups). Fresh starts within 300 attempts therefore did not help in this test. With one model, one method and three development tasks, the test cannot settle whether restarts help elsewhere.

Because neither more attempts nor fresh starts add much, Section 7 tests whether refinements of the greedy searches can spend a fixed compute budget better.

\section{Compute-aware refinements of the greedy searches}
\label{sec:7}

This section tests whether compute-aware refinements of the greedy searches still benefit on tasks that played no part in their design. The refinements act in two ways. 
\begin{itemize}
    \item Backtracking Greedy Search (BG) aims to achieve more quality per attempt. It runs like Greedy until 20 attempts in a row bring no new best program. It then opens up to four lines from other strong programs of the run and alternates attempts between the best program and these lines. A line that achieves nothing in 10 of its own attempts is replaced by another strong program or dropped, and a new best program ends all lines. For the stronger models, every BG prompt also asks for a change to the structure of the algorithm (a new search procedure, data structure or control flow) instead of tuning parameters or constants. 
    
    \item Strong-First Greedy Search (SFG) lowers the computational cost of an attempt. It runs Greedy with a strong model for the first 30 attempts and then hands the remaining 270 to a computationally cheaper model, which keeps building on the best program so far. Each model call incurs the computational cost of its own model.
\end{itemize}

 Section 7.3 applies the same handoff to Parallel Greedy (SFPG), and Appendix F gives the full settings of all three. We froze all settings on the development tasks before any run on the unseen tasks and changed none of them afterwards. The unseen tasks are Topology Optimisation, NanoGPT Recipe, Autocorrelation 1 and Eigenvalues, plus Sorting Network and LABS. Sections 7.1 and 7.2 use Claude models with 8 seeds. Sonnet runs BG, and SFG pairs Opus 5.5 with Haiku 4.5. Section 7.3 applies the same strong-first rule to Parallel Greedy, with Opus 5.5 to Haiku 4.5 and Sol to Luna on four of the unseen tasks with 5 seeds, and compares it with the seven methods of Section 4.  Restarts, the third refinement, ran on three development tasks (Section 6.2). \textit{BG beats Greedy at equal computational cost. SFG keeps the strong model's quality at 0.41 times the TRU, and SFPG ranks first per TRU in both families.}

Every score in this section is a share of headroom closed, $g = (\text{best} - \text{seed}) / (\text{task max} - \text{seed})$. It measures how much of the distance from a run's seed score to the task maximum the run has closed. The task maximum is the best final score among the task's 28 first-stage runs. This score has a different anchor from the share of the task range of Sections 4 and 5, so the two are never compared. Comparisons at equal computational cost read every method at the computationally cheapest method's recorded computational cost in each task and seed group, a computational cost that all compared methods reached. Section 7.3 also ranks methods by relative advantage (Section 3.4). Relative advantage compares the methods of one task and seed group with each other, so it does not depend on how the score is anchored, and it can be used next to the share of headroom closed.

\subsection{Backtracking Greedy Search}
\label{sec:7.1}

\begin{figure}[tbp]
  \centering
  \includegraphics[width=\linewidth]{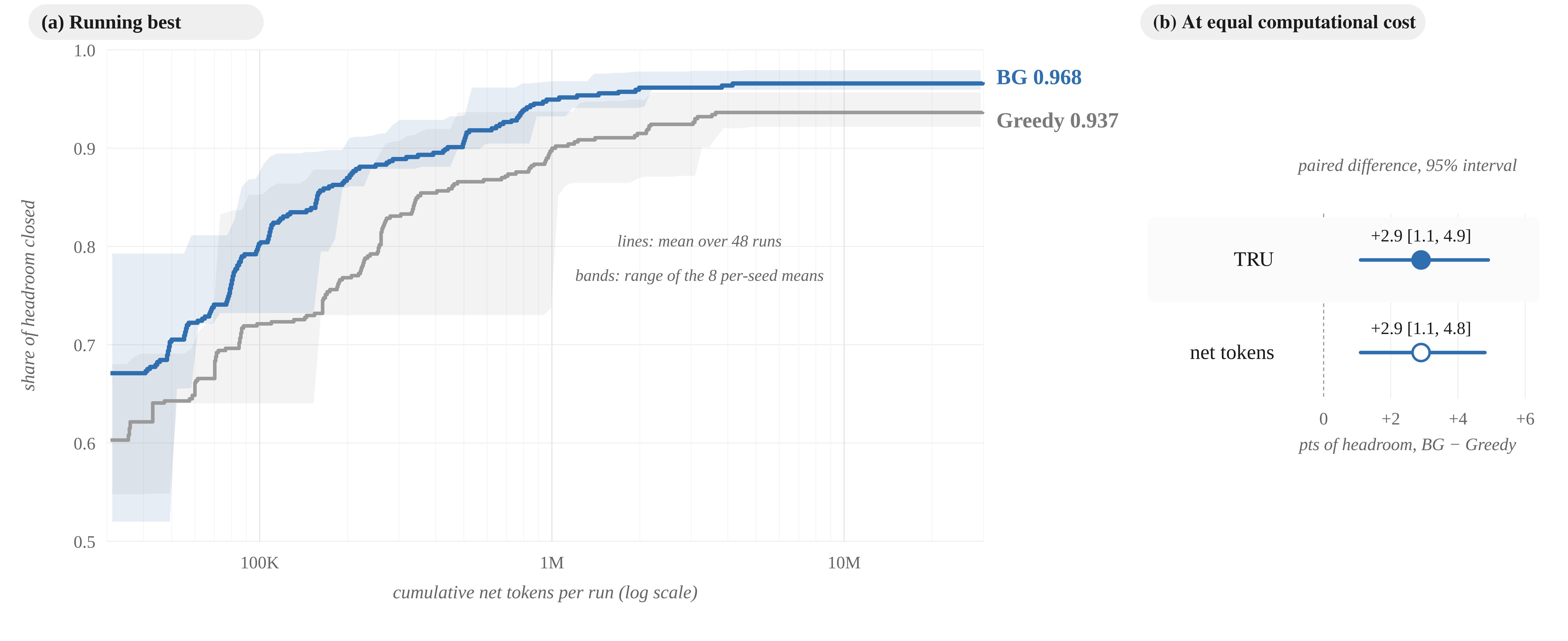}
  \caption{\textbf{BG and Greedy with Sonnet on the six unseen tasks.} (a) Running best share of headroom closed against cumulative net tokens on a log scale, with lines for the mean over the 48 runs and bands for the range of the 8 per-seed means over tasks. (b) Paired difference between BG and Greedy at equal computational cost, in points of headroom, in TRU (filled) and in net tokens (open), with 95\% intervals.}
  \label{fig:13}
\end{figure}

Greedy already builds on the best program (Section 4.3). BG changes how it moves when progress stalls, and with Sonnet every BG prompt also carries the request for a structural change, so this test measures the two changes together and cannot separate them. With Sonnet on the six unseen tasks and 8 seeds (48 runs per method), BG clearly beats Greedy at equal computational cost. 
\begin{itemize}
    \item The paired difference in the final share of headroom closed is +0.029 ± 0.019 in both TRU and net tokens, about 3 percentage points of the headroom.
    \item BG also ends higher than Greedy after 300 attempts, with a mean final share of headroom closed of 0.968 against 0.937 (Figure~\ref{fig:13}).
\end{itemize}

\begin{figure}[tbp]
  \centering
  \includegraphics[width=\linewidth]{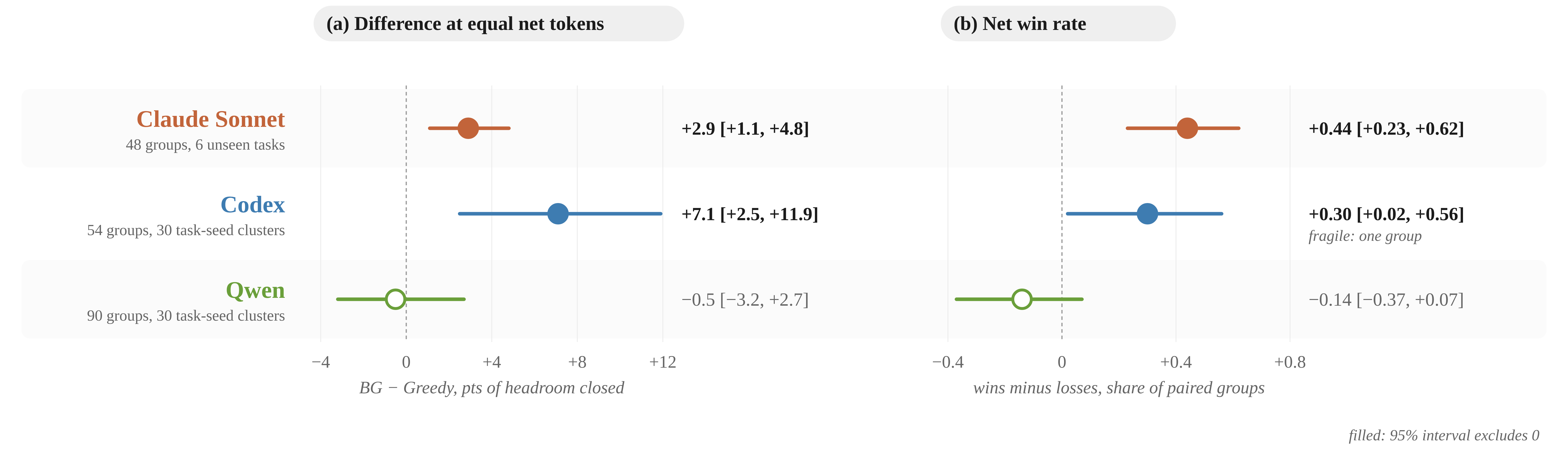}
  \caption{\textbf{BG against Greedy for Claude, Codex and Qwen.} (a) Difference in share of headroom closed at equal net tokens, in points of headroom. (b) Net win rate. Dots show observed values with 95\% intervals, filled and with bold values when the interval excludes 0.}
  \label{fig:14}
\end{figure}

We also test BG across model families where Codex (2 models) and Qwen (3 models) ran on the six second-stage tasks with 5 seeds (30 task-seed clusters), and Claude used Sonnet on the 6 unseen tasks with 8 seeds. It therefore checks transfer across families on other tasks than the Claude test. At equal net tokens, BG clearly beats Greedy for Claude and Codex, and shows no clear difference for Qwen (Figure~\ref{fig:14}). The Codex result rests on one group (Eigenvalues, seed 2, Sol), which moves from a tie to a win. Without that group the net win is +0.28 ± 0.28, and on the scores each method logged itself it is +0.25 [−0.08, +0.52], so neither is clear and the Codex result is fragile.

BG thus benefits with Sonnet and transfers only in part across families, so the next refinement changes the model.

\subsection{Strong-First Greedy Search}
\label{sec:7.2}

SFG tests whether a computationally cheaper model can take over part of a run from the strong one without a loss of quality. In particular, we let Opus 5.5 run Greedy for the first 30 attempts and then hand the remaining 270 to Haiku 4.5. The baseline is Opus 5.5 making all 300 attempts alone. We ran both on all six unseen tasks with 8 seeds. On Sorting Network and LABS, every SFG run closes all of the headroom within its first 30 attempts, before the handoff, so these two tasks test only computational cost, as we planned before the runs. The results below use the other four tasks.

\begin{figure}[tbp]
  \centering
  \includegraphics[width=.85\linewidth]{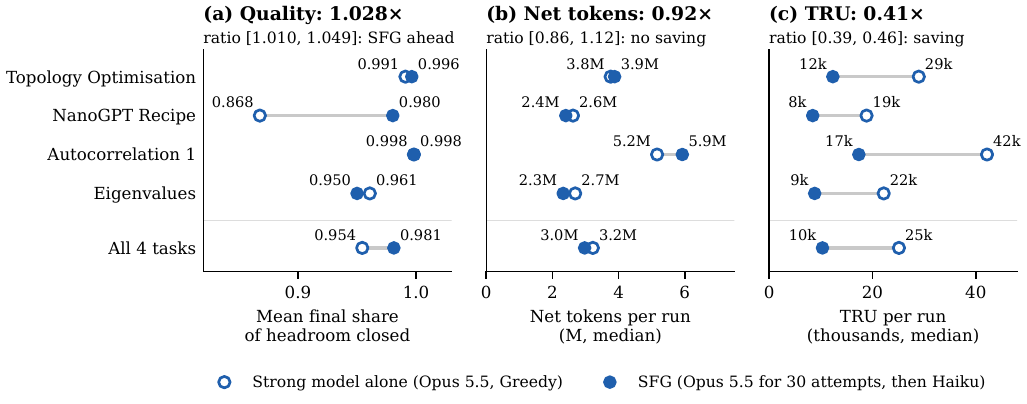}
  \caption{\textbf{Quality, net tokens and TRU of SFG and of Opus 5.5 alone.} Open circles show Opus 5.5 with Greedy for all 300 attempts, and filled circles show SFG. Panel titles give the pooled ratios with 95\% intervals. (a) Mean final share of headroom closed. (b) Median net tokens per run. (c) Median TRU per run, at list prices of 11 October 2026.}
  \label{fig:15}
\end{figure}

As seen in Figure~\ref{fig:15}, \textbf{SFG keeps the strong model's quality at a much lower TRU count}. It reaches slightly higher quality than Opus 5.5 alone, uses about the same net tokens, and uses 0.41 times the TRU (Table~\ref{tab:11}). The two separate clearly only in TRU. The saving comes from TRU. Haiku lowers the TRU, and the net token count stays about the same. Net of each coding tool's fixed prompt, a Haiku call inside a strong-first run reads about as many input tokens as an Opus 5.5 call and writes more output, and the run totals end level (0.92 times, with a 95\% interval from 0.86 to 1.12). Counted in total tokens, with each coding tool's fixed prompt included, SFG clearly uses more (1.44 times [1.41, 1.53]), because Haiku's tool sends a larger fixed prompt per call. In total tokens, a Haiku call averages 22,614 input and 2,038 output tokens, against 13,831 and 1,462 for an Opus 5.5 call. Here we test one Claude pair on Greedy, and Section 7.3 adds a Codex pair on Parallel Greedy. \textbf{\emph{A computationally cheaper model can thus replace the strong one for part of a run at a fraction of the computational cost.}}

\begin{table}[tbp]
  \centering\small
  \caption{\textbf{SFG against the strong model alone} (4 unseen tasks, 8 seeds, 32 groups, scores as share of headroom closed, ratios of medians for computational cost and of mean final score for quality).}
  \label{tab:11}
  {\setlength{\tabcolsep}{3.5pt} \renewcommand{\arraystretch}{1.04}
  \small
\begin{tabular}{l r r r}
\toprule
\textbf{Measure} & \textbf{Strong model alone} & \textbf{SFG} & \textbf{SFG / alone [95\% CI]} \\
\midrule
Mean final score & 0.954 & 0.981 & 1.028 [1.010, 1.049] \\
Median net tokens per run & 3.22M & 2.97M & 0.92 [0.86, 1.12] \\
Median TRU per run & 25,120 & 10,320 & 0.41 [0.39, 0.46] \\
\bottomrule
\end{tabular}
}
\end{table}

\subsection{Strong-First Parallel Greedy Search}
\label{sec:7.3}

Parallel Greedy ranks first among the methods of Section 4 per net token and per TRU (Section 4.1), so we also applied the strong-first rule to it. In SFPG, the strong model makes the first 30 attempts of each of the four chains, and the computationally cheaper model makes the rest, so 120 of the 300 attempts use the strong model. Four chains keep several lines of search open, and the strong model makes each chain's first attempts, when improvements are largest. The switch point is the setting of Section 7.2 and the four chains are the default of Parallel Greedy, so SFPG had no design runs of its own. We test it in two families, Opus 5.5 to Haiku 4.5 and Sol to Luna, on four unseen tasks with 5 seeds (20 groups per family), and compare it with the seven methods of Section 4 on the same task and seed groups. Relative advantage is computed over the eight methods of each group.

\begin{figure}[tbp]
  \centering
  \includegraphics[width=\linewidth]{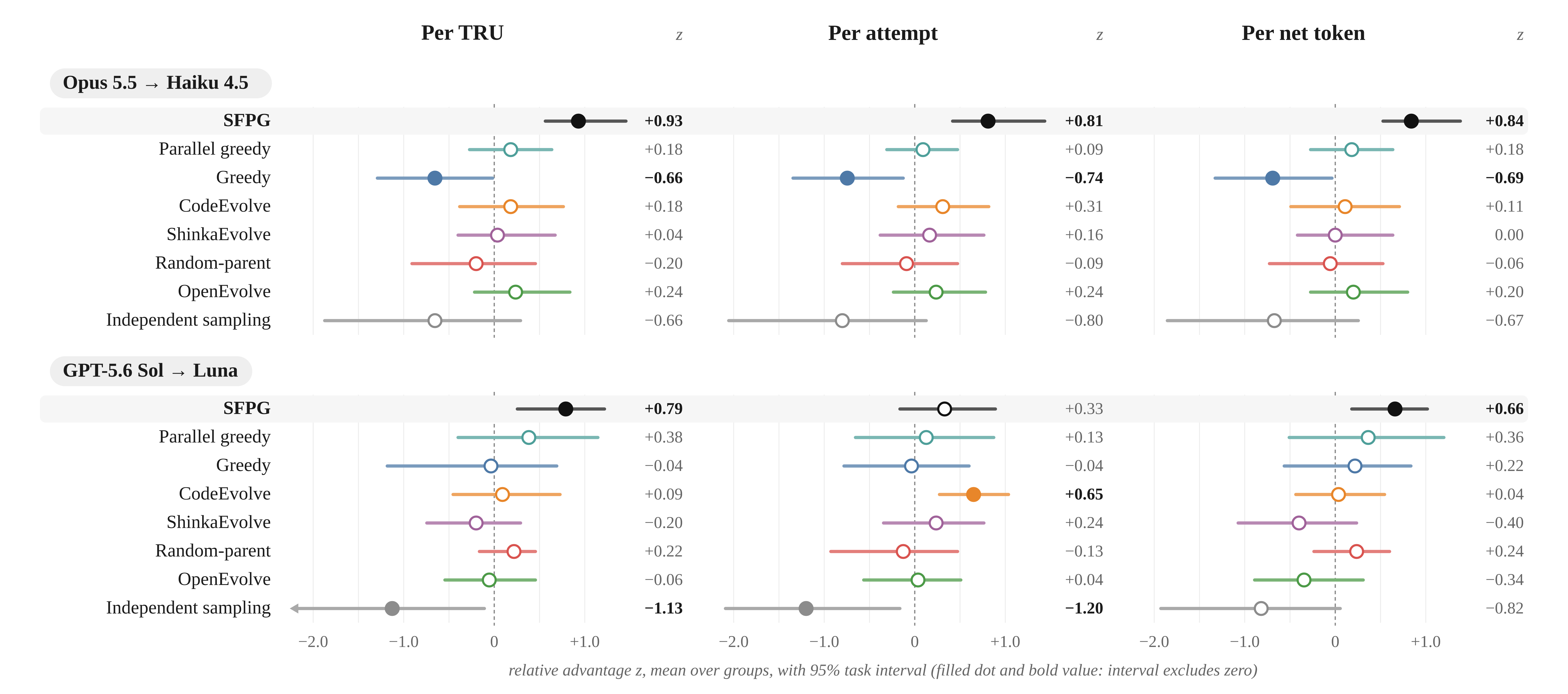}
  \caption{\textbf{Relative advantage of SFPG and the seven methods of Section 4 on four unseen tasks.} Dots show the mean relative advantage z over the 20 task and seed groups of each family, compared at equal TRU, equal attempts and equal net tokens, with lines for the 95\% task interval and the value beside each panel. Filled dots and bold values mark intervals that exclude zero, and the methods keep the order of Figure~\ref{fig:2} with SFPG added at the top. The Independent Sampling interval with Sol per TRU extends beyond the left edge of the axis.}
  \label{fig:16}
\end{figure}

\textbf{Ranking.} SFPG ranks first in every computational cost unit with Opus 5.5 to Haiku 4.5 (z = +0.93 per TRU, +0.81 per attempt and +0.84 per net token), with 95\% intervals above zero in all three (Figure~\ref{fig:16}). With Sol to Luna it ranks first per TRU (+0.79) and per net token (+0.66), with intervals above zero, and second per attempt (+0.33, with an interval that includes zero), behind CodeEvolve (+0.65). On all six second-stage tasks, which add the development tasks ALE-Bench Lite and Autocorrelation 2, the order is the same with Opus 5.5 (+0.82, +0.68 and +0.72). With Sol, SFPG then ranks first per TRU (+0.63) and per net token (+0.42) and third per attempt (+0.13).

\textbf{Computational cost.} SFPG is also the computationally cheapest method (Figure~\ref{fig:17}). Its median run uses 15,340 TRU with Opus 5.5 and 6,970 TRU with Sol, 0.63 and 0.45 times Parallel Greedy with the strong model alone (24,210 and 15,400 TRU), and 0.16 to 0.70 times the published systems.

\textbf{Size of the improvement.} The lead is small in share of headroom closed. At equal TRU SFPG closes 0.4 to 3.7 percentage points more of the headroom than each published system, and 2.0 to 3.3 points more than Parallel Greedy with the strong model alone (Table~\ref{tab:12}). It wins 10 to 15 of the 20 groups in each comparison, and no 95\% interval of the mean difference excludes zero. At the end of the run, when every method has made 300 attempts and the published systems have used 1.6 to 6.7 times as many TRU, the differences lie between −0.5 and +2.4 points. SFPG therefore reaches the quality of the published systems at a fraction of their computational cost, and it does not find clearly better programs.

\begin{table}[tbp]
  \centering\small
  \caption{\textbf{SFPG against Parallel Greedy and each published system on four unseen tasks} (20 groups per family). Mean paired difference in share of headroom closed with its 95\% task interval, and wins, losses and ties, at equal TRU and at the end of the run. Cost ratio is the median ratio of the SFPG run's TRU to the other run's.}
  \label{tab:12}
  {\small\setlength{\tabcolsep}{3.5pt}
\begin{tabularx}{\linewidth}{@{}>{\raggedright\arraybackslash}p{0.85in} l C c C c >{\centering\arraybackslash}p{0.42in}@{}}
\toprule
\textbf{Family} & \textbf{SFPG against} & \textbf{Equal TRU: difference} & \textbf{W/L/T} & \textbf{End of run: difference} & \textbf{W/L/T} & \textbf{Cost ratio} \\
\midrule
Opus 5.5 to Haiku 4.5 & Parallel Greedy & +0.020 [−0.001, +0.047] & 11/6/3 & +0.020 [−0.001, +0.045] & 11/6/3 & 0.63 \\
 & CodeEvolve & +0.008 [−0.003, +0.022] & 12/6/2 & +0.004 [−0.010, +0.018] & 9/9/2 & 0.25 \\
 & ShinkaEvolve & +0.007 [−0.006, +0.021] & 11/8/1 & +0.003 [−0.013, +0.020] & 10/9/1 & 0.23 \\
 & OpenEvolve & +0.004 [−0.011, +0.020] & 10/8/2 & +0.002 [−0.013, +0.019] & 9/9/2 & 0.64 \\
\midrule
Sol to Luna & Parallel Greedy & +0.033 [−0.009, +0.100] & 10/7/3 & +0.024 [−0.012, +0.086] & 7/9/4 & 0.42 \\
 & CodeEvolve & +0.020 [−0.000, +0.051] & 15/0/5 & −0.005 [−0.021, +0.009] & 7/11/2 & 0.22 \\
 & ShinkaEvolve & +0.032 [−0.000, +0.067] & 14/2/4 & +0.004 [−0.033, +0.041] & 11/8/1 & 0.15 \\
 & OpenEvolve & +0.037 [−0.009, +0.104] & 15/4/1 & +0.016 [−0.029, +0.075] & 10/9/1 & 0.33 \\
\bottomrule
\end{tabularx}
}
\end{table}

\begin{figure}[tbp]
  \centering
  \includegraphics[width=\linewidth]{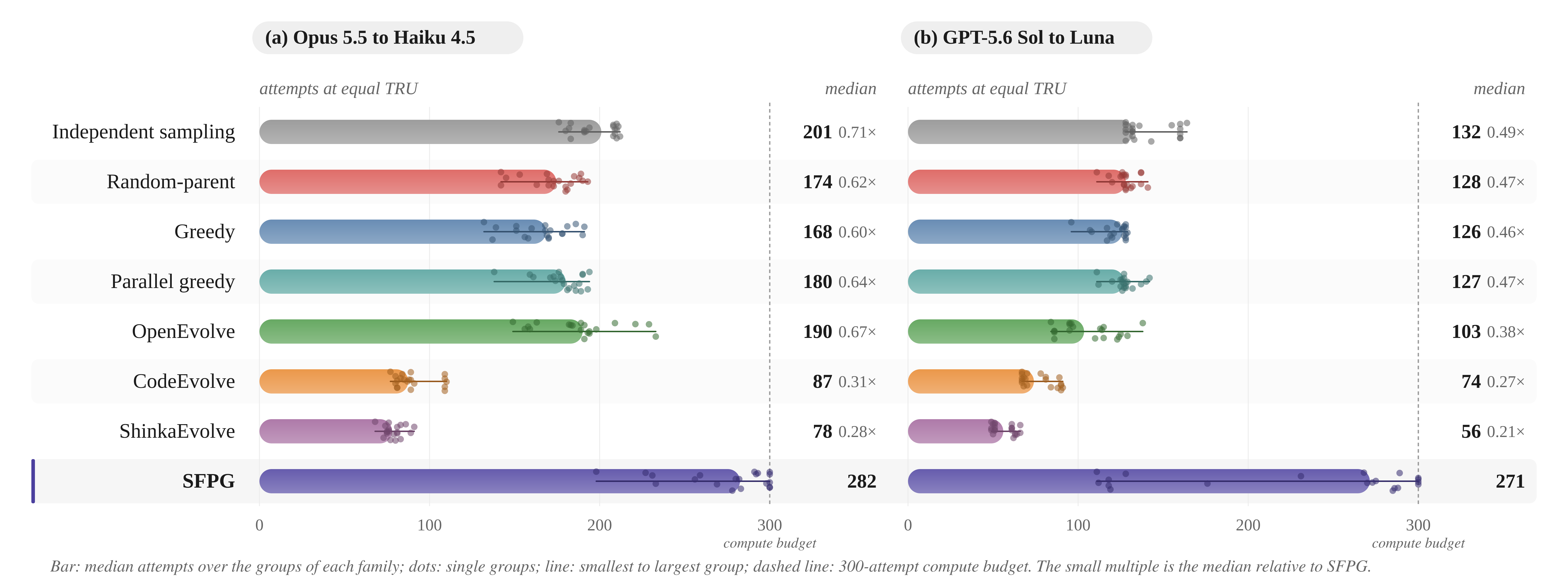}
  \caption{\textbf{Attempts made when the first run of each task ends, by method and model family, on four unseen tasks.} Bars show the median over the 20 task and seed groups of each family, lines the smallest to largest value and dots single groups. The dashed line marks the 300-attempt compute budget, and the column on the right gives each median and its multiple of SFPG's median. The seed program is not counted.}
  \label{fig:18}
\end{figure}

\textbf{Where the improvement comes from.} Most of the advantage comes from the number of attempts per TRU. When the first run of a task ends, the median SFPG run has made 282 attempts with Opus 5.5 and 271 with Sol, against 87 and 74 for CodeEvolve and 78 and 56 for ShinkaEvolve (Figure~\ref{fig:18}), because the computationally cheaper model writes most of its attempts.

\begin{figure}[tbp]
  \centering
  \includegraphics[width=0.85\linewidth]{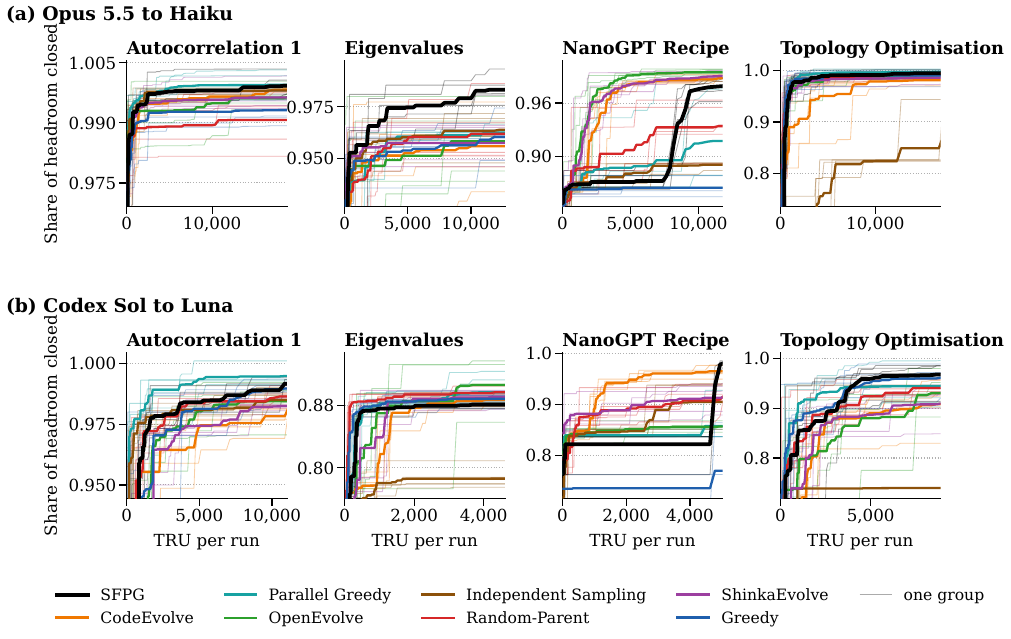}
  \caption{\textbf{Share of headroom closed against TRU on four unseen tasks, up to the end of each task's first run.} Thin lines show single groups and thick lines the mean of the 5 seeds. All runs are still going at the right edge, so every line compares the methods at equal TRU.}
  \label{fig:19}
\end{figure}

\textbf{Per task.} Per task the picture is mixed (Figure~\ref{fig:19}). At the end of the first run, SFPG has the highest share of headroom closed of the eight methods on Eigenvalues with Opus 5.5, and on NanoGPT Recipe and Topology Optimisation with Sol. Parallel Greedy is slightly ahead on Autocorrelation 1 in both families and on Topology Optimisation with Opus 5.5. On NanoGPT Recipe with Opus 5.5 the published systems lead, whereas OpenEvolve leads on Eigenvalues with Sol.

\textbf{The late rise on NanoGPT Recipe.} On this task the computationally cheaper model is the better proposer for Greedy. With Greedy or Parallel Greedy and one model only (first-stage runs), Haiku reaches 0.94 to 0.95 of the headroom in 30 attempts and Luna 0.97, while Opus 5.5 reaches only 0.87 to 0.90 after 120 attempts and Sol 0.74 to 0.86. In SFPG the 120 strong-model attempts reach 0.76 to 0.89. The strong model improves the best program only 1 to 6 times, and in 9 of the 10 runs it stops improving by attempt 34. The computationally cheaper model then improves the best program 8 to 12 times, with small changes to the training settings such as the learning rate, the Adam settings, the warm-up and the batch size, and passes 0.95 after 18 to 71 of its attempts. Each of its attempts uses 2 to 24 TRU, so on the TRU axis the rise looks vertical. CodeEvolve with the strong model does not stall (0.97 by attempt 30), so the stall occurs only when the strong model drives Greedy on this task.

For a fixed TRU budget, the most cost-effective setting we found is SFPG. It reaches the quality of the published systems at a fraction of their cost.

\FloatBarrier
\section{Discussion and limitations}
\label{sec:8}

The measurements support three statements as discussed initially, each limited to the settings we tested. Measured as the chance of winning on the same task, a stronger model achieves more than a better search method for Claude and Qwen, and about as much for Codex (Section 5.2 and Table~\ref{tab:7}). The strong-first test shows that a computationally cheaper model can replace the strong one for part of a run, which cuts TRU but not net tokens (Section 7.2). Extra compute budget shows diminishing returns, and splitting it into fresh runs did not help (Sections 6.1 and 6.2). Because the study measures each input at a few fixed settings, it says what each input achieves at those settings, and how the inputs combine across their whole range remains open.

Greedy and Parallel Greedy match or beat the published systems at equal computational cost mainly because they require far less per attempt (Sections 4.1 and 4.2). Among the control methods, Greedy clearly beats Independent Sampling for Claude and Codex (Section 4.2). For Codex and Qwen, building on the best program yields about three times the improvement per net token of building on another program, and parallel chains add an improvement for Claude and Codex (Section 4.3). On unseen tasks, BG adds about 3 percentage points of headroom over Greedy (Section 7.1).

For a practitioner with a fixed compute budget, the measurements therefore suggest an order of priority. A stronger model comes first, because per net token it was the better choice in every family we tested. It should run with Greedy or Parallel Greedy, which build on the best program. Where TRU matter, a computationally cheaper model can take over part of the run, as in SFPG, and additional attempts bring only modest returns.

\subsection*{Use of language models}

Language models are the proposers inside every search method we study. The authors designed the study, ran and analysed the experiments, set the structure and every claim of the paper, and wrote and revised the text. During writing, language models helped with drafting, editing and grammar checks, and the authors checked every claim and number against the results.

\subsection*{Limitations}

\textbf{Our models and tasks limit the scope of the results.} All runs use models available in October 2026, and the main comparisons rest on six headroom tasks from five of the six domains, so these comparisons of model and method are not established for later models or for kinds of task we did not test. The protocol can be rerun on them unchanged. Most unseen-task tests used Claude models only. BG was also tested across families, and SFPG also ran with Codex, so transfer of the strong-first rule to Qwen remains open. Our claims cover only tasks with headroom (Section 3.5).

\textbf{Statistical power and stability give a second set of limits.} With 30 task-seed groups per family, the 95\% interval of a paired net win reaches about 0.3 on each side of the estimate (Table~\ref{tab:6}), so a smaller difference reads as level, and a level result does not show that two methods are equal. This holds in every family, Qwen included. The clear model differences, such as the one for Qwen, do not depend on this, and the single-seed check over 15 tasks in Section 5.2 gives the same reading for Claude. Across seeds and computational cost units, the order of Random-Parent, Greedy and Parallel Greedy changes, so apart from the clear differences of Section 4.3 we do not rank them. One group carries the Codex backtracking result, so it is tentative, and the main backtracking claim, with Sonnet on unseen tasks, does not depend on it.

Several tests are narrow or negative, and we report them as such. SFG saves TRU but not net tokens, so its saving holds in TRU only. SFPG leads the published systems by only a few points of headroom at equal TRU, and no interval of that lead excludes zero. Restarts never helped, but we tested them with one method on three development tasks. The compute budget test covers three tasks with Sonnet, with four run computational costs estimated, so it shows diminishing returns in that setting only.

\textbf{The last limits come from measurement and computational costs}. Claude's improvement-per-token ratio R has an interval that reaches 1, so the best-parent result rests on Codex and Qwen. R also favours the best parent by construction (Section 4.3), so we read it as the practical benefit of that choice. The results at equal computational cost in Sections 4.1 and 4.2 do not use R and are unaffected.

TRU results use list prices of 11 October 2026 without caching discounts. A change in either could move the TRU comparisons, including the strong-first saving, and would leave the net-token comparisons unchanged. Caching discounts differ by method even within one family, and Appendix~\ref{sec:D} shows that cache prices keep every clear Codex result.

Within these limits the three statements stand, and Section~\ref{sec:9} draws them together with the protocol that produced them.

\FloatBarrier
\section{Conclusion}
\label{sec:9}

This paper measures what a stronger model, a more elaborate search method and a larger compute budget each achieve in LLM-driven program search. Our protocol compares methods at equal computational cost in three units (attempts, net tokens and TRU), on tasks sorted by a headroom rule fixed in advance. Many tasks used in the field proved saturated and could not rank search methods. We re-score every run in one shared environment and test the refinements on held-out tasks.

Under this protocol, Greedy and Parallel Greedy, which build on the best program, match or beat OpenEvolve, ShinkaEvolve and CodeEvolve at equal computational cost. By relative advantage, Parallel Greedy is the most efficient method per net token and per TRU, and CodeEvolve and ShinkaEvolve are among the most efficient per attempt. Measured as the chance of winning on the same task, the model achieves the most. A stronger model achieves more than a better search method for Claude and Qwen and about as much for Codex. Extra compute budget shows diminishing returns.

On held-out tasks with Claude models, BG clearly beat Greedy at equal computational cost. SFG, which gives most of a run to a computationally cheaper model, kept the strong model's quality at 0.41 times the TRU, with about the same net tokens. Applied to Parallel Greedy, the strong-first rule ranked first per TRU for both Claude and Codex at 0.45 to 0.63 times the TRU of Parallel Greedy alone. It matched the published systems in final quality but did not clearly beat them. Restarts, tested with Sonnet on three development tasks, never helped.

These results give a basis for deciding where to scale. A stronger model achieves the most, a search method that builds on the best program comes next, and extra attempts pay only until the returns flatten.

\clearpage
\newpage
\bibliographystyle{assets/plainnat}
\bibliography{paper}

\begin{thebibliography}{71}
\providecommand{\natexlab}[1]{#1}
\providecommand{\url}[1]{\texttt{#1}}
\expandafter\ifx\csname urlstyle\endcsname\relax
  \providecommand{\doi}[1]{doi: #1}\else
  \providecommand{\doi}{doi: \begingroup \urlstyle{rm}\Url}\fi

\bibitem[Agarwal et~al.(2021)Agarwal, Schwarzer, Castro, Courville, and
  Bellemare]{agarwal2022deepreinforcementlearningedge}
Rishabh Agarwal, Max Schwarzer, Pablo~Samuel Castro, Aaron Courville, and
  Marc~G. Bellemare.
\newblock Deep reinforcement learning at the edge of the statistical precipice.
\newblock In \emph{Advances in Neural Information Processing Systems
  (NeurIPS)}, 2021.
\newblock \url{https://arxiv.org/abs/2108.13264}.

\bibitem[Aggarwal et~al.(2024)Aggarwal, Madaan, Anand, Potharaju, Mishra, Zhou,
  Gupta, Rajagopal, Kappaganthu, Yang, Upadhyay, Faruqui, and
  Mausam]{Aggarwal_2024}
Pranjal Aggarwal, Aman Madaan, Ankit Anand, Srividya~Pranavi Potharaju, Swaroop
  Mishra, Pei Zhou, Aditya Gupta, Dheeraj Rajagopal, Karthik Kappaganthu,
  Yiming Yang, Shyam Upadhyay, Manaal Faruqui, and Mausam Mausam.
\newblock Automix: Automatically mixing language models.
\newblock In \emph{Advances in Neural Information Processing Systems 37},
  NeurIPS 2024, page 131000–131034. Neural Information Processing Systems
  Foundation, Inc. (NeurIPS), 2024.
\newblock \doi{10.52202/079017-4164}.
\newblock \url{http://dx.doi.org/10.52202/079017-4164}.

\bibitem[Assumpção et~al.(2026)Assumpção, Ferreira, Campos, and
  Murai]{assumpcao2026codeevolveopensourceevolutionary}
Henrique Assumpção, Diego Ferreira, Leandro Campos, and Fabricio Murai.
\newblock Codeevolve: an open source evolutionary coding agent for algorithmic
  discovery and optimization.
\newblock In \emph{Findings of the Association for Computational Linguistics:
  EMNLP 2026}, 2026.
\newblock \url{https://arxiv.org/abs/2510.14150}.

\bibitem[Auger and Hansen(2005)]{Auger}
A.~Auger and N.~Hansen.
\newblock A restart cma evolution strategy with increasing population size.
\newblock In \emph{2005 IEEE Congress on Evolutionary Computation}, volume~2,
  page 1769–1776. IEEE, 2005.
\newblock \doi{10.1109/cec.2005.1554902}.
\newblock \url{http://dx.doi.org/10.1109/CEC.2005.1554902}.

\bibitem[Barto et~al.(1983)Barto, Sutton, and Anderson]{Barto_1983}
Andrew~G. Barto, Richard~S. Sutton, and Charles~W. Anderson.
\newblock Neuronlike adaptive elements that can solve difficult learning
  control problems.
\newblock \emph{IEEE Transactions on Systems, Man, and Cybernetics},
  SMC-13\penalty0 (5):\penalty0 834–846, September 1983.
\newblock ISSN 2168-2909.
\newblock \doi{10.1109/tsmc.1983.6313077}.
\newblock \url{http://dx.doi.org/10.1109/TSMC.1983.6313077}.

\bibitem[Batcher(1968)]{Batcher_1968}
K.~E. Batcher.
\newblock Sorting networks and their applications.
\newblock In \emph{Proceedings of the April 30--May 2, 1968, spring joint
  computer conference on - AFIPS ’68 (Spring)}, AFIPS ’68 (Spring), page
  307. ACM Press, 1968.
\newblock \doi{10.1145/1468075.1468121}.
\newblock \url{http://dx.doi.org/10.1145/1468075.1468121}.

\bibitem[Beck et~al.(2026)Beck, Ogren, and
  Kobren]{beck2026hillsamplingtesttimescaling}
Jacob Beck, Philip~V. Ogren, and Ari Kobren.
\newblock Hill sampling for test-time scaling: A simple and better alternative
  to repeated sampling, evolution, and training, 2026.
\newblock \url{https://arxiv.org/abs/2609.25510}.

\bibitem[Bradley and Terry(1952)]{BRADLEY_1952}
Ralph~Allan Bradley and Milton~E. Terry.
\newblock Rank analysis of incomplete block designs: {I}. {T}he method of
  paired comparisons.
\newblock \emph{Biometrika}, 39\penalty0 (3-4):\penalty0 324–345, 1952.
\newblock ISSN 1464-3510.
\newblock \doi{10.1093/biomet/39.3-4.324}.
\newblock \url{http://dx.doi.org/10.1093/biomet/39.3-4.324}.

\bibitem[Brown et~al.(2024)Brown, Juravsky, Ehrlich, Clark, Le, Ré, and
  Mirhoseini]{brown2024largelanguagemonkeysscaling}
Bradley Brown, Jordan Juravsky, Ryan Ehrlich, Ronald Clark, Quoc~V. Le,
  Christopher Ré, and Azalia Mirhoseini.
\newblock Large language monkeys: Scaling inference compute with repeated
  sampling, 2024.
\newblock \url{https://arxiv.org/abs/2407.21787}.

\bibitem[Cemri et~al.(2026)Cemri, Agrawal, Gupta, Liu, Cheng, Mang, Naren,
  Erdogan, Sen, Zaharia, Dimakis, and
  Stoica]{cemri2026adaevolveadaptivellmdriven}
Mert Cemri, Shubham Agrawal, Akshat Gupta, Shu Liu, Audrey Cheng, Qiuyang Mang,
  Ashwin Naren, Lutfi~Eren Erdogan, Koushik Sen, Matei Zaharia, Alex Dimakis,
  and Ion Stoica.
\newblock Adaevolve: Adaptive llm driven zeroth-order optimization, 2026.
\newblock \url{https://arxiv.org/abs/2602.20133}.

\bibitem[Chen et~al.(2026{\natexlab{a}})Chen, Qi, Zhao, Feng, Liu, Xu, Koh, and
  Hooi]{chen2026frugalevocostawarellmguidedprogram}
Hui Chen, Xuan Qi, James~Xu Zhao, Zhaopeng Feng, Shilong Liu, Kuang Xu,
  Pang~Wei Koh, and Bryan Hooi.
\newblock Frugalevo: Towards cost-aware llm-guided program evolution,
  2026{\natexlab{a}}.
\newblock \url{https://arxiv.org/abs/2610.03675}.

\bibitem[Chen et~al.(2023{\natexlab{a}})Chen, Zaharia, and
  Zou]{chen2023frugalgptuselargelanguage}
Lingjiao Chen, Matei Zaharia, and James Zou.
\newblock Frugalgpt: How to use large language models while reducing cost and
  improving performance, 2023{\natexlab{a}}.
\newblock \url{https://arxiv.org/abs/2305.05176}.

\bibitem[Chen et~al.(2026{\natexlab{b}})Chen, Ye, Xu, Ye, Liu, Hassani, Chen,
  Kerr, Wu, Xu, Chen, Chen, Kane, Krashinsky, Liu, Grover, Ceze, Bringmann,
  Tran, Liu, Xie, Lightstone, and Shi]{chen2026avoagenticvariationoperators}
Terry Chen, Zhifan Ye, Bing Xu, Zihao Ye, Timmy Liu, Ali Hassani, Tianqi Chen,
  Andrew Kerr, Haicheng Wu, Yang Xu, Yu-Jung Chen, Hanfeng Chen, Aditya Kane,
  Ronny Krashinsky, Ming-Yu Liu, Vinod Grover, Luis Ceze, Roger Bringmann, John
  Tran, Wei Liu, Fung Xie, Michael Lightstone, and Humphrey Shi.
\newblock Avo: Agentic variation operators for autonomous evolutionary search,
  2026{\natexlab{b}}.
\newblock \url{https://arxiv.org/abs/2603.24517}.

\bibitem[Chen et~al.(2023{\natexlab{b}})Chen, Liang, Huang, Real, Wang, Pham,
  Dong, Luong, Hsieh, Lu, and Le]{Chen_2023}
Xiangning Chen, Chen Liang, Da~Huang, Esteban Real, Kaiyuan Wang, Hieu Pham,
  Xuanyi Dong, Thang Luong, Cho-Jui Hsieh, Yifeng Lu, and Quoc~V Le.
\newblock Symbolic discovery of optimization algorithms.
\newblock In \emph{Advances in Neural Information Processing Systems 36},
  NeurIPS 2023, page 49205–49233. Neural Information Processing Systems
  Foundation, Inc. (NeurIPS), 2023{\natexlab{b}}.
\newblock \doi{10.52202/075280-2140}.
\newblock \url{http://dx.doi.org/10.52202/075280-2140}.

\bibitem[Dong and Yang(2020)]{dong2020nasbench201extendingscopereproducible}
Xuanyi Dong and Yi~Yang.
\newblock Nas-bench-201: Extending the scope of reproducible neural
  architecture search.
\newblock In \emph{International Conference on Learning Representations
  (ICLR)}, 2020.
\newblock \url{https://arxiv.org/abs/2001.00326}.

\bibitem[Droste et~al.(2002)Droste, Jansen, and Wegener]{Droste_2002}
Stefan Droste, Thomas Jansen, and Ingo Wegener.
\newblock On the analysis of the (1+1) evolutionary algorithm.
\newblock \emph{Theoretical Computer Science}, 276\penalty0 (1-2):\penalty0
  51–81, April 2002.
\newblock ISSN 0304-3975.
\newblock \doi{10.1016/s0304-3975(01)00182-7}.
\newblock \url{http://dx.doi.org/10.1016/S0304-3975(01)00182-7}.

\bibitem[Erol et~al.(2026)Erol, El, Suzgun, Yuksekgonul, and
  Zou]{erol2026costofpasseconomicframeworkevaluating}
Mehmet~Hamza Erol, Batu El, Mirac Suzgun, Mert Yuksekgonul, and James Zou.
\newblock Cost-of-pass: An economic framework for evaluating language models,
  2026.
\newblock \url{https://arxiv.org/abs/2504.13359}.

\bibitem[Gideoni et~al.(2026)Gideoni, Risi, and
  Gal]{gideoni2026simplebaselinescompetitivecode}
Yonatan Gideoni, Sebastian Risi, and Yarin Gal.
\newblock Simple baselines are competitive with code evolution, 2026.
\newblock \url{https://arxiv.org/abs/2602.16805}.

\bibitem[Guo et~al.(2024)Guo, Wang, Guo, Li, Song, Tan, Liu, Bian, and
  Yang]{guo2025evopromptconnectingllmsevolutionary}
Qingyan Guo, Rui Wang, Junliang Guo, Bei Li, Kaitao Song, Xu~Tan, Guoqing Liu,
  Jiang Bian, and Yujiu Yang.
\newblock Evoprompt: Connecting llms with evolutionary algorithms yields
  powerful prompt optimizers.
\newblock In \emph{International Conference on Learning Representations
  (ICLR)}, 2024.
\newblock \url{https://arxiv.org/abs/2309.08532}.

\bibitem[Gupta et~al.(2026)Gupta, Lei, Lu, Anumanchipalli, and
  Choshen]{gupta2026automateddiscoveryuniversallysuperior}
Akshat Gupta, Jermaine Lei, Alexander Lu, Gopala Anumanchipalli, and Leshem
  Choshen.
\newblock Automated discovery has no universally superior harness, 2026.
\newblock \url{https://arxiv.org/abs/2607.18235}.

\bibitem[Hansen et~al.(2020)Hansen, Auger, Ros, Mersmann, Tušar, and
  Brockhoff]{Hansen_2020}
Nikolaus Hansen, Anne Auger, Raymond Ros, Olaf Mersmann, Tea Tušar, and Dimo
  Brockhoff.
\newblock Coco: a platform for comparing continuous optimizers in a black-box
  setting.
\newblock \emph{Optimization Methods and Software}, 36\penalty0 (1):\penalty0
  114–144, August 2020.
\newblock ISSN 1029-4937.
\newblock \doi{10.1080/10556788.2020.1808977}.
\newblock \url{http://dx.doi.org/10.1080/10556788.2020.1808977}.

\bibitem[Imajuku et~al.(2025)Imajuku, Horie, Iwata, Aoki, Takahashi, and
  Akiba]{Imajuku_2025}
Yuki Imajuku, Kohki Horie, Yoichi Iwata, Kensho Aoki, Naohiro Takahashi, and
  Takuya Akiba.
\newblock Ale-bench: A benchmark for long-horizon objective-driven algorithm
  engineering.
\newblock In \emph{Advances in Neural Information Processing Systems 38},
  NeurIPS 2025, page 173630–173675. Neural Information Processing Systems
  Foundation, Inc. (NeurIPS), 2025.
\newblock \doi{10.52202/085713-5226}.
\newblock \url{http://dx.doi.org/10.52202/085713-5226}.

\bibitem[Ishibashi et~al.(2026)Ishibashi, Yano, and
  Oyamada]{ishibashi2026effectiveharnessengineeringalgorithm}
Yoichi Ishibashi, Taro Yano, and Masafumi Oyamada.
\newblock Effective harness engineering for algorithm discovery with coding
  agents, 2026.
\newblock \url{https://arxiv.org/abs/2605.15221}.

\bibitem[Jeddi et~al.(2026)Jeddi, Le, Karaimer, Derpanis, and
  Taati]{jeddi2026geargeneticautoresearchagentic}
Ahmadreza Jeddi, Minh~Ngoc Le, Hakki~C. Karaimer, Konstantinos~G. Derpanis, and
  Babak Taati.
\newblock Gear: Genetic autoresearch for agentic code evolution, 2026.
\newblock \url{https://arxiv.org/abs/2605.13874}.

\bibitem[Kalibera and Jones(2013)]{Kalibera_2013}
Tomas Kalibera and Richard Jones.
\newblock Rigorous benchmarking in reasonable time.
\newblock In \emph{Proceedings of the 2013 international symposium on memory
  management}, ISMM ’13, page 63–74. ACM, June 2013.
\newblock \doi{10.1145/2491894.2464160}.
\newblock \url{http://dx.doi.org/10.1145/2491894.2464160}.

\bibitem[Kapoor et~al.(2024)Kapoor, Stroebl, Siegel, Nadgir, and
  Narayanan]{kapoor2024aiagentsmatter}
Sayash Kapoor, Benedikt Stroebl, Zachary~S. Siegel, Nitya Nadgir, and Arvind
  Narayanan.
\newblock Ai agents that matter, 2024.
\newblock \url{https://arxiv.org/abs/2407.01502}.

\bibitem[Karpathy(2022)]{karpathy2022nanogpt}
A.~Karpathy.
\newblock nanogpt.
\newblock Software, 2022.
\newblock \url{https://github.com/karpathy/nanoGPT}.

\bibitem[Lange et~al.(2025)Lange, Imajuku, and
  Cetin]{lange2025shinkaevolveopenendedsampleefficientprogram}
Robert~Tjarko Lange, Yuki Imajuku, and Edoardo Cetin.
\newblock Shinkaevolve: Towards open-ended and sample-efficient program
  evolution, 2025.
\newblock \url{https://arxiv.org/abs/2509.19349}.

\bibitem[Leleu et~al.(2026)Leleu, Gunathilaka, Ghimenti, and
  Ganguli]{leleu2026contrastiveconcepttreesearchllmassisted}
Timothee Leleu, Sudeera Gunathilaka, Federico Ghimenti, and Surya Ganguli.
\newblock Contrastive concept-tree search for llm-assisted algorithm discovery,
  2026.
\newblock \url{https://arxiv.org/abs/2602.03132}.

\bibitem[Li(2026)]{li2026dictionariesdarwinsetlevelselection}
Pan Li.
\newblock Dictionaries, not darwin: Set-level selection beats llm evolution in
  scientific equation discovery, 2026.
\newblock \url{https://arxiv.org/abs/2607.04108}.

\bibitem[Li et~al.(2022)Li, Choi, Chung, Kushman, Schrittwieser, Leblond,
  Eccles, Keeling, Gimeno, Dal~Lago, Hubert, Choy, de~Masson~d’Autume,
  Babuschkin, Chen, Huang, Welbl, Gowal, Cherepanov, Molloy, Mankowitz,
  Sutherland~Robson, Kohli, de~Freitas, Kavukcuoglu, and Vinyals]{Li_2022}
Yujia Li, David Choi, Junyoung Chung, Nate Kushman, Julian Schrittwieser, Rémi
  Leblond, Tom Eccles, James Keeling, Felix Gimeno, Agustin Dal~Lago, Thomas
  Hubert, Peter Choy, Cyprien de~Masson~d’Autume, Igor Babuschkin, Xinyun
  Chen, Po-Sen Huang, Johannes Welbl, Sven Gowal, Alexey Cherepanov, James
  Molloy, Daniel~J. Mankowitz, Esme Sutherland~Robson, Pushmeet Kohli, Nando
  de~Freitas, Koray Kavukcuoglu, and Oriol Vinyals.
\newblock Competition-level code generation with alphacode.
\newblock \emph{Science}, 378\penalty0 (6624):\penalty0 1092–1097, December
  2022.
\newblock ISSN 1095-9203.
\newblock \doi{10.1126/science.abq1158}.
\newblock \url{http://dx.doi.org/10.1126/science.abq1158}.

\bibitem[Lin et~al.(2017)Lin, Koppel, Chen, and Solar-Lezama]{Lin_2017}
Derrick Lin, James Koppel, Angela Chen, and Armando Solar-Lezama.
\newblock Quixbugs: a multi-lingual program repair benchmark set based on the
  quixey challenge.
\newblock In \emph{Proceedings Companion of the 2017 ACM SIGPLAN International
  Conference on Systems, Programming, Languages, and Applications: Software for
  Humanity}, SPLASH ’17, page 55–56. ACM, October 2017.
\newblock \doi{10.1145/3135932.3135941}.
\newblock \url{http://dx.doi.org/10.1145/3135932.3135941}.

\bibitem[Liu et~al.(2024)Liu, Tong, Yuan, Lin, Luo, Wang, Lu, and
  Zhang]{liu2024evolutionheuristicsefficientautomatic}
Fei Liu, Xialiang Tong, Mingxuan Yuan, Xi~Lin, Fu~Luo, Zhenkun Wang, Zhichao
  Lu, and Qingfu Zhang.
\newblock Evolution of heuristics: Towards efficient automatic algorithm design
  using large language model, 2024.
\newblock \url{https://arxiv.org/abs/2401.02051}.

\bibitem[Liu et~al.(2026)Liu, Agarwal, Maheswaran, Cemri, Li, Mang, Naren,
  Boneh, Cheng, Pan, Du, Keutzer, Cheung, Dimakis, Sen, Zaharia, and
  Stoica]{liu2026evoxmetaevolutionautomateddiscovery}
Shu Liu, Shubham Agarwal, Monishwaran Maheswaran, Mert Cemri, Zhifei Li,
  Qiuyang Mang, Ashwin Naren, Ethan Boneh, Audrey Cheng, Melissa~Z. Pan,
  Alexander Du, Kurt Keutzer, Alvin Cheung, Alexandros~G. Dimakis, Koushik Sen,
  Matei Zaharia, and Ion Stoica.
\newblock Evox: Meta-evolution for automated discovery, 2026.
\newblock \url{https://arxiv.org/abs/2602.23413}.

\bibitem[Lourenço et~al.(2010)Lourenço, Martin, and Stützle]{Louren_o_2010}
Helena~R. Lourenço, Olivier~C. Martin, and Thomas Stützle.
\newblock \emph{Iterated Local Search: Framework and Applications}, page
  363–397.
\newblock Springer US, 2010.
\newblock ISBN 9781441916655.
\newblock \doi{10.1007/978-1-4419-1665-5_12}.
\newblock \url{http://dx.doi.org/10.1007/978-1-4419-1665-5_12}.

\bibitem[Luby et~al.(1993)Luby, Sinclair, and Zuckerman]{Luby_1993}
Michael Luby, Alistair Sinclair, and David Zuckerman.
\newblock Optimal speedup of las vegas algorithms.
\newblock \emph{Information Processing Letters}, 47\penalty0 (4):\penalty0
  173–180, September 1993.
\newblock ISSN 0020-0190.
\newblock \doi{10.1016/0020-0190(93)90029-9}.
\newblock \url{http://dx.doi.org/10.1016/0020-0190(93)90029-9}.

\bibitem[Luo et~al.(2026)Luo, Huang, Deng, Wang, Luo, Li, Hu, Feng, and
  Liu]{luo2026relaydontrouteadaptive}
Sichun Luo, Yi~Huang, Guanzhi Deng, Haibo Wang, Haochen Luo, Lei Li, Zefa Hu,
  Junlan Feng, and Qi~Liu.
\newblock Relay, don't route: Adaptive population handoff for cost-efficient
  llm-driven evolution, 2026.
\newblock \url{https://arxiv.org/abs/2608.05651}.

\bibitem[Ma et~al.(2024)Ma, Liang, Wang, Huang, Bastani, Jayaraman, Zhu, Fan,
  and Anandkumar]{ma2024eurekahumanlevelrewarddesign}
Yecheng~Jason Ma, William Liang, Guanzhi Wang, De-An Huang, Osbert Bastani,
  Dinesh Jayaraman, Yuke Zhu, Linxi Fan, and Anima Anandkumar.
\newblock Eureka: Human-level reward design via coding large language models.
\newblock In \emph{International Conference on Learning Representations
  (ICLR)}, 2024.
\newblock \url{https://arxiv.org/abs/2310.12931}.

\bibitem[Madaan et~al.(2023)Madaan, Tandon, Gupta, Hallinan, Gao, Wiegreffe,
  Alon, Dziri, Prabhumoye, Yang, Gupta, Majumder, Hermann, Welleck,
  Yazdanbakhsh, and Clark]{Madaan_2023}
Aman Madaan, Niket Tandon, Prakhar Gupta, Skyler Hallinan, Luyu Gao, Sarah
  Wiegreffe, Uri Alon, Nouha Dziri, Shrimai Prabhumoye, Yiming Yang, Shashank
  Gupta, Bodhisattwa~Prasad Majumder, Katherine Hermann, Sean Welleck, Amir
  Yazdanbakhsh, and Peter Clark.
\newblock Self-refine: Iterative refinement with self-feedback.
\newblock In \emph{Advances in Neural Information Processing Systems 36},
  NeurIPS 2023, page 46534–46594. Neural Information Processing Systems
  Foundation, Inc. (NeurIPS), 2023.
\newblock \doi{10.52202/075280-2019}.
\newblock \url{http://dx.doi.org/10.52202/075280-2019}.

\bibitem[Mroueh et~al.(2026)Mroueh, Fonseca, Belgodere, and
  Cox]{mroueh2026cliffsearchstructuredagenticcoevolution}
Youssef Mroueh, Carlos Fonseca, Brian Belgodere, and David Cox.
\newblock Cliffsearch: Structured agentic co-evolution over theory and code for
  scientific algorithm discovery, 2026.
\newblock \url{https://arxiv.org/abs/2604.01210}.

\bibitem[Mytkowicz et~al.(2009)Mytkowicz, Diwan, Hauswirth, and
  Sweeney]{Mytkowicz_2009}
Todd Mytkowicz, Amer Diwan, Matthias Hauswirth, and Peter~F. Sweeney.
\newblock Producing wrong data without doing anything obviously wrong!
\newblock In \emph{Proceedings of the 14th international conference on
  Architectural support for programming languages and operating systems},
  ASPLOS09, page 265–276. ACM, March 2009.
\newblock \doi{10.1145/1508244.1508275}.
\newblock \url{http://dx.doi.org/10.1145/1508244.1508275}.

\bibitem[Novikov et~al.(2025)Novikov, Vũ, Eisenberger, Dupont, Huang, Wagner,
  Shirobokov, Kozlovskii, Ruiz, Mehrabian, Kumar, See, Chaudhuri, Holland,
  Davies, Nowozin, Kohli, and
  Balog]{novikov2025alphaevolvecodingagentscientific}
Alexander Novikov, Ngân Vũ, Marvin Eisenberger, Emilien Dupont, Po-Sen Huang,
  Adam~Zsolt Wagner, Sergey Shirobokov, Borislav Kozlovskii, Francisco J.~R.
  Ruiz, Abbas Mehrabian, M.~Pawan Kumar, Abigail See, Swarat Chaudhuri, George
  Holland, Alex Davies, Sebastian Nowozin, Pushmeet Kohli, and Matej Balog.
\newblock Alphaevolve: A coding agent for scientific and algorithmic discovery,
  2025.
\newblock \url{https://arxiv.org/abs/2506.13131}.

\bibitem[Olausson et~al.(2024)Olausson, Inala, Wang, Gao, and
  Solar-Lezama]{olausson2024selfrepairsilverbulletcode}
Theo~X. Olausson, Jeevana~Priya Inala, Chenglong Wang, Jianfeng Gao, and
  Armando Solar-Lezama.
\newblock Is self-repair a silver bullet for code generation?
\newblock In \emph{International Conference on Learning Representations
  (ICLR)}, 2024.
\newblock \url{https://arxiv.org/abs/2306.09896}.

\bibitem[Ong et~al.(2025)Ong, Almahairi, Wu, Chiang, Wu, Gonzalez, Kadous, and
  Stoica]{ong2025routellmlearningroutellms}
Isaac Ong, Amjad Almahairi, Vincent Wu, Wei-Lin Chiang, Tianhao Wu, Joseph~E.
  Gonzalez, M~Waleed Kadous, and Ion Stoica.
\newblock Routellm: Learning to route llms with preference data, 2025.
\newblock \url{https://arxiv.org/abs/2406.18665}.

\bibitem[Ouyang et~al.(2025)Ouyang, Guo, Arora, Zhang, Hu, Ré, and
  Mirhoseini]{ouyang2025kernelbenchllmswriteefficient}
Anne Ouyang, Simon Guo, Simran Arora, Alex~L. Zhang, William Hu, Christopher
  Ré, and Azalia Mirhoseini.
\newblock Kernelbench: Can llms write efficient gpu kernels?, 2025.
\newblock \url{https://arxiv.org/abs/2502.10517}.

\bibitem[Oved et~al.(2026)Oved, Pony, Naparstek, and
  Barzelay]{oved2026evolutionillusionrethinkingevaluation}
Tal Oved, Roi Pony, Oshri Naparstek, and Udi Barzelay.
\newblock Evolution or illusion? rethinking evaluation in llm evolutionary
  search, 2026.
\newblock \url{https://arxiv.org/abs/2609.19799}.

\bibitem[Packebusch and Mertens(2016)]{Packebusch_2016}
Tom Packebusch and Stephan Mertens.
\newblock Low autocorrelation binary sequences.
\newblock \emph{Journal of Physics A: Mathematical and Theoretical},
  49\penalty0 (16):\penalty0 165001, March 2016.
\newblock ISSN 1751-8121.
\newblock \doi{10.1088/1751-8113/49/16/165001}.
\newblock \url{http://dx.doi.org/10.1088/1751-8113/49/16/165001}.

\bibitem[Peng et~al.(2026)Peng, Lan, Wang, Zhang, and
  Piao]{peng2026agenticevolveevolutionaryprogramsearch}
Ze-Yu Peng, Qing-Yu Lan, Zhan-He Wang, Jun Zhang, and Yun-Song Piao.
\newblock Agenticevolve: Evolutionary program search with persistent language
  model agents that design and run experiments, 2026.
\newblock \url{https://arxiv.org/abs/2610.31326}.

\bibitem[Pfisterer et~al.(2022)Pfisterer, Schneider, Moosbauer, Binder, and
  Bischl]{pfisterer2022yahpogymefficient}
Florian Pfisterer, Lennart Schneider, Julia Moosbauer, Martin Binder, and Bernd
  Bischl.
\newblock Yahpo gym -- an efficient multi-objective multi-fidelity benchmark
  for hyperparameter optimization.
\newblock In \emph{International Conference on Automated Machine Learning
  (AutoML Conf)}, 2022.
\newblock \url{https://arxiv.org/abs/2109.03670}.

\bibitem[Qiu et~al.(2026)Qiu, Hu, Cheng, Tong, Lin, and
  Zhang]{qiu2026algoevoselfevolvingagenticsearch}
Junhao Qiu, Qinglong Hu, Ji~Cheng, Xialiang Tong, Liyong Lin, and Qingfu Zhang.
\newblock Algoevo: Self-evolving agentic search for automated algorithm
  discovery, 2026.
\newblock \url{https://arxiv.org/abs/2609.15820}.

\bibitem[Reinelt(1991)]{Reinelt_1991}
Gerhard Reinelt.
\newblock Tsplib—a traveling salesman problem library.
\newblock \emph{ORSA Journal on Computing}, 3\penalty0 (4):\penalty0 376–384,
  November 1991.
\newblock ISSN 2326-3245.
\newblock \doi{10.1287/ijoc.3.4.376}.
\newblock \url{http://dx.doi.org/10.1287/ijoc.3.4.376}.

\bibitem[Romera-Paredes et~al.(2023)Romera-Paredes, Barekatain, Novikov, Balog,
  Kumar, Dupont, Ruiz, Ellenberg, Wang, Fawzi, Kohli, and
  Fawzi]{Romera_Paredes_2023}
Bernardino Romera-Paredes, Mohammadamin Barekatain, Alexander Novikov, Matej
  Balog, M.~Pawan Kumar, Emilien Dupont, Francisco J.~R. Ruiz, Jordan~S.
  Ellenberg, Pengming Wang, Omar Fawzi, Pushmeet Kohli, and Alhussein Fawzi.
\newblock Mathematical discoveries from program search with large language
  models.
\newblock \emph{Nature}, 625\penalty0 (7995):\penalty0 468–475, December
  2023.
\newblock ISSN 1476-4687.
\newblock \doi{10.1038/s41586-023-06924-6}.
\newblock \url{http://dx.doi.org/10.1038/s41586-023-06924-6}.

\bibitem[Rudolph(1994)]{Rudolph_1994}
G.~Rudolph.
\newblock Convergence analysis of canonical genetic algorithms.
\newblock \emph{IEEE Transactions on Neural Networks}, 5\penalty0 (1):\penalty0
  96–101, 1994.
\newblock ISSN 1045-9227.
\newblock \doi{10.1109/72.265964}.
\newblock \url{http://dx.doi.org/10.1109/72.265964}.

\bibitem[Sharma(2025)]{sharma2025openevolve}
A.~Sharma.
\newblock Openevolve: an open-source evolutionary coding agent.
\newblock Software, 2025.
\newblock \url{https://pypi.org/project/openevolve/}.

\bibitem[Shinn et~al.(2023)Shinn, Cassano, Gopinath, Narasimhan, and
  Yao]{Shinn_2023}
Noah Shinn, Federico Cassano, Ashwin Gopinath, Karthik Narasimhan, and Shunyu
  Yao.
\newblock Reflexion: language agents with verbal reinforcement learning.
\newblock In \emph{Advances in Neural Information Processing Systems 36},
  NeurIPS 2023, page 8634–8652. Neural Information Processing Systems
  Foundation, Inc. (NeurIPS), 2023.
\newblock \doi{10.52202/075280-0377}.
\newblock \url{http://dx.doi.org/10.52202/075280-0377}.

\bibitem[Shojaee et~al.(2025)Shojaee, Meidani, Gupta, Farimani, and
  Reddy]{shojaee2025llmsrscientificequationdiscovery}
Parshin Shojaee, Kazem Meidani, Shashank Gupta, Amir~Barati Farimani, and
  Chandan~K Reddy.
\newblock Llm-sr: Scientific equation discovery via programming with large
  language models.
\newblock In \emph{International Conference on Learning Representations
  (ICLR)}, 2025.
\newblock \url{https://arxiv.org/abs/2404.18400}.

\bibitem[Sigmund(2001)]{Sigmund_2001}
O.~Sigmund.
\newblock A 99 line topology optimization code written in matlab.
\newblock \emph{Structural and Multidisciplinary Optimization}, 21\penalty0
  (2):\penalty0 120–127, April 2001.
\newblock ISSN 1615-1488.
\newblock \doi{10.1007/s001580050176}.
\newblock \url{http://dx.doi.org/10.1007/s001580050176}.

\bibitem[Snell et~al.(2024)Snell, Lee, Xu, and
  Kumar]{snell2024scalingllmtesttimecompute}
Charlie Snell, Jaehoon Lee, Kelvin Xu, and Aviral Kumar.
\newblock Scaling llm test-time compute optimally can be more effective than
  scaling model parameters, 2024.
\newblock \url{https://arxiv.org/abs/2408.03314}.

\bibitem[Stigler(1961)]{Stigler_1961}
George~J. Stigler.
\newblock The economics of information.
\newblock \emph{Journal of Political Economy}, 69\penalty0 (3):\penalty0
  213–225, June 1961.
\newblock ISSN 1537-534X.
\newblock \doi{10.1086/258464}.
\newblock \url{http://dx.doi.org/10.1086/258464}.

\bibitem[Tang et~al.(2024)Tang, Hu, Zhou, Zhong, Zheng, Si, and
  Ellis]{Tang_2024}
Hao Tang, Keya Hu, Jin Zhou, Sicheng Zhong, Wei-Long Zheng, Xujie Si, and Kevin
  Ellis.
\newblock Code repair with llms gives an exploration-exploitation tradeoff.
\newblock In \emph{Advances in Neural Information Processing Systems 37},
  NeurIPS 2024, page 117954–117996. Neural Information Processing Systems
  Foundation, Inc. (NeurIPS), 2024.
\newblock \doi{10.52202/079017-3746}.
\newblock \url{http://dx.doi.org/10.52202/079017-3746}.

\bibitem[Tanveer(2026)]{tanveer2026levistrongersearcharchitectures}
Temoor Tanveer.
\newblock Levi: Stronger search architectures can substitute for larger llms in
  evolutionary search, 2026.
\newblock \url{https://arxiv.org/abs/2605.09764}.

\bibitem[Weitzman(1979)]{Weitzman_1979}
Martin~L. Weitzman.
\newblock Optimal search for the best alternative.
\newblock \emph{Econometrica}, 47\penalty0 (3):\penalty0 641, May 1979.
\newblock ISSN 0012-9682.
\newblock \doi{10.2307/1910412}.
\newblock \url{http://dx.doi.org/10.2307/1910412}.

\bibitem[Wu et~al.(2025)Wu, Sun, Li, Welleck, and
  Yang]{wu2025inferencescalinglawsempirical}
Yangzhen Wu, Zhiqing Sun, Shanda Li, Sean Welleck, and Yiming Yang.
\newblock Inference scaling laws: An empirical analysis of compute-optimal
  inference for problem-solving with language models, 2025.
\newblock \url{https://arxiv.org/abs/2408.00724}.

\bibitem[Yang et~al.(2024)Yang, Wang, Lu, Liu, Le, Zhou, and
  Chen]{yang2024largelanguagemodelsoptimizers}
Chengrun Yang, Xuezhi Wang, Yifeng Lu, Hanxiao Liu, Quoc~V. Le, Denny Zhou, and
  Xinyun Chen.
\newblock Large language models as optimizers.
\newblock In \emph{International Conference on Learning Representations
  (ICLR)}, 2024.
\newblock \url{https://arxiv.org/abs/2309.03409}.

\bibitem[Yang et~al.(2026)Yang, Zhong, Li, Wu, Yuan, Chen, Yang, and
  Yue]{yang2026turboevolvefastrobustllmdriven}
Yang Yang, Zining Zhong, Jindong Li, Jiemin Wu, Kaishen Yuan, Wenshuo Chen,
  Menglin Yang, and Yutao Yue.
\newblock Turboevolve: Towards fast and robust llm-driven program evolution,
  2026.
\newblock \url{https://arxiv.org/abs/2604.18607}.

\bibitem[Ye et~al.(2024)Ye, Wang, Cao, Berto, Hua, Kim, Park, and
  Song]{Ye_2024}
Haoran Ye, Jiarui Wang, Zhiguang Cao, Federico Berto, Chuanbo Hua, Haeyeon Kim,
  Jinkyoo Park, and Guojie Song.
\newblock Reevo: Large language models as hyper-heuristics with reflective
  evolution.
\newblock In \emph{Advances in Neural Information Processing Systems 37},
  NeurIPS 2024, page 43571–43608. Neural Information Processing Systems
  Foundation, Inc. (NeurIPS), 2024.
\newblock \doi{10.52202/079017-1381}.
\newblock \url{http://dx.doi.org/10.52202/079017-1381}.

\bibitem[Zhang et~al.(2026{\natexlab{a}})Zhang, Hu, Lu, Lange, and
  Clune]{zhang2026darwingodelmachineopenended}
Jenny Zhang, Shengran Hu, Cong Lu, Robert Lange, and Jeff Clune.
\newblock Darwin godel machine: Open-ended evolution of self-improving agents,
  2026{\natexlab{a}}.
\newblock \url{https://arxiv.org/abs/2505.22954}.

\bibitem[Zhang et~al.(2026{\natexlab{b}})Zhang, Gu, Ruan, Song, Peng, Han,
  Xiang, Wang, Yang, Ouyang, Liu, Wu, and
  Luo]{zhang2026harnessingagenticevolution}
Jiayi Zhang, Yongfeng Gu, Jianhao Ruan, Maojia Song, Yiran Peng, Zhiguang Han,
  Jinyu Xiang, Zhitao Wang, Caiyin Yang, Yixi Ouyang, Bang Liu, Chenglin Wu,
  and Yuyu Luo.
\newblock Harnessing agentic evolution, 2026{\natexlab{b}}.
\newblock \url{https://arxiv.org/abs/2605.13821}.

\bibitem[Zhang et~al.(2024)Zhang, Liu, Lin, Wang, Lu, and Zhang]{Zhang_2024}
Rui Zhang, Fei Liu, Xi~Lin, Zhenkun Wang, Zhichao Lu, and Qingfu Zhang.
\newblock \emph{Understanding the Importance of Evolutionary Search
  in Automated Heuristic Design with Large Language Models}, page 185–202.
\newblock Springer Nature Switzerland, 2024.
\newblock ISBN 9783031700682.
\newblock \doi{10.1007/978-3-031-70068-2_12}.
\newblock \url{http://dx.doi.org/10.1007/978-3-031-70068-2_12}.

\bibitem[Zhang et~al.(2026{\natexlab{c}})Zhang, Yu, Wang, Max, Fan, Reed,
  Mirhoseini, and Su]{zhang2026kernelbenchverifiedllmgeneratedkernelsactually}
Yunxiang Zhang, Ping Yu, Jianyu Wang, Max, Fan, Julian Reed, Azalia Mirhoseini,
  and Will Su.
\newblock Kernelbench-verified: Do llm-generated kernels actually beat
  pytorch?, 2026{\natexlab{c}}.
\newblock \url{https://arxiv.org/abs/2607.16241}.

\bibitem[Zou et~al.(2026)Zou, Lam, Zhao, Chen, Tang, Yu, Zhu, Anumasa, Zhang,
  Zhang, Liu, Jiang, Goyal, and Liu]{zou2026fmlbenchcontrolledstudyai}
Qiran Zou, Hou~Hei Lam, Wenhao Zhao, Tingting Chen, Yiming Tang, Samson Yu,
  Yingtao Zhu, Srinivas Anumasa, Zufeng Zhang, Tianyi Zhang, Chang Liu,
  Zhengyao Jiang, Anirudh Goyal, and Dianbo Liu.
\newblock Fml-bench: A controlled study of ai research agent strategies from
  the perspective of search dynamics, 2026.
\newblock \url{https://arxiv.org/abs/2605.17373}.

\end{thebibliography}

\clearpage
\newpage
\beginappendix

\FloatBarrier
\section{Scoring in a shared environment}
\label{sec:A}

\subsection*{How the environments differ}

This appendix explains why the scores need one shared environment, how we re-scored the runs in it, and what the re-scoring changed. All seven methods use the same scoring function, but each published system calls it from its own evaluation process. OpenEvolve, ShinkaEvolve and CodeEvolve run as copies of their released code, each with its own dependency folder first on the Python import path. Their evaluators therefore loaded that folder's NumPy 2.5.2 and their own thread settings, and ShinkaEvolve used its default of 192 maths-library threads per evaluation. Our own methods used the study environment's NumPy 2.0.2 and one thread.

On most tasks the library build does not affect the score. The Eigenvalues task is the exception, because it scores a program by its run time against a NumPy reference. The same seed program therefore scored 0.119, 0.097 or 0.081, depending on which method evaluated it (Figure~\ref{fig:20}(a)).

\subsection*{Re-scoring the Eigenvalues runs}

\begin{figure}[!htb]
  \centering
  \includegraphics[width=\linewidth]{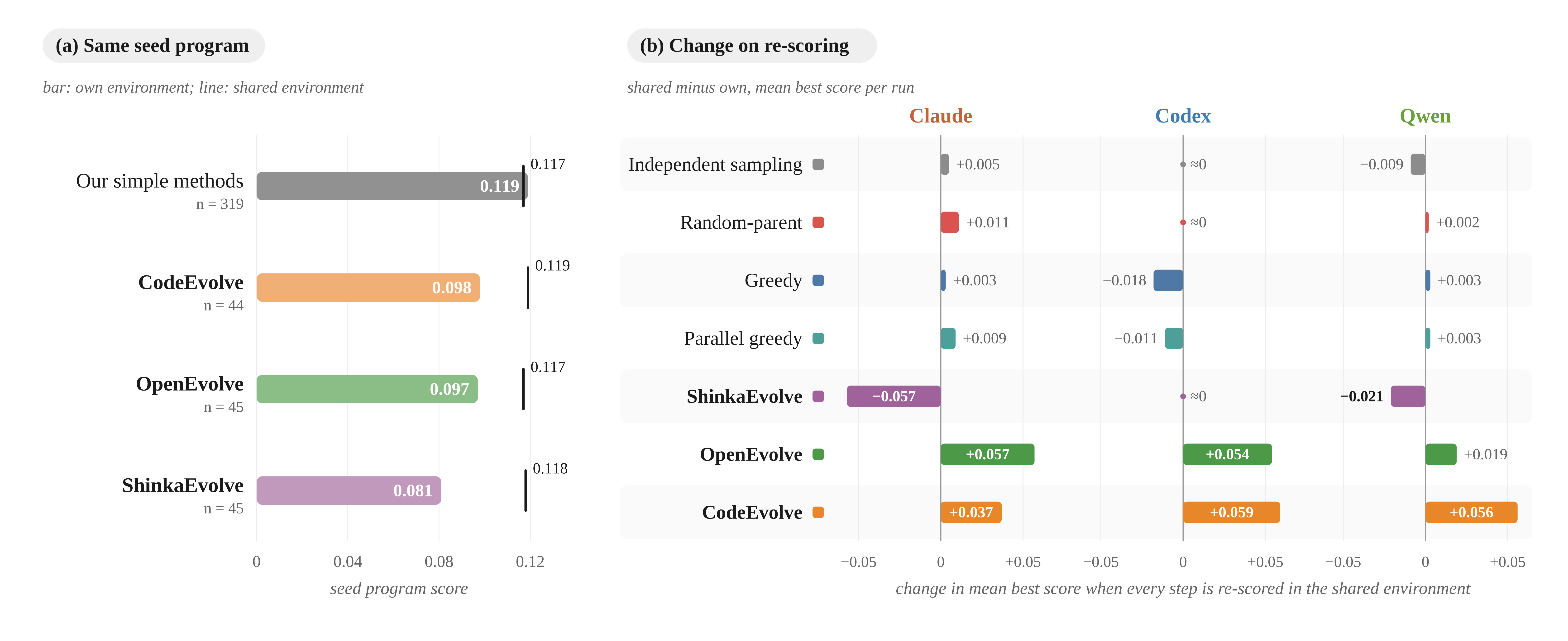}
  \caption{\textbf{Eigenvalues scores in each method's own environment and in the shared environment, by method.} (a) Median score of the identical seed program in each method's own environment (bar) and in the shared environment (line), over our own methods (n = 319 runs), CodeEvolve (44), OpenEvolve (45) and ShinkaEvolve (45). (b) Change in mean best score per run when every step is re-scored in the shared environment (shared minus own), for 7 methods in 3 families (354 runs).}
  \label{fig:20}
\end{figure}

We re-scored all 188,838 Eigenvalues programs from 539 runs in the shared environment, with the same scoring function, the same NumPy build and one maths-library thread. This includes 26,789 programs from the 89 ShinkaEvolve and CodeEvolve runs, which kept their own libraries during the run on purpose. All method comparisons use the highest re-scored program of each run over all attempts, so a method is not penalized when its own evaluator mis-ranked its best program. Re-scoring raises the scores of CodeEvolve and OpenEvolve in every family, and it moves Independent Sampling, Random-Parent and the two greedy methods by at most 0.018 in mean best score (Figure~\ref{fig:20}(b)).

We re-scored after the runs finished. During a run, each method chose its parents by the score its own evaluator recorded, so re-scoring corrects how the Eigenvalues runs are measured and cannot show how a method would have searched with the shared scores. We recommend that future comparisons force every method's evaluator onto one set of libraries.

The other tasks need no correction. We also re-scored every run on ALE-Bench Lite and the two autocorrelation tasks, where timing can also affect the score. The largest change in a method's mean best score was 0.15\%, within repeat-to-repeat noise of up to ±0.60\%, and no method comparison moved beyond noise. Topology Optimisation, NanoGPT Recipe and GPU Kernels use fixed compute budgets or a reference timed in the same process, so only floating-point differences remain.

\subsection*{Compute limits}

Every candidate program runs in a separate process with one maths-library thread, under an evaluation time limit of 360 seconds (900 seconds for ALE-Bench Lite). Seed programs range from 20 to 119 lines of code. Each run must finish within one week, the limit per run of our compute cluster. One 3,000-attempt run of the compute budget test (Section 6.1) took between about 1 and 2.5 days on NanoGPT Recipe, Topology Optimisation and Eigenvalues.

\section{Per-task tests of method and model differences}
\label{sec:B}

This appendix gives the per-task Friedman tests behind Section 3.5. All tests use the first-stage Claude runs, with 1 seed and 28 runs per task.

The methods test compares the 7 methods, with models as blocks. The two model tests use methods as blocks and compare either all 4 Claude models or only Sonnet and the two Opus models. The second test leaves out Haiku, the weakest model, to check whether the model differences come only from it. Within each test family, the p-values are Holm-adjusted over the 10 tasks of Figure~\ref{fig:1}.

The test without Haiku checks whether the model differences come only from the weakest model. The three stronger models then separate on none of the five saturated tasks and on 1 of the 10 tasks overall. Among the methods tests, only ALE-Bench Lite has p below 0.05.

\begin{table}[!htb]
  \centering\small
  \caption{\textbf{Holm-adjusted Friedman test p-values per task, for the methods test and the two model tests.} Bold marks p below 0.05.}
  \label{tab:13}
  {\setlength{\tabcolsep}{3.5pt} \renewcommand{\arraystretch}{1.04}
  \small
\begin{tabular}{l l r r r}
\toprule
\textbf{Task} & \textbf{Class} & \textbf{Methods} & \textbf{Models (all 4)} & \textbf{Models without Haiku} \\
\midrule
Circle Packing & saturated & 0.80 & \tabbold{0.0042} & 0.27 \\
Min-Max Distance & saturated & 1 & \tabbold{0.0092} & 0.57 \\
TSP & saturated & 0.50 & \tabbold{0.0022} & 1 \\
Sorting Network & saturated & 1 & \tabbold{0.0062} & 0.30 \\
LABS & saturated & 1 & \tabbold{0.0061} & 1 \\
\midrule
ALE-Bench Lite & headroom & \tabbold{0.024} & \tabbold{0.0092} & 0.30 \\
Autocorrelation 1 & headroom & 1 & \tabbold{0.029} & 0.17 \\
Autocorrelation 2 & headroom & 0.80 & \tabbold{0.0092} & \tabbold{0.038} \\
NanoGPT Recipe & headroom & 0.24 & 0.21 & 1 \\
Topology Optimisation & headroom & 0.90 & 0.054 & 0.16 \\
\bottomrule
\end{tabular}
}
\end{table}

\section{Task sources and changes}
\label{sec:C}

This appendix records the public source of each of the 20 tasks of Section 3.2, how we use it and what we changed (Table~\ref{tab:14}), and gives notes on data and instances.

\begin{itemize}
  \item \emph{As-is} tasks run on official data with the official scorer.
  \item \emph{Adapted} tasks keep the public problem or data but change the scorer, subset, interface or limits.
  \item \emph{Re-created} tasks take only a name or idea from public work and use our own instances, data or simulator.
\end{itemize}

\begin{table}[!tbp]
  \centering\small
  \caption{\textbf{Public source, use and changes for each of the 20 tasks.}}
  \label{tab:14}
  {\setlength{\tabcolsep}{3.5pt} \renewcommand{\arraystretch}{1.04}
  \small
\begin{tabularx}{\linewidth}{>{\raggedright\arraybackslash}p{1.11in}>{\raggedright\arraybackslash}p{1.59in}l >{\raggedright\arraybackslash}X}
\toprule
\textbf{Task} & \textbf{Public source} & \textbf{Use} & \textbf{What we changed} \\
\midrule
Circle Packing & AlphaEvolve \citep{novikov2025alphaevolvecodingagentscientific}, via CodeEvolve \citep{assumpcao2026codeevolveopensourceevolutionary} & adapted & Same problem and baseline, one shared scorer with a soft overlap penalty \\
Min-Max Distance & AlphaEvolve \citep{novikov2025alphaevolvecodingagentscientific}, via CodeEvolve \citep{assumpcao2026codeevolveopensourceevolutionary} & adapted & Same problem, score is the ratio to AlphaEvolve's value, evaluator from the CodeEvolve repository \\
Autocorrelation 1 & AlphaEvolve \citep{novikov2025alphaevolvecodingagentscientific}, via CodeEvolve \citep{assumpcao2026codeevolveopensourceevolutionary} & adapted & Same problem and seed, divisor 1.5031 from the CodeEvolve evaluator (AlphaEvolve reports 1.50316) \\
Autocorrelation 2 & AlphaEvolve \citep{novikov2025alphaevolvecodingagentscientific}, via CodeEvolve \citep{assumpcao2026codeevolveopensourceevolutionary} & adapted & Same problem, divisor 0.962 from the CodeEvolve evaluator (AlphaEvolve reports 0.96102) \\
LABS & low-autocorrelation binary sequences (LABS), a classic problem \citep{Packebusch_2016} & re-created & Own verifier for length 48, baseline is a computed fixed-seed local search \\
Sorting Network & Batcher's odd-even mergesort \citep{Batcher_1968} (name only) & re-created & Own 0-1-principle verifier for 10 inputs, baseline is Batcher's 32-comparator network \\
TSP & TSPLIB \citep{Reinelt_1991} (metric convention only) & re-created & Six generated instances with TSPLIB sizes, reference is an iterated-local-search tour, not a proven optimum \\
Eigenvalues & none, our own task & re-created & Own scorer: correctness-gated speed-up over NumPy's eigvalsh on three seeded matrices \\
GPU Kernels & KernelBench \citep{ouyang2025kernelbenchllmswriteefficient} & adapted & One built-in problem (matmul, bias and ReLU, a twin of KernelBench Level 2 problem 76), gated speed-up under a strict timing protocol \\
NanoGPT Recipe & nanoGPT \citep{karpathy2022nanogpt} (name only) & re-created & Generated Markov corpus, one-block NumPy transformer, 400,000-token budget, CPU only \\
NAS-Bench-201 & NAS-Bench-201 \citep{dong2020nasbench201extendingscopereproducible} (name only) & as-is (data) & Official CIFAR-100 table, fitness is accuracy over the expected best of 10 random draws \\
Optimizer Search & none, our own task, in the spirit of the Lion search \citep{Chen_2023} & re-created & Five generated objectives, 200 gradient steps, score relative to momentum SGD \\
Cartpole & classic cart-pole problem \citep{Barto_1983} (name only) & re-created & Own physics, not Gymnasium, 20 fixed episodes, 500-step cap \\
Reward Function Search & none, our own task, in the spirit of Eureka \citep{ma2024eurekahumanlevelrewarddesign} & re-created & A fixed learner picks 1 of 60 linear policies under the evolved reward, scored on true balance time \\
Topology Optimisation & Sigmund's 99-line topology optimisation code \citep{Sigmund_2001} & re-created & Re-implemented from the paper's method: 24 by 12 mesh, 3 load cases, 25 iterations \\
BBOB & BBOB / COCO \citep{Hansen_2020} (name only) & re-created & 5 BBOB functions x 3 generated instances in dimension 5, 2,000 evaluations, COCO archive not used \\
HPO Surrogate & hyperparameter optimisation (HPO), YAHPO Gym \citep{pfisterer2022yahpogymefficient} (name only) & re-created & Generated surrogate surfaces, 120 evaluations per problem \\
Coding Exercises & CodeContests \citep{Li_2022} (name only) & re-created & 5 textbook problem families x 12 generated instances, no CodeContests problem is used \\
Software Repair & QuixBugs \citep{Lin_2017} (name only, as a style) & re-created & 10 classic functions with one hand-written bug each and hand-written hidden tests \\
ALE-Bench Lite & ALE-Bench \citep{Imajuku_2025} & adapted & Official data and scorers, 10 problems, Python standard-library solver, per-input limit of 5 times the contest time, 1 CPU \\
\bottomrule
\end{tabularx}
}
\end{table}

\textbf{Data and instances. }TSP uses our own generated instances with the reference sizes from TSPLIB instances \citep{Reinelt_1991}. The other generated tasks of Section 3.2 draw their instances from a fixed seed inside the evaluator, so no external data is fetched or redistributed. For Software Repair, the functions, bugs, hidden tests and reference solutions were all hand-written for this study, and no external corpus is copied. No model can therefore have seen these instances or their solutions in training.

For two tasks the generator fixes the best reachable score. The known entropy of the NanoGPT text sets the bits-per-byte floor, and each BBOB optimum is exact by construction.

\section{Token accounting and token rate units}
\label{sec:D}

This appendix details how Section 3.4 counts net tokens and TRU. Net tokens subtract only F, which is measured once per model before the runs, and count output tokens in full.

TRU counts use the list prices of 11 October 2026 at the full input rate for every model and method, with no discount for cached input tokens. The cached share of a prompt depends on how each coding tool reuses its prompt across calls. A cached prompt is also not always computationally cheaper. Cache writes requires 1.25 times the input rate, and Opus 4.7 runs require 5\% more at cache rates. Measuring computational cost at the full input rate therefore compares methods by their token demand alone.

\textbf{TRU results with cache prices.} OpenAI lists a lower rate for cached input, the part of a prompt that repeats an earlier prompt, and a higher rate for writing input to the cache. These are 0.40 and 5.00 TRU per 1,000 tokens for GPT-5.6 Sol, and 0.02 and 0.25 TRU for GPT-5.6 Luna. Every Codex method recorded which input tokens were cached, so Table~\ref{tab:21} remeasures all Codex runs at these rates. The discount differs by method, because methods repeat different shares of their prompts. With cache prices, Greedy rises from +0.24 to +0.34 and CodeEvolve falls from +0.40 to +0.24, so the two swap second and third place. No clear result changes, and Parallel Greedy still leads. Greedy stays clearly above zero, OpenEvolve and Independent Sampling stay clearly below zero, and GPT-5.6 Sol and Luna stay level. For Claude, only the CodeEvolve and ShinkaEvolve adapters kept the split, and our own methods, SFG and OpenEvolve kept total input tokens only, so the Claude TRU counts cannot be remeasured in the same way. The Qwen models are self-hosted and have no TRU count.

\begin{table}[!htb]
  \centering\small
  \caption{\textbf{Per-model list prices of 11 October 2026, in TRU per 1,000 tokens.}}
  \label{tab:15}
  {\setlength{\tabcolsep}{3.5pt} \renewcommand{\arraystretch}{1.04}
  \small
\begin{tabular}{l r r}
\toprule
\textbf{Model} & \textbf{Input} & \textbf{Output} \\
\midrule
Claude Haiku 4.5 & 1.00 & 5.00 \\
Claude Sonnet 4.6 & 3.00 & 15.00 \\
Claude Opus 4.7 & 5.00 & 25.00 \\
Claude Opus 5.5 & 4.00 & 20.00 \\
GPT-5.6 Luna & 0.20 & 1.20 \\
GPT-5.6 Sol & 4.00 & 20.00 \\
\bottomrule
\end{tabular}
}
\end{table}

\begin{table}[!htb]
  \centering\small
  \caption{\textbf{Codex relative advantage per TRU at list prices and at cache prices.}}
  \label{tab:21}
  {\setlength{\tabcolsep}{3.5pt} \renewcommand{\arraystretch}{1.04}
  \small
\begin{tabular}{l c c}
\toprule
\textbf{Codex} & \textbf{List prices (main text)} & \textbf{Cache prices} \\
\midrule
\multicolumn{3}{l}{\textsc{Methods}} \\
\quad Parallel Greedy & +0.42 [−0.05, +0.81] & +0.44 [−0.00, +0.84] \\
\quad CodeEvolve & +0.40 [−0.04, +0.73] & +0.24 [−0.27, +0.61] \\
\quad Greedy & +0.24 [+0.06, +0.41] & +0.34 [+0.16, +0.51] \\
\quad Random-Parent & +0.03 [−0.29, +0.40] & +0.09 [−0.19, +0.44] \\
\quad ShinkaEvolve & −0.12 [−0.42, +0.25] & −0.15 [−0.50, +0.27] \\
\quad OpenEvolve & −0.35 [−0.63, −0.09] & −0.44 [−0.73, −0.12] \\
\quad Independent Sampling & −0.61 [−1.12, −0.20] & −0.51 [−1.06, −0.06] \\
\midrule
\multicolumn{3}{l}{\textsc{Models}} \\
\quad GPT-5.6 Luna & +0.12 [−0.40, +0.67] & +0.10 [−0.42, +0.65] \\
\quad GPT-5.6 Sol & −0.12 [−0.67, +0.40] & −0.10 [−0.65, +0.42] \\
\bottomrule
\end{tabular}
\par\vspace{3pt}{\footnotesize\raggedright Mean relative advantage z per TRU with its 95\% interval by task. Method rows use 59 task, seed and model groups, and model rows use 209 task, seed and method groups.\par}
}
\end{table}

\section{Additional results on task classes, search methods and models}
\label{sec:E}

This appendix gives the estimates and 95\% intervals behind results that Sections 3.5 to 5.2 report in the text. Values use 6 headroom tasks with 5 seeds unless noted, with 95\% intervals by task. z marks a relative advantage, and a positive net win favours the first method.

\begin{table}[!htb]
  \centering\small
  \caption{\textbf{How first-stage runs end on saturated and headroom tasks (Section 3.5).}}
  \label{tab:16}
  {\setlength{\tabcolsep}{3.5pt} \renewcommand{\arraystretch}{1.04}
  \small
\begin{tabularx}{\linewidth}{>{\raggedright\arraybackslash}p{2.62in}>{\raggedright\arraybackslash}p{0.80in}>{\raggedright\arraybackslash}X>{\raggedright\arraybackslash}p{1.15in}}
\toprule
\textbf{Comparison} & \textbf{Computational cost unit} & \textbf{Effect (95\% interval)} & \textbf{Verdict} \\
\midrule
Saturated tasks (Fig.~\ref{fig:1}): runs tied with best run (Claude, 1 seed, 28 runs/task) & final score & 64\% to 89\% & methods end level \\
Saturated tasks: median gap to best run & final score & 0 (<0.001\% of seed-to-best range) & n/a \\
Headroom tasks: runs tied with best run & final score & 4\% to 46\% & runs spread out \\
Headroom tasks: median gap to best run & final score & 1.3\% (Autocorrelation 1) to 35\% (ALE-Bench Lite) of seed-to-best range & outside tie zone \\
Widest tie zone & final score & about 4\% of seed-to-best range (Autocorrelation 2) & n/a \\
Haiku runs reaching best score, four of five saturated tasks & final score & 0 of 7 each & n/a \\
\bottomrule
\end{tabularx}
}
\end{table}

\begin{table}[!htb]
  \centering\small
  \caption{\textbf{Method ranks and paired comparisons at equal computational cost (Sections 4.1 and 4.2).}}
  \label{tab:17}
  {\setlength{\tabcolsep}{3.5pt} \renewcommand{\arraystretch}{1.04}
  \small
\begin{tabularx}{\linewidth}{>{\raggedright\arraybackslash}p{2.62in}>{\raggedright\arraybackslash}p{0.80in}>{\raggedright\arraybackslash}X>{\raggedright\arraybackslash}p{1.15in}}
\toprule
\textbf{Comparison} & \textbf{Computational cost unit} & \textbf{Effect (95\% interval)} & \textbf{Verdict} \\
\midrule
CodeEvolve, Codex & attempts & +0.64 z [+0.36, +0.87] & first, clearly above average \\
ShinkaEvolve, Qwen & attempts & +0.35 z [−0.20, +0.82] & first, no clear difference from average \\
Parallel Greedy, Claude & attempts / net tokens / TRU & +0.44 z [+0.25, +0.68] / +0.59 z [+0.38, +0.85] / +0.50 z [+0.26, +0.77] & first in every unit \\
Greedy over OpenEvolve, Codex & attempts / net tokens / TRU & +0.30 ± 0.13 / +0.47 ± 0.23 / +0.33 ± 0.17 & Greedy clearly ahead \\
Parallel Greedy over OpenEvolve, Codex & attempts / net tokens / TRU & +0.33 ± 0.20 / +0.43 ± 0.20 / +0.30 ± 0.20 & Parallel Greedy clearly ahead \\
Greedy over Independent Sampling, Claude & attempts / net tokens / TRU & +0.45 ± 0.17 / +0.43 ± 0.17 / +0.42 ± 0.18 & Greedy clearly ahead \\
Greedy over Independent Sampling, Codex & attempts and net tokens / TRU & +0.47 ± 0.20 / +0.43 ± 0.23 & Greedy clearly ahead \\
Greedy over Independent Sampling, Qwen & attempts & +0.36 ± 0.31 & no clear difference (mean-difference interval includes 0) \\
Greedy over Independent Sampling, Qwen & net tokens & +0.18 ± 0.47 & no clear difference \\
\bottomrule
\end{tabularx}
}
\end{table}

\begin{table}[!htb]
  \centering\small
  \caption{\textbf{Best-parent ratio, strong-start test and parallel chains (Section 4.3).}}
  \label{tab:18}
  {\setlength{\tabcolsep}{3.5pt} \renewcommand{\arraystretch}{1.04}
  \small
\begin{tabularx}{\linewidth}{>{\raggedright\arraybackslash}p{2.62in}>{\raggedright\arraybackslash}p{0.80in}>{\raggedright\arraybackslash}X>{\raggedright\arraybackslash}p{1.15in}}
\toprule
\textbf{Comparison} & \textbf{Computational cost unit} & \textbf{Effect (95\% interval)} & \textbf{Verdict} \\
\midrule
Attempts measured, Codex / Qwen & n/a & 16,744 / 26,909, best parent in 62\% / 61\% & n/a \\
Ratio R on scores each method logged, Codex / Qwen & net tokens & 3.44× / 3.11× & same verdicts \\
Strong-start test set & n/a & 5 tasks, Sonnet and Opus 5.5, 2 methods, 5 seeds, 100 pairs, start ≈90\% of task maximum & n/a \\
Improvement share in first 30 attempts, strong / weak start & attempts & 71\% ± 4\% / 94\%, difference −0.23 ± 0.04 & strong start clearly less early \\
Strong-start runs still improving above repeat noise & n/a & 83\%, median improvement 0.063 of task range & most still improve \\
Improvement share from first rewrite, strong / weak start & attempts & 18\% ± 5\% / 75\% & first improvement repairs weak seed \\
Improvement share in first 10\% of net tokens, strong / weak start & net tokens & 74\% ± 4\% / 95\% & n/a \\
Parallel Greedy minus Greedy, Claude (second-stage grid) & every unit & +0.021 [+0.012, +0.035] of task range, net win +0.24 ± 0.10 & Parallel Greedy clearly ahead \\
Parallel Greedy minus Greedy, Codex (second-stage grid) & every unit & −0.009 ± 0.029 of task range, net win +0.20 ± 0.25 & no clear difference \\
Parallel Greedy minus Greedy, Qwen (second-stage grid) & attempts / net tokens & +0.005 [−0.003, +0.015] / +0.008 ± 0.009 of task range & no clear difference \\
Cross-family test, Codex (30 task-seed clusters) & matched net tokens & +0.055 ± 0.044 of headroom closed, p 0.017 & clear improvement \\
Cross-family test, Qwen & matched net tokens & +0.013 ± 0.025 of headroom closed, p 0.35 & no clear improvement \\
Same test on scores each method logged, Codex / Qwen & matched net tokens & +0.054 / +0.012 of headroom closed & same verdicts \\
Mean gap among Random-Parent, Greedy and Parallel Greedy (24 comparisons) & n/a & 2.1\% of task range & small \\
\bottomrule
\end{tabularx}
}
\end{table}

\begin{table}[!htb]
  \centering\small
  \caption{\textbf{Strongest against weakest model in each family (Section 5.1).} The model comparisons use 1,887 runs over the three families.}
  \label{tab:19}
  {\setlength{\tabcolsep}{3.5pt} \renewcommand{\arraystretch}{1.04}
  \small
\begin{tabularx}{\linewidth}{>{\raggedright\arraybackslash}p{2.62in}>{\raggedright\arraybackslash}p{0.80in}>{\raggedright\arraybackslash}X>{\raggedright\arraybackslash}p{1.15in}}
\toprule
\textbf{Comparison} & \textbf{Computational cost unit} & \textbf{Effect (95\% interval)} & \textbf{Verdict} \\
\midrule
Opus 5.5 / Haiku & net tokens & +0.92 z / −0.83 z & strongest clearly above weakest \\
Sol / Luna & net tokens & +0.52 z / −0.52 z & strongest clearly above weakest \\
Qwen3.6-27B and Qwen3.8-27B / Qwen3.5-9B & net tokens & +0.62 z and +0.42 z / −1.05 z & strongest clearly above weakest \\
Sol / Luna & TRU & −0.12 z / +0.12 z & no clear difference \\
\bottomrule
\end{tabularx}
}
\end{table}

\FloatBarrier
\section{Search methods in detail}
\label{sec:F}

Table~\ref{tab:20} gives the rules of every search method in this paper. All values come from the code and launch configurations of the runs we report.

\begin{table}[!tbp]
  \centering\small
  \caption{\textbf{Search methods in detail.} ``Builds on'' is the program the next attempt changes. ``What the model sees'' is the content of the prompt beyond the task description.}
  \label{tab:20}
  {\small\setlength{\tabcolsep}{3pt}\renewcommand{\arraystretch}{1.15}
\begin{tabular}{>{\raggedright\arraybackslash}p{\dimexpr 0.128\linewidth-2\tabcolsep\relax}>{\raggedright\arraybackslash}p{\dimexpr 0.216\linewidth-2\tabcolsep\relax}>{\raggedright\arraybackslash}p{\dimexpr 0.128\linewidth-2\tabcolsep\relax}>{\raggedright\arraybackslash}p{\dimexpr 0.216\linewidth-2\tabcolsep\relax}>{\raggedright\arraybackslash}p{\dimexpr 0.088\linewidth-2\tabcolsep\relax}>{\raggedright\arraybackslash}p{\dimexpr 0.225\linewidth-2\tabcolsep\relax}}
\toprule
\textbf{Method} & \textbf{Builds on} & \textbf{Chains} & \textbf{What the model sees} & \textbf{Models} & \textbf{Extra rule} \\
\midrule
Independent Sampling & The seed program, every attempt & 1 & Seed code and task prompt. No scores, no history & One model & None \\
Random-Parent & One earlier valid program, chosen uniformly at random & 1 & Parent code, its scores and evaluator feedback & One model & None \\
Greedy & The best program so far, replaced only by a strictly higher score & 1 & As Random-Parent & One model & None \\
Parallel Greedy & Each chain's best program & 4, taking turns (75 attempts each) & As Greedy & One model & Every 10 attempts, the overall best is copied into the weakest chain \\
OpenEvolve 0.3.2 & Its own MAP-Elites and island sampling & 5 islands & Parent, 3 top, 2 diverse and 2 inspiration programs, evaluator feedback & One model & Upstream defaults, with staged evaluation and retries off \\
CodeEvolve 0.3.1 & A random program with probability 0.2, otherwise tournament or rank selection & 5 islands (10 on Circle Packing and Autocorrelation 1 and 2), ring migration & Parent, 2 or 3 inspiration programs, recent ancestor history, evaluator feedback. Prompt rewriting enabled & One model & Per-task settings follow the CodeEvolve paper \\
ShinkaEvolve 0.0.5 & Weighted choice over its archive of 40 programs & 5 islands & Parent, 4 archive and 2 top programs, text feedback. Meta-recommendations enabled & One model & Edit types diff, full and crossover at 0.4, 0.4 and 0.2 \\
BG & The best program; after a stall, also up to 4 side lines & 1 & As Greedy. Side-line turns add the best and the next top program as examples. For the stronger models, every prompt also asks for a structural change & One model & A stall is 20 attempts with no new best. Side lines start from the top 8 programs, take turns with the best, and a line with no improvement in 10 of its attempts is replaced. A new best closes all lines \\
SFG & As Greedy & 1 & As Greedy & Two models & None beyond the model switch \\
SFPG & As Parallel Greedy & 4 & As Greedy & Two models & None beyond the model switch \\
Restarts & Greedy inside each segment. Each segment starts again from the seed & 1 at a time & As Greedy & One model & 3 segments of 100 or 6 of 50 attempts. The best over all segments is reported \\
\bottomrule
\end{tabular}
}
\end{table}

\textbf{Shared settings.} Every run makes 300 attempts. An attempt is one program that the model proposes. The seed program is never counted as an attempt. The published systems also score the seed program once before their search starts (CodeEvolve once on each island), and these scorings are not counted either. OpenEvolve runs 300 iterations, CodeEvolve runs 300 divided by its number of islands on each island, and ShinkaEvolve runs 301 generations, of which generation 0 is the seed. A model call may take up to 840 s with 2 retries, and an attempt up to 2,700 s. A program has 360 s to run its evaluation (900 s on ALE-Bench Lite). A program that fails, runs out of time or copies its parent gets the lowest score, counts as an attempt and never becomes a parent. If a reply copies its parent exactly, our methods (except Independent Sampling) retry the attempt once, and both calls are billed. When two programs tie, the earlier one is kept. No method sets a temperature. Claude models run with thinking off, low reasoning effort and a limit of 16,384 output tokens, and Codex and Qwen models with a limit of 32,768.

\textbf{Two-model handoff.} SFG and SFPG use two models of one family, a strong model that starts the search and a computationally cheaper model that continues it. SFG uses Opus 5.5 for attempts 1 to 30 of the run and Haiku 4.5 for the other 270. SFPG gives the first 30 attempts of each of its four chains to the strong model, 120 of the 300 attempts, and the rest to the computationally cheaper model, with the pairs Opus 5.5 to Haiku 4.5 and Sol to Luna. Only the model changes at the switch, and each call is measured at its own model's rate.

\textbf{Published systems.} We use the released versions OpenEvolve 0.3.2\footnote{\url{https://github.com/codelion/openevolve}}, CodeEvolve 0.3.1\footnote{\url{https://github.com/inter-co/science-codeevolve}} and ShinkaEvolve 0.0.5\footnote{\url{https://github.com/SakanaAI/ShinkaEvolve}}. Each system runs its own search and calls the model through the same interface as our methods, with the same time limits, the same evaluation limit and the same task prompt. In the main comparison, CodeEvolve rewrites its prompts and ShinkaEvolve adds meta-recommendations, both with the proposing model. OpenEvolve has no prompt rewriting.

\end{document}